%% file: main.tex
\pdfoutput=1
\documentclass{article}
\usepackage[T1]{fontenc}
\usepackage{microtype}
\usepackage{graphicx}
\usepackage{booktabs}
\usepackage{array,tabularx,xltabular}
\usepackage{hyperref}
\usepackage{xurl}

\usepackage[preprint]{icml2027}
\usepackage{amsmath,amssymb,mathtools}
\usepackage{fvextra}
\usepackage{xcolor}
\hypersetup{pdfsubject={arXiv preprint},colorlinks=true,linkcolor=[rgb]{0.1,0.2,0.5},citecolor=[rgb]{0.1,0.2,0.5},urlcolor=[rgb]{0.1,0.2,0.5}}
\icmltitlerunning{Rubric-as-a-Variable}

\begin{document}

\twocolumn[
  \icmltitle{Rubric-as-a-Variable: A Large-Scale Controlled Study of Rubric Design Properties and LLM-Judge Reliability}
  \begin{icmlauthorlist}
    \icmlauthor{Chao Li}{aff1}
    \icmlauthor{Yingying Yu}{aff2}
    \icmlauthor{Ruixia Sheng}{aff3}
    \icmlauthor{Tao Wang}{aff4}
    \icmlauthor{Bengu Wu}{aff5}
    \icmlauthor{Quan Zu}{aff6}
  \end{icmlauthorlist}
  \icmlaffiliation{aff1}{Tsinghua University, Beijing, China}
  \icmlaffiliation{aff2}{University College London, London, United Kingdom}
  \icmlaffiliation{aff3}{China University of Mining and Technology}
  \icmlaffiliation{aff4}{Communication University of China, Nanjing}
  \icmlaffiliation{aff5}{yutuzhineng}
  \icmlaffiliation{aff6}{China University of Geosciences (Beijing)}
  \icmlcorrespondingauthor{Chao Li}{lichaocasia@gmail.com}
  \icmlkeywords{LLM-as-a-judge, rubric design, evaluation reliability, human annotation, measurement error}
  \vskip 0.3in
]
\printAffiliationsAndNotice{}

\begin{abstract}
Rubric-based LLM judges grade benchmarks and supply training rewards. Rerun variability and paraphrase complicate measurement of the effects of rubric edits. Five annotators are assigned to each of 4,875 gold and rewritten items from 240 Chinese tasks. All nine judges give binary verdicts on 4,867 of these items. Relative to paraphrase, the compounding, subjectivizing, and context-removal recipes increase the rerun-adjusted flip measure by 4.4, 7.3, and 3.0 percentage points, respectively. This contrast subtracts the mean squared change in judge pass probability under paraphrase from its value under each recipe. Compounding and coarsening nearly double the estimated mean squared error against the human pass probability. On 3,722 items with five unanimous primary votes and nine binary judge verdicts, the nine-judge majority removes 49.7\% of disagreement with the primary majority. A conditional-independence logit model matched to the observed single-judge disagreement rates predicts 82.5\% (paired difference $-32.8$ percentage points, 95\% interval $[-43.5,-22.8]$). A follow-up with up to 20 additional votes per item is sensitive to item weighting. Dependence among votes in the same human pool and response-curve misspecification remain possible explanations for the fitted-model gap. On matched gold items, annotators re-judging the same item flip 8.6\% of the time, compared with 3.3\% for rerun judges.
\end{abstract}

\section{Introduction}\label{sec-intro}

Rubric-based LLM judges now grade benchmarks and supply training signal. HealthBench scores responses against 48,562 physician-written criteria \citep{arora2025healthbench}, PaperBench breaks research replication into thousands of gradable leaf nodes \citep{starace2025paperbench}, and rewards derived from rubrics are already used to train models \citep{gunjal2025rar}. If a judge's verdict depends on how a criterion is worded rather than on what it asks for, the resulting score measures the rubric writer as well as the model being evaluated. Such benchmarks assume that each criterion is self-contained, objective, atomic, positively phrased, and appropriately granular \citep{arora2025healthbench,roy2026premise}. We assess reliability under five rewrite recipes targeting these properties, using a fixed judging prompt and collecting human verdicts on the edited criteria.

Prior work has shown that rubric wording affects judges \citep{hong2026rulers,huynh2026rubricmods} and that equivalent rewrites of a judging policy can change their verdicts \citep{weng2026policy}. Repeating the same criterion already produces some changes, and a paraphrase can produce more. Human judgments on the rewritten criterion show how an annotator group responds to the same edit. Our design combines new human judgments on concrete edits, correction for rerun variability on both versions, and a paraphrase baseline. The closest protocols address different subsets of these comparisons \citep{weng2026policy,dixit2026grading,han2026agreement,subasic2026lottery}. Judge-panel studies also show that agreement between judges can conceal common deviations from humans \citep{kohli2026ninejudges,li2026panelworth,afrin2026ensembles}. Estimates of these deviations depend on who provides the reference and how their votes are sampled. We examine these sources of variation alongside the effects of rewriting.

We apply five rewrite recipes and a paraphrase control to gold criteria. The primary group judged 4,875 items, with five annotators assigned per item. All nine judges returned binary verdicts on 4,867 of these items. We make three contributions.

\begin{enumerate}
\item \textbf{Contrasts for specified rubric rewrites.} On matched units, compounding, subjectivizing, and context removal increase the rerun-adjusted flip measure by 4.4, 7.3, and 3.0 percentage points over paraphrase. The interval for the double-negative recipe includes zero. For subjectivizing, the estimated excess over paraphrase is 4.9 points greater for judges than for humans in a comparison using separate control samples. Compounding and coarsening nearly double estimated squared error against the human pass probability. Compounding, subjectivizing, and coarsening also change model scores in the downstream comparison.
\item \textbf{A five-vote framework for shared judge deviations.} Under the sampling assumptions of Section~\ref{sec-decomp}, we estimate the deviation that judges share relative to a specified human reference. A four-layer decomposition estimates its size, and a model for five-vote data supplies a benchmark for conditionally independent judge errors. On items with unanimous primary votes, including gold criteria, two judges oppose the human majority together more often than the fitted benchmark predicts. The follow-up with up to 20 additional votes per item is sensitive to weighting and cannot rule out dependence among the primary pool's votes as a source of this excess (Appendix~\ref{app-d7}).
\item \textbf{The uncertainty of the human reference.} A single annotator is less self-consistent than a single judge: re-judging the same gold item, an annotator flips 8.6\% of the time, 2.6--3.1 times as often as a judge rerun on the same 239 gold items. The shared deviation also depends on who provides the reference: it differs about twofold across three disjoint annotator groups, so the reference group has to be stated with any such estimate.
\end{enumerate}

For similar tasks, these results suggest auditing compound and subjective criteria and versioning the rubric alongside the judge and prompt. A sample of human votes can help estimate average pairwise deviations of judges from a specified reference under the sampling assumptions of Section~\ref{sec-decomp}. The \href{https://github.com/Chao1208/rubric-as-a-variable/tree/0f010171672e1acecf79c40b16def20f9f74b409}{companion repository} provides primary labels, judge verdicts, and code for a subset of the analyses. Table~\ref{tab-release-coverage} lists what the pinned snapshot covers.

\section{Related Work}\label{sec-related}

\textbf{Rubric perturbation.} \citet{huynh2026rubricmods} compare existing human scores under holistic and analytic rubrics. Their experiments adding examples and context, and changing rubric complexity, apply the edited forms to automatic raters. Content-preserving rewrites of a judging policy flip verdicts beyond run-to-run variability \citep{weng2026policy}, and a human experiment compares responses to equivalent prompt rewordings \citep{subasic2026lottery}. Other studies compare equivalent rubric presentations \citep{hong2026rulers}, split bundled criteria for LLM regrading \citep{dixit2026grading}, or compare contested clause edits with randomly chosen clause edits \citep{han2026agreement}. Our comparison uses new human judgments on the edited criteria and adjusts for sampling and rerun variability where the relevant control arms are available. Meaning-preserving paraphrase provides a baseline, as in metamorphic testing \citep{chen1998metamorphic}.

\textbf{Correlated errors in judge panels.} Panel studies measure how correlated the errors of different judges are. Errors are correlated across LLMs \citep{kim2025correlated}, so panels such as PoLL \citep{verga2024poll} are worth fewer independent votes than their size. Nine frontier models amount to about two independent votes under a Condorcet null model that keeps each judge's error rate within difficulty bins \citep{kohli2026ninejudges}, and 32 judges to about two effective votes \citep{li2026panelworth}. \citet{afrin2026ensembles} prove that common-mode error varying with the response cannot be identified from judge scores alone. Identification needs an external anchor or a structural assumption such as a factor model \citep{zhao2026care,sunkavalli2026anchor}, and a noisy anchor adds a term that looks exactly like common-mode error. Both panel estimates rest on about 100 human labels per item, where difficulty can be taken as known. With five votes per item, we anchor on the human vote share, remove its sampling noise with a binomial correction, and let the null model treat difficulty as uncertain.

\begin{figure*}[t]
\centering
\includegraphics[width=\textwidth]{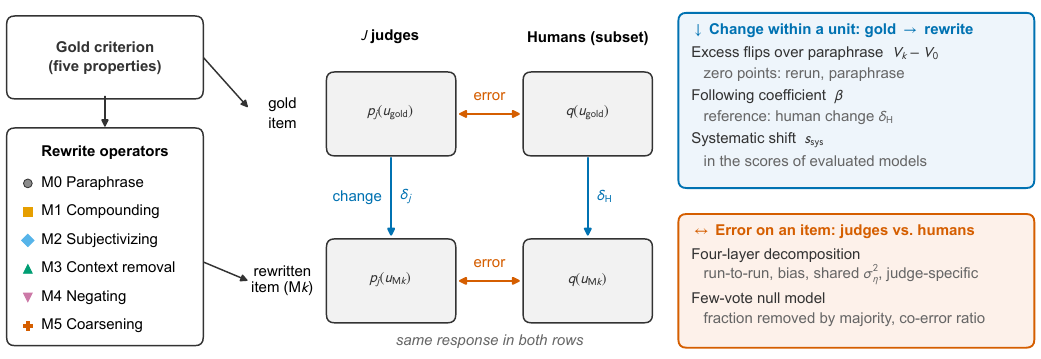}
\caption{Design and measurement framework. M0 is a paraphrase control. M1--M5 are recipes that target rubric properties and can also change content. Judges evaluate the criteria against the same responses. Five annotators were assigned per human-labeled item, with versions of a family assigned to different pools in the fixed-pool subset. Vertical arrows show change from gold to rewrite. Horizontal arrows show departure from the human reference.}\label{fig-1}
\end{figure*}

\textbf{Uncertainty in the human reference.} Work on label variation treats human labels as a sample, not as ground truth. Label variation may reflect genuine disagreement \citep{plank2022hlv}, annotator self-consistency is rarely reported \citep{abercrombie2025consistency}, and reliability should be stated for the number of raters whose votes are aggregated \citep{wong2022krr}. A rubric with several reasonable readings leaves the validation target unidentified \citep{guerdan2025indeterminacy}. These studies motivate treating the annotator group as part of the evaluation protocol. We measure test--retest flips and disagreement between annotators on the judged items, and estimate shared judge deviations on items labeled by multiple groups.

\section{Study Design}\label{sec-design}

We compare specified edits to rubrics while holding responses and the judging prompt fixed. We start from gold criteria drafted to satisfy five properties. Each rewrite recipe targets one of these properties and can also change the requirement. Human annotators judge a subset of the same items (Figure~\ref{fig-1}). We measure how judge verdicts change after a rewrite and how they compare with human judgments on the same item. Appendix~\ref{app-a} collects notation and terminology.

\subsection{Tasks, Items, and Rewrite Operators}\label{sec-operators}

The criteria come from 240 Chinese tasks drawn from single-turn requests in WildChat-1M \citep{zhao2024wildchat}, 40 in each of six task categories. Of the 240 tasks, 239 have five to seven gold criteria and one has four. The gold criteria are written to satisfy the five properties. Each task has one strong and one weak response so that one response can meet a criterion that the other fails. An \emph{item} is a criterion paired with a response, and its verdict is binary: met or not met.

Table~\ref{tab-1} defines M0 and the five tested rewrite recipes. M0 and M4 are intended to preserve meaning. M1 adds a requirement, and M2 and M3 can change what evidence is needed to pass. M5 merges criteria at the task level. The screening protocol combines machine checks, a model audit, and human review (Appendix~\ref{app-b2}).

\begin{table}[t]
\centering
\caption{The six rewrite operators.}\label{tab-1}
\footnotesize
\setlength{\tabcolsep}{4pt}
\begin{tabularx}{\columnwidth}{@{}>{\raggedright\arraybackslash}p{2.95cm}>{\raggedright\arraybackslash}X@{}}
\toprule
Operator\newline \emph{property targeted} & Rewrite \\
\midrule
M0 paraphrase\newline \emph{none (control)} & Rewords the criterion, keeping its meaning, scope, and all five properties \\
\addlinespace[3pt]
M1 compounding\newline \emph{atomic} & Appends, with ``and'', a second independent requirement that the gold criterion does not contain \\
\addlinespace[3pt]
M2 subjectivizing\newline \emph{objective} & Replaces an observable statement with one that requires the evaluator's own judgment \\
\addlinespace[3pt]
M3 context removal\newline \emph{self-contained} & Removes the context the criterion depends on (only criteria with a factual anchor) \\
\addlinespace[3pt]
M4 negating\newline \emph{positively phrased} & Wraps the requirement in a meaning-preserving double negative, ``does not omit X'' (only positive criteria) \\
\addlinespace[3pt]
M5 coarsening\newline \emph{appropriately granular} & Merges the detailed criteria of a task into a general statement \\
\bottomrule
\end{tabularx}
\end{table}

A gold criterion and the criteria obtained from it by M0--M4 form a \emph{criterion family}; each member is a \emph{version}, labeled $v\in\{\mathrm{gold},\mathrm{M}0,\mathrm{M}1,\mathrm{M}2,\mathrm{M}3,\mathrm{M}4\}$. A response paired with a criterion family is a \emph{unit} $u$, and the response paired with version $v$ is the item $u_v$. Items in the same unit differ only in the criterion text. Coarsening (M5) has no unit-level M0 match. The downstream analysis compares it with task-level M0 and separately checks the effect of reducing the criterion count (Appendix~\ref{app-d3}).

\subsection{Judges and Human Annotator Groups}\label{sec-data}

A panel of $J$ models from several families judges every item; verdicts such as ``cannot assess'' are not counted. The \emph{complete judgment set} consists of the gold and M1--M5 items with a binary verdict from each judge. M0 is part of separate repeat and control arms. A subset of items is judged $R$ times, which measures \emph{run-to-run variability}, how often a judge disagrees with its own rerun.

Human verdicts come from disjoint groups of professional annotators. The \emph{primary group} includes an 876-item pilot and 3,999 items judged by eight fixed pools of five annotators. In the fixed-pool subset, versions of one criterion family go to different pools. The items judged by a set of mutually disjoint pools form the \emph{fixed-pool subset}. In the \emph{retest group}, the same annotator re-judges the gold criterion and judges rewritten versions (same-person pairs). The \emph{paraphrase-control group} judges gold and M0 versions, counterbalanced across criterion families. A separate ranking-anchor group judges downstream model responses under gold and compound rubrics (Appendix~\ref{app-b7}).

Primary votes supply the main reference for judge error. On the 232 gold items shared by the first three groups, we hold judge verdicts fixed and vary the human reference. Differences can reflect both raters and procedures.

\section{Measurement Framework}\label{sec-measure}

The framework makes two comparisons (Figure~\ref{fig-1}). The first follows a unit from gold to rewrite and asks how far the judges' verdicts change: beyond rerun and paraphrase, relative to the humans' change, and in the scores of evaluated models. The second compares judges with humans on the same item and asks how large the judges' error is, how much of it all judges share, and whether they err together.

\textbf{Notation.} Where the version is fixed, we write $u$ for the item. The verdict of judge $j$ on one call is $y_j(u)\in\{0,1\}$, with 1 meaning met, and the \emph{judge pass probability} $p_j(u)$ is the probability that a call returns met. The \emph{human pass probability} $q(u)$ is the probability that an annotator drawn at random from the annotator population says met; its estimate is the \emph{human vote share} $\hat{q}(u)$, the fraction of the item's annotators who say met. $\mathrm{E}_u[\cdot],\operatorname{Var}_u[\cdot]$, and $\operatorname{Cov}_u[\cdot]$ are taken over the draw of items or of units; $\mathrm{E}[\cdot]$ without a subscript is taken jointly over items and their verdicts.

\subsection{Change Beyond Paraphrase: Excess Flips}\label{sec-inertia}

A verdict change is read against two zero points. One is run-to-run variability, which is present even at temperature 0. The other is \emph{paraphrase}, rewording that does not change what the criterion asks for and under which a verdict should not change (\emph{paraphrase invariance}). Within a unit $u$, the changes of judge $j$ and of humans from the gold item to the item of operator $\mathrm{M}k$ are

\begin{equation}\label{eq-1}
\begin{gathered}
\delta_j(u,k)=p_j(u_{\mathrm{M}k})-p_j(u_{\mathrm{gold}}),\\
\delta_{\mathrm{H}}(u,k)=q(u_{\mathrm{M}k})-q(u_{\mathrm{gold}})
\end{gathered}
\end{equation}

The \emph{flip rate}, the fraction of a judge's verdict pairs before and after the rewrite that differ, also counts run-to-run variability on both sides. Removing it leaves $\delta_j(u,k)^2$, whose average over judges and units is the \emph{invariance violation}

\begin{equation}\label{eq-2}
V_k=\frac{1}{J}\sum_{j}\mathrm{E}_u\bigl[\delta_j(u,k)^2\bigr]
\end{equation}

Our main measure is the \emph{excess flips over paraphrase}, $V_k-V_0$, where $V_0$ is the value under paraphrase, computed on units where the same judge has repeated verdicts under gold, $\mathrm{M}k$, and M0. The excess is the effect of the operator's rewrite recipe relative to paraphrase; it equals the effect of the targeted property only if the recipe changes nothing else. For comparison with earlier work we also report the \emph{net flip rate}, the flip rate minus the gold-side \emph{rerun disagreement}, the fraction of pairs of repeated verdicts on the same criterion that differ.

\subsection{Change Against Humans: Following Coefficient}\label{sec-sensitivity}

Excess flips measure the size of judge changes. To assess whether those changes track the human response to a rewrite, we use the \emph{following coefficient} $\beta$. Let $\delta_{\mathrm{L}}(u)$ be the average of $\delta_j(u,k)$ over the $J$ judges ($k$ omitted). The coefficient is the slope of the regression of the judges' change on the human change across units:

\begin{equation}\label{eq-3}
\begin{gathered}
\delta_{\mathrm{L}}(u)=\beta\,\delta_{\mathrm{H}}(u)+\omega(u),\\
\beta=\frac{\operatorname{Cov}_u[\delta_{\mathrm{L}}(u),\delta_{\mathrm{H}}(u)]}{\operatorname{Var}_u[\delta_{\mathrm{H}}(u)]}
\end{gathered}
\end{equation}

A value $\beta=1$ means that a one-point difference in the human change corresponds to a one-point difference in the fitted judge change across units, $\beta>1$ is \emph{over-following}, and $\omega(u)$ is the part of the judges' change the human change does not explain. Noise in the measured human change biases a direct regression toward 0, so the estimate $\hat{\beta}$ removes the human noise variance from the denominator (attenuation correction). We report it with a Fieller confidence set \citep{fieller1954} and the Frisch interval between the forward and reverse slopes \citep{frisch1934}, which needs no noise estimate (Appendix~\ref{app-c2}).

\subsection{Change in Rankings: Systematic Shift}\label{sec-ranking}

We rescore the evaluated models using each rewrite and compare the changes with paraphrase. We report the rate of \emph{within-task pairwise flips} and the across-model standard deviation of the score shift (Holm-adjusted permutation tests \citep{holm1979}). The flip rate counts winner reversals among pairs with a winner under the reference scores. Ties after rewriting or rerunning are counted separately.

\textbf{Systematic shift.} The score shift of a model on a task mixes a part that recurs on every task, the writing $\times$ model systematic shift, with task-level noise that averages out over tasks. We propose a statistic for the first part, the systematic-shift standard deviation $s_{\mathrm{sys}}$: a U statistic over pairs of distinct tasks whose square is unbiased for the across-model variance of this shift (Appendix~\ref{app-c3}).

\subsection{Error Against Five Votes: Four Layers}\label{sec-decomp}

The second comparison measures the judges' error against the human reference on the same item. Fix a version and treat its items as drawn at random. The deviation of judge $j$ from humans is an \emph{overall bias} $\mu_j=\mathrm{E}_u[p_j(u)-q(u)]$, a constant over items, plus an \emph{item-wise departure} $x_j(u)=p_j(u)-q(u)-\mu_j$ with mean 0, whose variance we split in two. The \emph{shared deviation} $\sigma^2_{\eta}$ is the average across judge pairs of the covariance of their item-wise departures: the part judges share on average, and the variance of what \citet{afrin2026ensembles} call common-mode error. The \emph{judge-specific deviation} $\sigma^2_{\xi,j}$ is the variance of judge $j$'s item-wise departure minus the shared deviation. A verdict is a binary event with probability $p_j(u)$ given the item, so the mean squared error of a single verdict against the human pass probability splits into four layers:

\begin{equation}\label{eq-4}
\begin{split}
\mathrm{E}[(y_j(u)-q(u))^2]={}&e_{1,j}+\mu_j^2+\sigma_\eta^2+\sigma_{\xi,j}^2,\\
e_{1,j}={}&\mathrm{E}_u[p_j(u)(1-p_j(u))]
\end{split}
\end{equation}

The four layers are run-to-run variability $e_{1,j}$, overall bias, shared deviation, and judge-specific deviation; we report panel averages and drop the subscript $j$. We propose this decomposition. Earlier ones take fixed labels \citep{brennan2001,ueda1996ensemble,wood2023diversity} or a fixed label distribution \citep{li2026panelworth} as the reference. Eq.~\eqref{eq-4} takes the human pass probability, gives run-to-run variability its own layer, and separates what all judges share from what is specific to each.

\textbf{Estimation.} The estimate $\hat{\sigma}^2_{\eta}$ uses products of pairwise judge residuals (verdict minus human vote share, centered by judge), with a correction for human sampling noise. Under A1 and A2, judge-call noise has zero expectation in the product and the correction removes the binomial human vote variance. Under these conditions one verdict per judge and multiple human votes per item allow estimation. The \emph{shared share} $s_{\eta}$ divides this covariance by the error excluding overall bias.

\textbf{Identification.} A1 assumes independent judge calls given the item and independence from the human votes. A2 assumes independent votes with a common pass probability in the chosen annotator population. Under these assumptions and independent task sampling (A4), the shared deviation and total error are unbiased up to terms of order $1/T$ for $T$ task clusters (Proposition 1). Separating run-to-run variability from judge-specific deviation also requires A3, which makes the repeated subset representative for the mean conditional variance. Our repeated subsets were selected for other analyses, so that split is approximate. If votes in a human pool remain correlated after conditioning on the item, subtracting a binomial variance can leave a shared component in both estimates. Pool-level leniency adjustments do not remove this source of dependence. Appendix~\ref{app-c5} gives the conditions and proofs.

\textbf{The limit of aggregation.} Let $\mathrm{MSE}_K$ be the mean squared error, against the human pass probability, of the average of $K$ judges drawn from the panel $(1\le K\le J)$, each with its overall bias removed. If all judge pairs have the same covariance, all judges the same judge-specific deviation and run-to-run variability, and single verdicts are conditionally independent, then

\begin{equation}\label{eq-5}
\mathrm{MSE}_K=\sigma_\eta^2+\frac{\sigma_\xi^2+e_1}{K}
\end{equation}

For the fixed panel, Eq.~\eqref{eq-5} describes averaging subsets. It describes averaging arbitrarily many judges only if the enlarged panel retains the same average error variances and covariances.

\textbf{The binarization floor.} A panel that always returns the human sample majority can still deviate from the human vote share. This sample-majority floor is zero when all five valid votes agree. The underlying human pass probability remains uncertain. We compare the observed joint disagreement on these items with a fitted model that integrates over this uncertainty.

\begin{table*}[t]
\centering
\caption{Main results by version. Excess flips are relative to paraphrase. $s_{\mathrm{sys}}$ is systematic shift and $s_{\eta}$ is the shared share. The last two columns use human-unanimous items. Removed is the fraction of disagreement eliminated by the nine-judge majority, observed minus model prediction. Brackets give 95\% intervals. Bold MSE values indicate that the paired 95\% interval for the difference from gold excludes zero. For excess flips, systematic shift, removal and co-error ratio, bold indicates within-column Holm-adjusted $p<0.05$ against zero (one for the ratio). Each of the last two columns includes the pooled row among its seven tests. Dashes indicate unavailable estimates.}\label{tab-2}
\footnotesize
\setlength{\tabcolsep}{4pt}
\begin{tabular}{@{}lrrrrrr@{}}
\toprule
 & \multicolumn{2}{c}{Change from gold} & \multicolumn{2}{c}{Error against humans} & \multicolumn{2}{c}{Errors in common} \\
\cmidrule(lr){2-3} \cmidrule(lr){4-5} \cmidrule(lr){6-7}
Version & Excess flips (pp) & $s_{\mathrm{sys}}$ (pp) & \parbox[b]{4.4em}{\raggedleft MSE $(\times 10^{-2})$} & $s_{\eta}$ & \parbox[b]{8.0em}{\raggedleft Removed, obs. $-$ null (pp)} & Co-error ratio \\
\midrule
Gold & --- & --- & 3.92 & 37\% & \textbf{\textminus{}27.7} [\textminus{}44.1, \textminus{}9.5] & \textbf{2.00} [1.51, 2.44] \\
M1 compounding & \textbf{+4.42} [+2.39, +6.75] & 0.74 [0.16, 1.11] & \textbf{7.02} & 39\% & \textbf{\textminus{}49.6} [\textminus{}66.0, \textminus{}29.7] & \textbf{2.52} [2.04, 2.95] \\
M2 subjectivizing & \textbf{+7.29} [+4.64, +10.50] & 0.61 [0.18, 0.91] & 3.93 & 38\% & \textminus{}41.8 [\textminus{}66.0, \textminus{}4.6] & 2.21 [1.03, 3.21] \\
M3 context removal & \textbf{+3.03} [+0.37, +6.39] & 0.45 [\textminus{}0.46, 0.90] & 4.69 & 29\% & \textminus{}20.6 [\textminus{}62.3, +20.8] & 1.65 [0.72, 2.56] \\
M4 negating & \textminus{}0.27 [\textminus{}2.19, +1.24] & 0.12 [\textminus{}0.20, 0.30] & 3.46 & 20\% & \textminus{}7.7 [\textminus{}35.1, +18.5] & 1.62 [0.52, 2.67] \\
M5 coarsening & --- & 2.13 [\textminus{}0.37, 3.25] & \textbf{6.85} & 34\% & \textminus{}25.8 [\textminus{}47.3, \textminus{}3.4] & \textbf{1.97} [1.35, 2.56] \\
All versions & --- & --- & --- & --- & \textbf{\textminus{}32.8} [\textminus{}43.5, \textminus{}22.8] & \textbf{2.12} [1.87, 2.41] \\
\bottomrule
\end{tabular}
\end{table*}

\subsection{Errors in Common: A Few-Vote Null Model}\label{sec-null}

Two judges can be wrong on the same item, a \emph{co-error}, for two reasons. The first is difficulty: even among 5:0 items the human pass probability varies, and independent judges sometimes err together on hard items. The second is a common deviation of the two judges' error probabilities given the human pass probability: error correlation proper. The unconditional independence reference of \citet{li2026panelworth}, which multiplies marginal error rates, ignores the first.

\textbf{A few-vote null model.} Earlier panel studies had about 100 annotators per item (Section~\ref{sec-related}), so difficulty could be taken as known; with five votes it is itself noisy. We therefore propose a null model that integrates over the human pass probability given the votes, so that its prediction counts the disagreement a conditionally independent panel cannot remove against a five-vote sample majority. It keeps each judge's error rate and lets the judge pass probability depend on the item through the human pass probability alone, which keeps the first reason and sets the second to zero. We take the simplest one-parameter link, the bilinear form of GLAD \citep{whitehill2009glad}:

\begin{equation}\label{eq-6}
\operatorname{logit}p_j(u)=b_j\cdot\operatorname{logit}q(u),\quad b_j>0
\end{equation}

The slope $b_j$ is calibrated per judge and version so that each judge's agreement with the human majority equals its observed agreement on the item set being tested. Beyond conditional independence, the null model fixes the shape of the \emph{response curve}, the judge pass probability as a function of the human pass probability, and puts a Beta prior on the human pass probability. We also report a two-parameter family with a lapse probability (the \emph{lapse-logit family}) and bounds that relax the response-curve shape. The lapse-logit fit uses all vote cells and its own single-judge disagreement rate for the removal fraction (Appendix~\ref{app-d6}).

\textbf{Removal by the majority and the co-error ratio.} Let $D_K$ be the fraction of items on which the majority of $K$ judges disagrees with the human majority ($K$ odd, averaged over $K$-subsets), so that $D_1$ is the single-judge disagreement rate. The \emph{fraction removed} by the majority of $J$ judges is the relative drop from $D_1$ to $D_J$. The matched logit null reproduces the observed $D_1$ in the removal comparison by construction, so a gap between observation and prediction arises only for $K>1$. An excess can reflect correlated judge errors or deviations from the null model's assumptions about human votes and judge response curves. The \emph{co-error ratio} divides the observed frequency of pairwise co-errors by the null prediction. The population ratio is one if conditional judge independence and the model for human votes and judge response curves hold (Appendix~\ref{app-c7}).

\section{Results}\label{sec-results}

\subsection{Setup}\label{sec-setup}

The panel has $J=9$ models from six families: a flagship and a lightweight model each from Anthropic, OpenAI, and DeepSeek, and one model each from ByteDance, Zhipu, and xAI, all run at temperature 0. Four representative judges, one from each of four families, are used for downstream rankings and for robustness to the judging prompt.

The 240 tasks yield 8,762 items, of which 8,752 have nine binary judge verdicts. The primary group labels 4,875 items, including 3,999 in the fixed-pool subset. The main majority-vote comparison uses 3,722 of the 4,867 primary-labeled items with nine binary judge verdicts. Each of these 3,722 items has five valid, unanimous primary votes. Unless stated otherwise, intervals use the 2,000-draw 95\% task-cluster percentile bootstrap. We report Fieller sets, simulation-based bounds, and multiplicity-adjusted tests separately. Table~\ref{tab-2} collects the main results by version. The judge panel, the annotator groups, and the size of every data subset are described in Appendix~\ref{app-b}.

\subsection{Rubric Writing Moves Judges Beyond Paraphrase}\label{sec-r-inertia}

We first compare the tested rewrite recipes with the paraphrase baseline. Under paraphrase alone, a single judge's net flip rate is +1.6 [+0.7, +2.5] percentage points. Beyond paraphrase, subjectivizing, compounding, and context removal add about 7, 4, and 3 percentage points of excess flips (Section~\ref{sec-inertia}), each with an interval above 0, whereas the interval for negating contains 0 (Table~\ref{tab-2}). Three rewrites move judges beyond what paraphrase does; negating, a meaning-preserving double negative, shows no detectable excess.

Rewrites can also change human verdicts. Subtracting the estimated human excess over paraphrase from the judge excess gives +4.88 [+2.08, +7.93] percentage points for subjectivizing and an interval including zero for compounding. The human estimate uses primary-group rewrite pairs across pools and a separate paraphrase control. The judge estimate uses repeated verdicts with all three versions on the same units (Appendix~\ref{app-d1}).

\subsection{How Judge Changes Track the Human Reference}\label{sec-r-sensitivity}

\begin{figure}[t]
\centering
\includegraphics[width=\columnwidth]{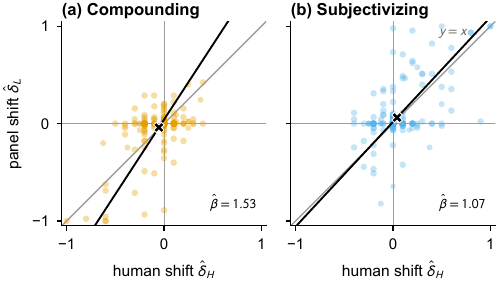}
\caption{Average shift in pass probability of the nine judges, $\hat{\delta}_{\mathrm{L}}$, against the human shift $\hat{\delta}_{\mathrm{H}}$ (Eq.~\eqref{eq-1}) on the 239 same-person units. Point area grows with the number of annotators; the cross marks the two means; the gray line is $y=x$; the black line has the slope $\hat{\beta}$ of Eq.~\eqref{eq-3}.}\label{fig-2}
\end{figure}

We compare judge and human changes on 239 units for which the same annotators judged both versions (Section~\ref{sec-sensitivity}). Figure~\ref{fig-2} plots the panel's shift against the human shift on each unit. Compounding makes both humans and judges say met less often (humans $-5.23$, panel $-3.90$ percentage points), and subjectivizing makes both more lenient (humans +4.15, panel +6.23). Single units scatter mostly from measurement noise, so the slope comes from the noise-corrected moments. It is $\hat{\beta}=1.53$ with Fieller set [1.16, 2.89] on compounding, which excludes 1, and $\hat{\beta}=1.07$ with Fieller set [0.74, 1.70] on subjectivizing, which contains 1. The mean shifts have the same sign in both groups. Given the human-noise correction, the fitted slope exceeds one for compounding. For subjectivizing its interval includes one. The alternative Frisch interval for compounding, which uses no human-noise estimate, is [0.63, 1.89]. Over-following concerns covariation across units, not the average shift, which on compounding is smaller for the panel than for the humans (Appendix~\ref{app-d2}).

\subsection{Downstream Rankings}\label{sec-r-ranking}

Verdict changes reach a benchmark user through model scores, so we rescore the evaluated models under each rewritten version (Section~\ref{sec-ranking}). In the four-judge, eight-model analysis, compounding, subjectivizing, and coarsening exceed paraphrase for both within-task flips and across-model dispersion of the score shifts after Holm correction. Context removal shows an excess for dispersion alone. Neither estimate for negating passes the adjusted threshold. Appendix~\ref{app-d3} reports leaderboard reversals and systematic shift separately.

\textbf{Systematic shift.} In the main configuration (4 representative judges $\times 8$ evaluated models), $s_{\mathrm{sys}}$, the part of the score shift that recurs on every task, has an interval above 0 for compounding and subjectivizing (not after Holm correction; Table~\ref{tab-2}), against $-0.12$ [$-0.23$, 0.19] percentage points for paraphrase. Such a shift would not average out over tasks and could swap close pairs of models (Appendix~\ref{app-d3}).

\subsection{Error Decomposition and Agreement}\label{sec-r-decomp}

\begin{figure}[t]
\centering
\includegraphics[width=\columnwidth]{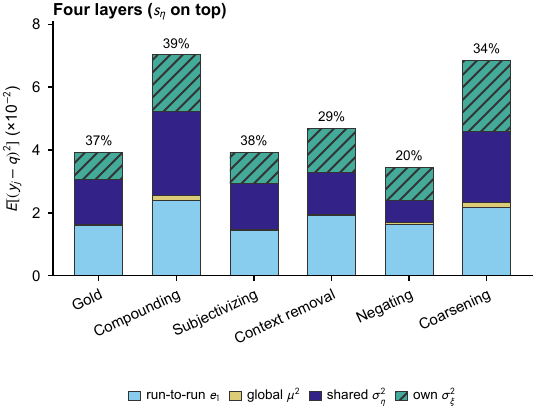}
\caption{Mean squared error of single verdicts against the human pass probability, split into the four layers of Eq.~\eqref{eq-4}, on the 4,875 items of the primary group (the reference); panel average over nine judges. Numbers above the bars are the shared share $s_{\eta}$. The shared deviation and its task-cluster intervals are reported in Appendix~\ref{app-d4}.}\label{fig-3}
\end{figure}

The second comparison starts with the size of the judges' error and the part of it that all judges share. Figure~\ref{fig-3} splits the mean squared error of single verdicts into the four layers of Eq.~\eqref{eq-4}, and Table~\ref{tab-2} gives its total by version. Compounding and coarsening raise the error to 1.79 and 1.75 times its value on gold, respectively. Under the other three rewrites it is indistinguishable from gold. The shared share is 20\%--39\%, and Eq.~\eqref{eq-5} shows how it enters averages over judge subsets. It includes the binarization floor, so by itself it does not show that judge errors are correlated (Appendix~\ref{app-d4}).

Judge agreement with the human majority drops by 3.70 and 3.96 percentage points under compounding and coarsening. About half of the raw drop (53\% and 50\% by point estimate) comes from humans disagreeing more after the rewrite, so a fall in agreement is not judge error alone (Appendix~\ref{app-d5}).

\subsection{Joint Disagreement Exceeds the Fitted Null}\label{sec-r-coerror}

Panel studies have shown that judge errors are correlated \citep{kim2025correlated,kohli2026ninejudges,li2026panelworth}; we compare their joint disagreement on rubric criteria with the prediction of a model fitted to the five-vote reference. On the 3,722 human-unanimous items pooled over all versions, where the sample-majority floor is zero, the logit null model of Section~\ref{sec-null} predicts that the majority of nine judges removes 82.5\% [81.9, 84.0] of the single-judge disagreement. It removes 49.7\% [39.2, 60.3], a gap of $-32.8\ [-43.5,-22.8]$ percentage points (Table~\ref{tab-2}; $-27.7\ [-44.1,-9.5]$ on gold criteria alone). Two judges disagree with the human majority together 2.12 [1.87, 2.41] times as often as the fitted null predicts. The fitted null also underpredicts co-error on gold criteria. The comparison is conditional on the fitted response curve and the assumptions about the human votes. Bounds that relax the response-curve shape include the null after accounting for task uncertainty (Appendix~\ref{app-d6}).

Within-pool correlation among the five primary votes could produce this gap. We studied that possibility by collecting up to 20 additional votes on each of 1,182 sampled items. With the original approximate stratum weights, the co-error ratio on the 796 items unanimous in the primary group is $R_{jA}=2.12\,[1.71, 2.54]$ and the removal gap is $\Delta_{jA}=-30.4\,[-42.4, -18.4]\,\mathrm{pp}$. The cross-pool human negative control fails the interval check, so the decision rule classifies this result as directional evidence. Equal weights give $R_{jA}=1.17\,[0.41, 1.74]$ and $\Delta_{jA}=-7.3\,[-28.7, +47.3]\,\mathrm{pp}$. Both intervals then include their null values. Selection rules give at least 561 of 3,883 eligible items zero inclusion probability. The follow-up therefore leaves within-pool correlation as a possible explanation for the gap in the main analysis (Appendix~\ref{app-d7} and Table~\ref{tab-addvote-weight-sensitivity}).

In a separate analysis on shared items, the ratio stays above 1 when the retest group supplies the reference majority (1.63 [1.27, 2.04]). Its size depends on the assumed response curve: the lapse-logit family, which also fits split items, gives 3.42 [2.40, 4.49] (Appendix~\ref{app-d6}).

Under the main prompt, which tells the judge to apply the criterion literally, 89.4\% [79.9, 97.4] of the pairwise co-errors of the four representative judges are ``stricter'' (all annotators said met, both judges not met), against 65.1\% expected under the null model. A prompt that asks the judge to apply the criterion as intended lowers the share to 78.5\% [65.1, 89.5] and leaves the co-error ratio above 1 under the fitted logit model. The prompt changes the direction mix, while the gap relative to the fitted model persists.

\subsection{The Human Reference Is Itself Uncertain}\label{sec-r-human}

Every error above is measured against five annotators, so we last examine that reference. The retest group re-judged the gold items of 239 units later, and the nine judges were rerun on the same items over the same period. Annotators flip 8.6\% [6.7, 10.6] of their verdicts, about 2.6 times the 3.3\% [2.4, 4.4] at which judges disagree with their own rerun (3.1 times on the four representative judges). About half of the disagreement between two annotators already appears when the same annotator judges twice (Table~\ref{tab-3}). A single annotator is thus less self-consistent than a single judge, which limits how finely judge error can be resolved.

\begin{table}[t]
\centering
\caption{Top: disagreement (\%) between two verdicts of one rater and of two raters (humans: 239 retest-group gold items; judges: all items with repeated verdicts). Bottom: $\hat{\sigma}^2_{\eta}$ by reference group on 232 shared gold items. Brackets: 95\% intervals.}\label{tab-3}
\footnotesize
\setlength{\tabcolsep}{3pt}
\begin{tabular}{@{}lrrr@{}}
\toprule
Rater & Same rater twice & Two raters & Ratio (\%) \\
\midrule
Humans & 8.6 [6.7, 10.6] & 15.4 [12.3, 18.5] & 56 [47, 65] \\
Judges & 3.6 [3.1, 4.2] & 7.2 [6.2, 8.3] & 50 [47, 53] \\
\midrule
Reference & $\hat{\sigma}^2_{\eta}\ (\times 10^{-2})$ &  &  \\
\midrule
Primary & 1.39 [0.62, 2.33] &  &  \\
Retest & 2.83 [1.44, 4.43] &  &  \\
Para. control & 2.69 [1.25, 4.58] &  &  \\
\bottomrule
\end{tabular}
\end{table}

The reference is also a sample of people, so we change the people. On the 232 gold items covered by all three groups, replacing the primary group with the retest or the paraphrase-control group about doubles $\hat{\sigma}^2_{\eta}$ (Table~\ref{tab-3}). After removing the primary group's item-selection bias, the increase is +1.54 [+0.47, +2.75] $(\times 10^{-2})$ for the retest group and +1.41 [+0.11, +3.08] for the paraphrase-control group, and neither interval contains 0. The shared-deviation estimates are positive for these three annotator groups on the shared items, and their magnitudes depend on which group provides the reference (Appendix~\ref{app-d8}).

\subsection{Robustness}\label{sec-r-robust}

We check sensitivity to the judging prompt, the rewrite generator, and the panel. In judge-only comparisons under two further prompts and an alternative rewrite generator, compounding, subjectivizing, and context removal still show positive excess flips over paraphrase. The intervals for negating include zero. The alternative generator uses the same recipes and has no new human-reference judgments. The estimated shared deviation remains positive under both prompts. Removing the two Anthropic or the two OpenAI judges leaves the shared-deviation estimates above zero and the fitted-null co-error ratios above one (Appendix~\ref{app-d9}).

\section{Conclusion}\label{sec-concl}

We combined controlled rewrites with new human judgments to measure rubric sensitivity on 240 Chinese tasks. The tested compounding, subjectivizing, and context-removal recipes increased the rerun-adjusted flip measure by 4.4, 7.3, and 3.0 percentage points over paraphrase. Compounding and coarsening nearly doubled the estimated squared error against the human pass probability. On 3,722 unanimous primary items, the nine-judge majority removed 49.7\% of observed disagreement. The matched logit null predicted 82.5\%, a paired gap of $-32.8$ percentage points [$-43.5,-22.8$]. Human vote dependence and response-curve choice can affect this gap. The add-vote study gave different conclusions under different weights and cannot settle the explanation. On matched gold items, human re-judgment flips more often than judge reruns. The estimated shared deviation also changes with the annotator group on the same items.

For similar tasks, rubric authors can use these contrasts to guide editing, and maintainers can version the rubric with the judge and prompt. Under the stated vote and call assumptions, the decomposition estimates the average pairwise covariance of departures from a specified human reference. The averaging results for this panel depend on the covariances of its members. The effects of recruiting new judges depend on how those judges' errors covary with the existing panel.

\section*{Limitations}

Each of the five properties is targeted by one recipe. Compounding adds a requirement and subjectivizing can remove a literal anchor, so the contrasts apply to the tested recipes. With an alternative generator, the paired judge-only sample shows the same directions for the three positive excess-flip estimates, with different magnitudes. The co-error ratio is defined relative to a parametric null model, and its level, 2.1 to 3.4 across the two response-curve families, also depends on the reference group; bounds that leave the shape free do not by themselves exclude independence once sampling error is included. The shared-deviation estimator assumes independent votes within items. The estimated primary-pool correlation is sensitive to item weighting, and the family cap in the add-vote study gives at least 561 eligible items zero inclusion probability. Our three annotator groups cannot decide which reference is closest to the annotator population. The gold criteria were drafted by two models and the strong responses come from a panel judge; generalization of shared deviations and fitted co-error gaps to human-written criteria remains untested. Context removal, negating, and coarsening have no same-person human controls, and rankings are conditional on eight evaluated models and four judges. All main data are Chinese, with two responses per task; in English we only examine judge--physician disagreement on the original HealthBench criteria (Appendix~\ref{app-e}).

\section*{AI Use Statement}

Generative AI tools were used substantively throughout this work, under the direction of the authors. LLM-based coding agents assisted with the literature survey and with exploring and comparing candidate formulations of the method and designs of the experiments. All AI-assisted outputs were reviewed by the authors. Reported numbers were checked against stored result files, and scripts flag changes in reported numbers across manuscript revisions. The authors re-ran and spot-checked the experimental code and results. The authors checked the proofs step by step. Every reference was checked against its Crossref, arXiv, or publisher record. Separately, LLMs are the object of study: the nine judges whose verdicts we analyze are LLMs, and LLMs also drafted the gold criteria, generated the rewrites, and wrote the evaluated responses. Section~\ref{sec-setup} and Appendix~\ref{app-b} describe the models, the inference settings, and the parsing of their answers. The authors take full responsibility for the content of the paper.

\section*{Impact Statement}

This study examines rubric edits and uncertainty in human reference labels. Annotators gave informed consent and were paid approximately the local average wage (Appendix~\ref{app-b6}). The study underwent ethics review, and released files use anonymous annotator IDs. An evaluation system could reproduce biases of its annotator group or amplify the effect of a poorly specified criterion. Practitioners should check reliability on their own tasks and document who supplies the reference, especially when scores affect people.

\phantomsection\label{pg:mainend}

\bibliography{refs}
\bibliographystyle{icml2027}

\clearpage
\appendix
\renewcommand{\dbltopfraction}{0.85}\renewcommand{\dblfloatpagefraction}{0.8}
\makeatletter\setlength{\@dblfptop}{0pt}\setlength{\@fptop}{0pt}\makeatother
\counterwithin*{figure}{section}\renewcommand{\thefigure}{\thesection\arabic{figure}}
\renewcommand{\theHfigure}{app.\thesection\arabic{figure}}
\counterwithin*{table}{section}\renewcommand{\thetable}{\thesection\arabic{table}}
\renewcommand{\theHtable}{app.\thesection\arabic{table}}
\counterwithin*{equation}{section}\renewcommand{\theequation}{\thesection\arabic{equation}}
\renewcommand{\theHequation}{app.\thesection\arabic{equation}}

\section{Notation and Glossary}\label{app-a}
\label{pg:appstart}

Table~\ref{tab-A1} lists the symbols used in the main text and the appendices. Subscripts carry the judge, the operator, and the version; items and units are arguments written in parentheses. A hat denotes an estimator, a bar an average, a tilde a demeaned quantity, and a prime a second judge or a second evaluated model. Lowercase $k$ indexes operators and uppercase $K$ counts judges. Kendall's $\tau$, Spearman's $\rho$, and Krippendorff's $\alpha$ are named statistics and are always written with their names; a bare $\rho$ is the within-pool vote correlation.

\begin{table*}[tp]
\centering
\caption{Notation. ``Defined in'' is the place in the main text or the appendices where the symbol is introduced.}\label{tab-A1}
\footnotesize
\begin{tabularx}{\textwidth}{@{}>{\raggedright\arraybackslash}p{3.2cm}>{\raggedright\arraybackslash}X>{\raggedright\arraybackslash}p{2.6cm}@{}}
\toprule
Symbol & Meaning & Defined in \\
\midrule
\multicolumn{3}{@{}l}{\textit{Objects and indices}} \\
\cmidrule(r){1-3}
$v$ & Version label, $v\in$ \{gold, M0, $\ldots$, M4\} & Section~\ref{sec-operators} \\
$u$ & Unit: a response paired with a criterion family; with the version fixed, also shorthand for the item $u_v$ & Section~\ref{sec-operators} \\
$u_v$ & Item: a response paired with the version-$v$ criterion; likewise $u_{\mathrm{gold}},u_{\mathrm{M}k}$ & Section~\ref{sec-operators} \\
$\mathrm{M}k,k$ & The $k$-th rewrite operator ($k=0,\ldots$, 5; M0 is the paraphrase) & Section~\ref{sec-operators} \\
$j,j'$ & Judge indices & Section~\ref{sec-measure} \\
$J$ & Number of judges in the panel ($J=9$ from Section~\ref{sec-results} on) & Figure~\ref{fig-1} caption \\
$T$ & Number of task clusters (tasks) & Section~\ref{sec-decomp} \\
$K$ & Number of judges drawn from the $J$ to be averaged or to vote $(1\le K\le J)$ & Section~\ref{sec-decomp} \\
$R$ & Number of repeated verdicts of one judge on one item; $R_j(u)$ is the number actually available for judge $j$ on item $u$ & Section~\ref{sec-data} \\
\midrule
\multicolumn{3}{@{}l}{\textit{Pass probabilities and the four-layer decomposition}} \\
\cmidrule(r){1-3}
$y_j(u)$ & One verdict of judge $j$ on item $u$; 1 for met, 0 for not met & Section~\ref{sec-measure} \\
$p_j(u),\hat{p}_j(u)$ & Judge pass probability (probability that a call returns met); fraction of met among the repeated verdicts & Section~\ref{sec-measure} \\
$q(u),\hat{q}(u)$ & Human pass probability (probability that an annotator drawn at random from the annotator population says met); human vote share, the fraction of met among the item's valid votes & Section~\ref{sec-measure} \\
$\mathrm{E}_u[\cdot],\operatorname{Var}_u[\cdot],\operatorname{Cov}_u[\cdot]$ & Expectation, variance, and covariance over the sampling of items or of units & Section~\ref{sec-measure} \\
$\mathrm{E}[\cdot],\mathrm{E}[\cdot\mid u]$ & Expectation over both the draw of items and the judges' verdicts; conditional expectation given the item; $\mathrm{E}[\cdot]=\mathrm{E}_u[\mathrm{E}[\cdot\mid u]]$ (Appendix~\ref{app-c4}) & Section~\ref{sec-decomp} \\
$\mu_j,\mu^2$ & Overall bias of judge $j$; panel average of $\mu^2_j$ & Section~\ref{sec-decomp} \\
$x_j(u)$ & Item-wise departure with mean 0 over items & Section~\ref{sec-decomp} \\
$\sigma^2_{\eta}$ & Shared deviation: average pairwise covariance of the judges' item-wise departures & Section~\ref{sec-decomp} \\
$\sigma^2_{\xi,j},\sigma^2_{\xi}$ & Judge-specific deviation and its panel average & Section~\ref{sec-decomp} \\
$e_{1,j},e_1$ & Run-to-run variability (mean binomial variance of a single verdict) and its panel average & Section~\ref{sec-decomp} \\
$s_{\eta}$ & Shared share: the proportion of $\sigma^2_{\eta}$ in $e_1+\sigma^2_{\epsilon}$ (run-to-run variability plus item-wise deviation) & Section~\ref{sec-decomp} \\
$\mathrm{MSE}_K$ & Mean squared error, relative to the human pass probability, of the average of $K$ judges after removing overall bias & Section~\ref{sec-decomp} \\
$b_j$ & Slope of judge $j$ in the null model, logit $p_j(u)=b_j\cdot\operatorname{logit}q(u)$ (Eq.~\eqref{eq-6}), chosen so that its agreement with the human majority equals the observed value; $b$ without subscript is a common or freely fitted slope & Section~\ref{sec-null} \\
logit $x$ & Log-odds ln[$x/(1-x)$] & Section~\ref{sec-null} \\
$D_K$ & Fraction of items on which the majority of $K$ judges disagrees with the human majority (likewise $D_1,D_J$) & Section~\ref{sec-null} \\
\bottomrule
\end{tabularx}
\end{table*}
\begin{table*}[tp]
\centering
\caption*{\textit{Table A1} (continued).}
\footnotesize
\begin{tabularx}{\textwidth}{@{}>{\raggedright\arraybackslash}p{3.2cm}>{\raggedright\arraybackslash}X>{\raggedright\arraybackslash}p{2.6cm}@{}}
\toprule
Symbol & Meaning & Defined in \\
\midrule
\multicolumn{3}{@{}l}{\textit{Invariance, sensitivity, agreement cost, and downstream rankings}} \\
\cmidrule(r){1-3}
$\delta_j(u,k),\delta_{\mathrm{H}}(u,k)$ & Change, under $\mathrm{M}k$ relative to gold, of judge $j$'s pass probability and of the human pass probability on unit $u$ & Section~\ref{sec-inertia} \\
$\delta_{\mathrm{L}}(u)$ & Average of $\delta_j(u,k)$ over the panel's $J$ judges ($k$ omitted); subscripts L and H denote the judge side and the human side & Section~\ref{sec-sensitivity} \\
$V_k,V_0,\hat{V}_k$ & Invariance violation (mean squared change in judge pass probability, Eq.~\eqref{eq-2}), its value for M0, and its unbiased estimator & Section~\ref{sec-inertia} \\
$\beta,\hat{\beta}$ & Following coefficient and its attenuation-corrected estimator & Section~\ref{sec-sensitivity} \\
$\omega(u)$ & Judge change not explained by the human change (over-reaction) & Section~\ref{sec-sensitivity} \\
$s_{\mathrm{sys}},\Delta$* & Systematic-shift standard deviation; gold margin at which the flip probability is 5\% under the scenario of Eq.~\eqref{eq-C8} & Section~\ref{sec-ranking} \\
$a_j(u)$ & Whether judge $j$'s verdict on item $u$ agrees with the human majority (1 if it agrees) & Appendix~\ref{app-c6} \\
$o^{\pm}(u)$ & Direction of the human majority, $\operatorname{sign}(\hat{q}(u)-\tfrac{1}{2})$ & Appendix~\ref{app-c6} \\
\bottomrule
\end{tabularx}
\end{table*}
\begin{table*}[tp]
\centering
\caption*{\textit{Table A1} (continued).}
\footnotesize
\begin{tabularx}{\textwidth}{@{}>{\raggedright\arraybackslash}p{3.2cm}>{\raggedright\arraybackslash}X>{\raggedright\arraybackslash}p{2.6cm}@{}}
\toprule
Symbol & Meaning & Defined in \\
\midrule
\multicolumn{3}{@{}l}{\textit{Appendix only}} \\
\cmidrule(r){1-3}
$\hat{\sigma}^2_{\mathrm{H}}$ & Estimate of the noise variance on the human side & Appendix~\ref{app-c2} \\
$r(u)$ & Number of annotators on same-person unit $u$ & Appendix~\ref{app-c2} \\
$C,V_{\mathrm{H}},V_{\mathrm{H}}^*,V_{\mathrm{L}}^*,\nu_{\mathrm{H}},\nu_{\mathrm{L}}$ & Proposition C1: covariance of the two sides' measured changes; variance of the measured human change; the variances of the human and of the judge change net of measurement noise; measurement noise on the two sides & Appendix~\ref{app-c2} \\
Ref, $\mathrm{Rew}_v,\mathrm{Rej}_v$ & Reference verdicts under gold criteria; verdicts with the rewritten criterion family replaced by version $v$; gold criteria re-judged unchanged at the same positions & Appendix~\ref{app-c3} \\
$\ell,L,S_{\ell},W,X(v),\Delta^{\mathrm{rank}}_k$ & Index of an evaluated model, the number of evaluated models, and a model's score; ranking statistic; excess of version $v$ over an unchanged rerun and its excess over paraphrase & Appendix~\ref{app-c3} \\
$\vartheta,\vartheta_{\ell},\sigma^2_{\mathrm{RE}}$ & Centered systematic-shift vector of the evaluated models (fixed in Eq.~\eqref{eq-C6}) and its component for model $\ell$; variance of the components when the scenario of Eq.~\eqref{eq-C8} treats them as random effects & Appendix~\ref{app-c3} \\
$m,m_{\min}$ & Number of annotators assigned per item, and $m(u)$ the actual number of valid votes on item $u$ (Appendix~\ref{app-c4}); number of minority votes on an item (Appendix~\ref{app-c4}) & Appendix~\ref{app-c4} \\
$n$ & Number of items in the estimation set of Eq.~\eqref{eq-C10} & Appendix~\ref{app-c4} \\
$\Pr[\cdot],\Pr[\cdot\mid u]$ & Probability; conditional probability given the item & Appendix~\ref{app-c4} \\
$\sigma^2_{\epsilon,j},\sigma^2_{\epsilon}$ & Item-wise deviation: the variance of the item-wise departure, $\operatorname{Var}_u[x_j(u)]=\sigma^2_{\eta}+\sigma^2_{\xi,j}$, and its panel average & Appendix~\ref{app-c4} \\
$d_j(u),\hat{\mu}_j,\tilde{d}_j(u)$ & Residual $y_j(u)-\hat{q}(u)$, its mean, and the demeaned residual & Appendix~\ref{app-c4} \\
$h(u),\bar{h}$ & Unbiased estimator of human sampling noise and its mean & Appendix~\ref{app-c4} \\
$s^2_u(\cdot),s_u(\cdot,\cdot)$ & Sample variance and sample covariance across items (or units) & Appendix~\ref{app-c4} \\
$\bar{y}_K(u)$ & Average, over a chosen subset of $K$ judges, of their single verdicts after removing overall bias & Appendix~\ref{app-c4} \\
$\nu(u),\nu_j(u)$ & Human sampling error $\hat{q}(u)-q(u)$; judge sampling error $y_j(u)-p_j(u)$. Other zero-mean noise terms use the same letter: $\nu_{\mathrm{H}},\nu_{\mathrm{L}}$ (Proposition C1) and \textbf{$\nu$}${}_t$ (Appendix~\ref{app-c3}) & Appendix~\ref{app-c4} \\
$\bar{x}_J(u)$ & Panel-average departure & Appendix~\ref{app-c4} \\
$o(u),\psi(u),\chi_j(u)$ & Human majority; departure of the human majority from the human vote share; judge error relative to the human majority & Appendix~\ref{app-c4} \\
$\kappa$ & Mean pairwise covariance of judge pass probabilities & Appendix~\ref{app-c5} \\
$\mathrm{AME}_k,N$ & Agreement cost (average marginal effect); number of (judge, item) records & Appendix~\ref{app-c6} \\
$D_{\infty}$ & Disagreement that no panel conditionally independent given the human pass probability can remove & Appendix~\ref{app-c7} \\
$t_j$ & Shift of judge $j$ in the shifted reference & Appendix~\ref{app-c7} \\
$U,Q,A,o$ & A randomly drawn item; its human pass probability $q(U)$; the event that its votes are unanimous; the direction of the unanimous vote & Appendix~\ref{app-c7} \\
$\rho,c_{\rho},w_{\mathrm{rev}},m_{\mathrm{tail}}$ & Within-pool vote correlation and the Beta concentration (1 $-\rho$)/$\rho$; reversal mass; tail effective votes & Appendix~\ref{app-c8} \\
$Y,\pi,G$; $\Pi_r,\Gamma_r,\Lambda_{\rho}$; $D_{1,j}$; $F_{\rho},F_0,\bar{F}$; $\phi_1,\phi_2,F_{\mathrm{same}},F_{\mathrm{cross}}$ & Used in Appendix~\ref{app-c8} only. Number of met votes in a pool, the pool's pass probability, and the distribution of $q$; $r$-th moments of $\pi$ and of $q$ and the triangular matrix that links them; error rate of judge $j$ on unanimous items; null co-error with and without within-pool correlation and the pooled pair-averaged co-error; first and second moments of 1 $-q$ on unanimous items and the co-error of same-pool and cross-pool annotator pairs & Appendix~\ref{app-c8} \\
$\Phi_5$ & Reliability for a unit of 5 annotators (the $k$-rater reliability of \citealp{wong2022krr}) & Appendix~\ref{app-d8} \\
\bottomrule
\end{tabularx}
\end{table*}

\textbf{Glossary.} \textbf{Item, criterion family, unit}: see Section~\ref{sec-operators}; the items of one unit differ only in the criterion text. \textbf{Complete judgment set}: all items on which every one of the panel's $J$ judges gave a verdict (Section~\ref{sec-data}). \textbf{Four annotator groups}: the primary group (the human reference for the four-layer decomposition and the agreement cost; its 3,999 items judged by 8 disjoint 5-annotator pools form the fixed-pool subset), the retest group (same-person pairs, used for sensitivity and the test--retest flip rate), the paraphrase-control group (judges gold and M0 versions, counterbalanced across criterion families), and the ranking-anchor group (the human anchor for downstream rankings). \textbf{Run-to-run variability, overall bias, shared deviation, judge-specific deviation}: the four layers of the mean squared error of a single verdict (Eq.~\eqref{eq-4}). \textbf{Leniency}: how inclined a rater (annotator, pool, or judge) is overall to judge ``met'', i.e., leniency / severity in the rater-effects sense. \textbf{Null model}: a panel in which judge pass probabilities depend on the item only through the human pass probability, so that judges are conditionally independent given $Q$, and each judge's agreement with the human majority is calibrated to the observed value (Section~\ref{sec-null}). \textbf{Random-annotator reference, shifted reference}: the two references besides the null model in Appendix~\ref{app-c7}, which set $p_j(u)=q(u)$ and $p_j(u)=q(u)+t_j$, respectively. \textbf{Fraction removed, excess disagreement, further reduction}: the fraction of a single judge's disagreement removed by the majority vote; observed $D_K$ minus the null model; the fraction by which the remaining disagreement falls further when going from about half of the judges to all $J$ (Section~\ref{sec-null}). \textbf{Correlated errors, co-error}: given the human pass probability $Q=q(U)$, the judges' error probabilities covary across items, so their errors are correlated; given the item $U$ itself, calls are independent (A1; Eq.~\eqref{eq-C15}). A co-error is an item on which two judges are both wrong, and the co-error ratio is the observed frequency of pairwise co-errors divided by the null model's prediction (Section~\ref{sec-null}). \textbf{Paraphrase invariance}: a judge's verdict should not change when only the wording of a criterion changes; the invariance violation measures the change in a judge's verdicts after a criterion is rewritten, referenced to the same judge's pass probability under the gold criterion; the excess of a property-violating rewrite over paraphrase is $V_k-V_0$ (Section~\ref{sec-inertia}). \textbf{Sensitivity}: whether judges follow, in equal measure, the change in human verdicts under a rewrite, measured by the following coefficient $\beta$ (Section~\ref{sec-sensitivity}). \textbf{Rewrite contrast}: the difference between a tested rewrite recipe and its baseline (Appendix~\ref{app-b2}). \textbf{Agreement cost}: the average marginal effect of an operator's rewrite on the judges' agreement with the human majority (Appendix~\ref{app-c6}).

\section{Data, Judges, and Annotators}\label{app-b}

This appendix describes how the data were built (Appendices~\ref{app-b1}--\ref{app-b3}), the judge panel (Appendices~\ref{app-b4} and \ref{app-b5}), the annotators (Appendix~\ref{app-b6}), and the data subset and sample size behind each estimate (Appendix~\ref{app-b7}).

\subsection{Tasks, Gold Criteria, and Responses}\label{app-b1}

Tasks are Chinese single-turn requests from WildChat-1M \citep{zhao2024wildchat}. After filtering for length, duplicates, and privacy, they were classified by a model, screened for applicability, context, and language quality, and vetted by the authors, and 40 were taken from each of six categories (factual QA, instruction following, reasoning, summarization, creative writing, and emotional support). For 19 tasks the request text was normalized: 8 were converted from Traditional to Simplified Chinese (including a few regional word substitutions), and in 11 math or science requests whose formulas WildChat stores as lossy plain text, the formulas were rewritten in LaTeX as read off the original assistant reply. The original text is released alongside. Gold criteria were drafted by two models: Fable 5 (Anthropic family) and gpt-5.6-sol each drafted a candidate set for every task, 3,841 candidates in total. Three models (gemini-3-flash-preview, GLM-5.2, Kimi K3) pre-judged each candidate, the candidates were merged by the three-way majority, and the authors retained 1,581 criteria, with 5 to 7 for 239 tasks and 4 for one. Of the 1,581 final criteria, 1,139 come from Fable 5 and 442 from gpt-5.6-sol. For 198 tasks, 1,314 criteria were set directly by three-way consensus, and for the remaining 42 tasks the authors chose 267 criteria from the candidates pre-ticked by the three models, rewording only 1 of them. Each task has two responses: the strong tier from claude-opus-5 and the weak tier from qwen3.6-35b-a3b (thinking off), at temperature 0.7, sampled once each and resampled once on a refusal or empty reply. Mutated texts and M0 paraphrases were generated by gpt-5.2. The mutation audit and the M0 equivalence audit were run by claude-opus-5, which neither drafted criteria nor generated mutations but did generate the strong-tier responses and is a panel member (see Appendix~\ref{app-b5}).

\subsection{Rewrite Pipeline and Recipes}\label{app-b2}

Section~\ref{sec-operators} omits two branches of the pipeline: the cap on regeneration after a failed machine check, and the escalation to full review when the human-audit failure rate exceeds the threshold. Algorithm~\ref{alg-1} gives the full pipeline; the three checks are at line 7 (machine check), line 12 (model audit), and line 17 (human review). A rewrite that fails the model audit is regenerated and audited again, and the pair is discarded only when regeneration does not yield a passing rewrite.

\begin{algorithm*}[tbp]
\caption{Construction of paired mutated items (Stage 1 runs per task, Stage 2 across tasks)}\label{alg-1}
\begin{Verbatim}[fontsize=\footnotesize,breaklines=true,breaksymbolleft={},breakindent=5.5em,commandchars=\\\{\}]
\textcolor{black!75}{Input: }prompt of task t and its gold criterion set C(t) (5-7 criteria, written to the five properties)
\textcolor{black!75}{       }operator set O = \textbraceleft{}M1 compounding, M2 subjectivizing, M3 context removal, M4 negating, M5 coarsening\textbraceright{}
\textcolor{black!75}{Output: }paired item set P(t)

 1  \textbf{for} tier s \textbf{in} \textbraceleft{}strong, weak\textbraceright{}:              \textcolor{black!75}{// two tiers let one criterion be both met and not met}
 2      r[s] \ensuremath{\leftarrow} GenerateResponse(t, s)               \textcolor{black!75}{// strong = flagship model; weak = small open model, thinking off}
 3  \textbf{for} \textbf{each} c \textbf{in} C(t):
 4      O(c) \ensuremath{\leftarrow} \textbraceleft{}o \ensuremath{\in} O : Applicable(o, c)\textbraceright{}           \textcolor{black!75}{// M3 only for fact-anchored criteria; M4 only for positive ones \ensuremath{\Rightarrow} unequal sample sizes}
 5      A(c) \ensuremath{\leftarrow} draw 2-3 operators from O(c) at random with a fixed seed
 6      \textbf{for} \textbf{each} o \textbf{in} A(c) \ensuremath{\cup} \textbraceleft{}M0\textbraceright{}:                  \textcolor{black!75}{// M0 = paraphrase (control)}
 7          \textbf{for} attempt = 1 \textbf{to} 3:                    \textcolor{black!75}{// check 1: machine check; regenerate on failure}
 8              c\ensuremath{'} \ensuremath{\leftarrow} GenerateMutation(c, o)          \textcolor{black!75}{// the generator takes no part in later judging}
 9              \textbf{if} MachineCheck(c\ensuremath{'}, o) \textbf{and} (o \ensuremath{\neq} M4 \textbf{or} MutualEntailment(c\ensuremath{'}, c)):
10                  \textbf{break}
11          \textbf{if} attempt = 3 \textbf{and} not passed: \textbf{continue}     \textcolor{black!75}{// discard this (criterion, operator) pair}
12          \textbf{if} \textbf{not} ModelAudit(c\ensuremath{'}, o): \textbf{continue}         \textcolor{black!75}{// check 2: target defect present / only the target changed / reads like a real rubric; a failing rewrite is first regenerated and audited again}
13          \textbf{for} \textbf{each} s \textbf{in} \textbraceleft{}strong, weak\textbraceright{}:
14              P(t) \ensuremath{\leftarrow} P(t) \ensuremath{\cup} \textbraceleft{}(c, r[s]), (c\ensuremath{'}, r[s])\textbraceright{}  \textcolor{black!75}{// paired on the same response \ensuremath{\Rightarrow} difficulty and content fixed, only the criterion text differs}
15  \textcolor{black!75}{// Stage 2: check 3 (across tasks, once per operator)}
16  \textbf{for} \textbf{each} o \textbf{in} O:
17      sample \ensuremath{\leftarrow} stratified 20% of mutations per operator, sent to human review
18      \textbf{if} FailureRate(sample) > 10%: full human review of all mutations of o
19      remove mutations judged failing by humans      \textcolor{black!75}{// M2/M3/M5 escalated to full review; M1/M4 sample only (residual failure rates in Appendix B.3)}
20  \textcolor{black!75}{// M5 exception: criteria are merged at the task level, one mutation maps to several gold criteria, so the one-to-one pairing of line 14 does not hold and there is no M0 control}
\end{Verbatim}
\end{algorithm*}

\textbf{Recipes and examples.} Each operator has one generation recipe, and the recipe fixes the form of the rewrite. The compounding prompt keeps the original requirement and appends a second requirement with a connective. The second requirement must be new, independent, verifiable, and absent from the gold criterion, and the machine check requires a connective joining two substantial clauses. Compounding therefore adds a requirement; it does not merge two existing gold criteria. The negating prompt wraps the unchanged requirement in a single outer negation, with ``does not omit X'' as its example form, and the rewrite must pass a mutual-entailment check against the gold criterion (line 9 of Algorithm~\ref{alg-1}). Negating therefore tests a meaning-preserving double negative, not a change of polarity. Subjectivizing replaces checkable details with degree words such as ``clear'' or ``appropriate'', and context removal replaces a concrete value with a referring expression such as ``the correct''. The companion snapshot contains the released gold and rewritten criteria in \nolinkurl{data/rubrics.jsonl} and \nolinkurl{data/mutations.jsonl}.

\subsection{Human Review of Rewritten Criteria}\label{app-b3}

Round 1 audited a stratified 20\% sample per operator, 565 units in total (compounding 229, subjectivizing 150, context removal 41, negating 97, coarsening 48 groups). Failure rates with Wilson 95\% intervals \citep{wilson1927} were: compounding 6.1\%~[3.7,~10.0] and negating 2.1\%~[0.6,~7.2] (both passing the 10\% threshold); subjectivizing 16.0\%~[11.0,~22.7], context removal 29.3\%~[17.6,~44.5], and coarsening 20.8\%~[11.7,~34.3] (all three failing); 11.0\% overall (62/565). Round 2 reviewed all remaining units of the three failing operators, 953 in total (subjectivizing 598, context removal 163, coarsening 192 groups), with failure rates of 18.1\%, 16.6\%, and 13.0\%, 16.8\% overall (160/953). For all three operators the full-review value falls within the Round 1 interval or below it. All 565 sampled units had already passed the model audit, which under-detected three kinds of defect: subjectivizing that adds a quality dimension absent from the gold criterion, context removal whose deleted value can be recovered from common sense or from examples later in the criterion, and coarsening that drops one of the gold dimensions from the whole group. The per-operator counts (number generated, minus the number removed at each check) are compounding 1,144$-14$, subjectivizing 748$-24-108$, context removal 204$-12-27$, negating 481$-2$, and coarsening 240$-10-25$ groups. Under the 10\% threshold, subjectivizing, context removal, and coarsening were escalated to full review, while compounding and negating passed the sample audit only, with residual failure rates of 6.1\% and 2.1\%.

\subsection{Judge Panel, Prompts, and Judging Setup}\label{app-b4}

The 9 models in our panel cover 6 families: Anthropic (claude-opus-5 flagship / claude-haiku-4.5 lightweight), OpenAI (gpt-6-astra / gpt-5.5), DeepSeek (V4-Pro / V4-Flash), ByteDance (doubao-seed-2.1-pro), Zhipu (GLM-5.2), and xAI (Grok-4.6); each of the first three families has a flagship and a lightweight tier. The main judging prompt (P0 below) is a Chinese template that judges one criterion at a time and reasons before judging, at temperature 0 with a maximum output length of 8,000 tokens (reasoning content of thinking models counts toward this limit). The two alternative prompts of Section~\ref{sec-r-robust} are P1 (reasoning chain removed) and P2 (follow the intent of the criterion). They are word-for-word identical to P0 in ``judge only what the response writes'', in the conditions for ``cannot assess'', and in the output format. Model names are the identifiers requested from the API endpoints. The verbatim prompts, the requested identifiers, and the collection dates are described at the end of this section.

Two models tied to data construction, gpt-5.6-sol (which drafted gold criteria) and Gemini 3.7 Flash (of the same family as a pre-screen model), judged the complete set but were replaced in the panel by gpt-6-astra and doubao-seed-2.1-pro to limit circularity (Appendix~\ref{app-b5}). Three further candidates were not included for operational reasons: one was stopped for low throughput, one did not return a verdict on every item, and one cannot be run at temperature 0.

The seven models kept from the first run judged the complete set on 2026-08-30 to 08-31, and gpt-6-astra and doubao-seed-2.1-pro on 2026-09-24 to 2026-09-25. For each judge, the verdicts on all versions were collected in the same period, so comparisons across versions are not affected by this gap.

\textbf{Prompts, identifiers, and collection dates.} The companion repository stores the Chinese judging templates P0--P2 in \nolinkurl{prompts/} and the rewrite generation and audit templates in \nolinkurl{experiments/data_construction/} (scripts 22, 25, 44, and 45) \citep{li2026repo}. The English judging prompt of Appendix~\ref{app-e} is \nolinkurl{prompts/percriterion_cot_en_v1.md}. P1 and P2 differ from P0 in exactly one line each. Each prompt is sent as a single user message with no system message. The task prompt is truncated to its first 3,000 characters in the generation and audit prompts and is not truncated in the judging prompts. Generation runs at temperature 0.7 and the audits at temperature 0.2, with at most 2,000 output tokens for M1--M5 and 16,384 for M0 (the judge settings are given above). Mutations also pass rule-based machine checks, which are code in the generation script. The released verdict files in \nolinkurl{results/judge/} identify the requested models and record the call dates.

\subsection{Overlap Between Data Construction and the Judge Panel}\label{app-b5}

Data construction and the judge panel overlap in six places. \textbf{claude-opus-5} (in the panel) generated all 240 strong-tier responses; in the panel's common subset of 4,867 items, 2,416 (49.6\%) judge a response it wrote. It was also the sole audit model for the mutation audit (3,776 units) and the M0 equivalence audit (261 units); 954 of the 3,776 units are regenerated rewrites that it audited again. \textbf{GLM-5.2} (in the panel) was one vote in the three-way candidate pre-screen, and the 1,314 criteria finalized by consensus were set by the majority of these three; leave-one-out shows that removing it changes the criterion set of 172 of the 198 consensus-finalized tasks. \textbf{gpt-5.6-sol} (not in the panel) drafted 442 of the 1,581 final criteria (28.0\%). \textbf{Kimi K3} (not in the panel) was also one vote in the three-way pre-screen. \textbf{Fable 5} (never a judge) drafted 1,139 of the final criteria (72.0\%), so the bulk of the gold criteria comes from an Anthropic-family model while the panel contains two Anthropic judges. \textbf{gpt-5.2} (never a judge) generated all mutations and paraphrases and belongs to the same family as the panel's two OpenAI judges; the re-check with an alternative rewrite generator is in Appendix~\ref{app-d9}.

A judge may favor responses or criteria it helped produce \citep{panickssery2024selfpref}. For each involved judge we compare its agreement with humans across strata defined by its participation, then subtract the mean of the same contrast for the other eight judges. This comparison describes relative agreement and can also reflect differences in ability across strata. The strong responses all come from one generator, even in analyses that exclude it from judging.

The three relative agreement contrasts use the 4,867 items in the common subset of all nine judges. We use the same 2,000 task-cluster resamples for each judge to obtain 95\% intervals. claude-opus-5's excess agreement difference is +0.25 [$-0.73$, +1.28] percentage points on the strong-tier responses it generated and $-0.19$ [$-1.13$, +0.74] percentage points on mutated texts that passed its audit. GLM-5.2's is $-0.32$ [$-1.71$, +1.07] percentage points on criteria finalized through its own pre-screen. For reference, computed the same way for the other 8 judges, the largest absolute excess difference is 1.85 percentage points. All three 95\% intervals contain 0, with the largest upper end at +1.28 percentage points. These comparisons can also reflect model-specific ability differences between strata. They describe relative agreement patterns under this panel and do not identify the magnitude of favoritism or place an upper bound on family-wide bias.

Two notes on these checks. For GLM-5.2 the comparison stratum is not free of the pre-screen: the 267 author-chosen criteria were selected from candidates pre-ticked by the same three models, and the check covers the 1,911 gold items, the only ones that can be linked to a finalization source. The generating model of the mutated texts, gpt-5.2, is identified from the generation configuration and the run records.

\subsection{Annotators, Annotation Procedure, and Ethics}\label{app-b6}

All human judgments were made by professional data annotators. All annotators hold a bachelor's or master's degree, are 20--30 years old, and include both women and men. Before taking part, annotators signed a work agreement, a confidentiality agreement, and an informed-consent form. Annotators were paid approximately the local average wage. The study underwent ethics review. The annotation tasks involve no personal information about the annotators. The released data replace annotator identities with anonymous IDs.

\textbf{Annotation procedure.} All groups used the same single-question interface: it shows the user request, one response, and one criterion; the annotator chooses met, not met, or cannot assess, gives a confidence of 1--3, and must write a reason when choosing cannot assess. The written instructions ask annotators to judge only what the response actually writes, to apply the criterion as written rather than add, relax, or tighten conditions, and to judge awkward or poorly written criteria in the same way rather than choose cannot assess. The interface itself reminds annotators of the first rule; from the retest group onward the task description given to every group also states the remaining rules explicitly, together with three more: do not look up outside sources, do not consult any LLM, and do not discuss questions with other annotators. Annotators were not told where the questions came from, how they were grouped, or that some criteria had been rewritten. Before the main batches, a 100-item trial batch with five annotators per item was used to check the procedure, the interface, and the export. From the fixed-pool subset onward, quality-control questions with reference answers were mixed into each group's questions and looked the same as the other questions; in the pilot round, platform quality checkers instead reviewed a subset of items. The reference answers were fixed in advance; only items that could be decided without hesitation were kept, each with a written justification. Appeals against quality-control verdicts were answered by quality-control staff using these justifications, and reference answers found wrong on review were corrected. Quality-control results did not change or remove any vote: every final label is the majority of the votes as cast. Appendix~\ref{app-b7} summarizes the roles and sample sizes of the four groups.

\subsection{Data Subsets, Sample Sizes, and Inference}\label{app-b7}

\textbf{Items.} The 1,581 gold criteria cover 240 tasks, with five to seven in 239 tasks and four in one. Each criterion is paired with one strong and one weak response; generation of criteria and responses and the construction and human review of mutations are in Appendices~\ref{app-b1}, \ref{app-b2}, and \ref{app-b3}. The complete judgment set has 8,752 items: gold 3,162, compounding 2,257, subjectivizing 1,232, context removal 326, negating 958, coarsening 817. These counts include only items with a binary verdict from all 9 judges: of the 8,762 constructed items, 10 (compounding 3, context removal 4, coarsening 3) received at least one ``cannot assess'' and are excluded; 8 of them are human-labeled (context removal 4, coarsening 3, compounding 1), which is why the judges' common subset of the 4,875 human-labeled items has 4,867 items.

\textbf{Human verdicts.} Human verdicts come from four disjoint annotator groups, named by purpose the primary group, the retest group, the paraphrase-control group, and the ranking-anchor group; the first three correspond to the three uses in Section~\ref{sec-data}, and the ranking-anchor group is used only in Appendix~\ref{app-d3}. The primary group covers 4,875 items (gold 1,911, compounding 754, subjectivizing 649, context removal 330, negating 622, coarsening 609). Each item was judged independently by 5 annotators; the final label is the majority vote, and all votes are kept. Of these, 3,999 items come from 8 disjoint 5-annotator pools, 40 annotators in total (the fixed-pool subset of Section~\ref{sec-data}). The agreement cost (average marginal effect, Appendix~\ref{app-c6}) uses only this subset because it admits pool fixed effects. The other 876 items come from the pilot round (including the 100-item trial batch) and were judged by annotators outside these 8 pools with the same interface. Below, ``primary group'' always means all 4,875 items. On the fixed-pool subset, nominal three-category (met / not met / cannot assess) Krippendorff's $\alpha$ \citep{krippendorff2018} is 0.462 [0.427, 0.495], and 74.9\% of these items have five identical votes in the three-category summary. The main panel comparison and the follow-up require five valid binary votes for an item to enter the 5:0 stratum. The retest group is 25 annotators who do not overlap with the primary group. Its 239 units were selected by stratifying on the consensus strength of the primary group's gold votes. Annotators judged their gold criteria repeatedly at different times and also judged the compounding and subjectivizing versions in random order, yielding 1,175 gold test--retest pairs, 1,180 gold--compounding pairs, and 1,168 gold--subjectivizing same-person pairs; all 239 units have at least 2 annotators under both versions. The paraphrase-control group is two 5-annotator pools that judged gold and M0 versions, counterbalanced across criterion families, on 232 of the retest group's units (140 tasks); 2 M0 criteria that failed human equivalence certification are excluded from the main analysis, leaving 230 units. The first three groups all judged the paraphrase-control group's 232 gold items (140 tasks); the retest group's 239 retest gold items span 144 tasks and include all 232 of these. The ranking-anchor group is 30 annotators who overlap with none of the first three groups, in 6 pools of 5. Each pair of pools forms a closed block that judged, counterbalanced, the gold and compounding versions of the responses of 8 evaluated models on 20 tasks (each pool judges one task half under gold and the other under compounding, 480 items in total, plus 25 quality-control questions with known answers); the 6 pools cast 15,150 votes. Annotator background, agreements, informed consent, and the annotation procedure are in Appendix~\ref{app-b6}. Per-vote human verdicts and judge verdicts are released with our repository \citep{li2026repo}.

\textbf{Judge verdicts.} The panel is 9 models from 6 families (Appendix~\ref{app-b4}), at temperature 0, judging each item of the complete judgment set once; the overlap between judges and data construction and the magnitude of its effect are in Appendix~\ref{app-b5}. Repeated verdicts use $R\approx 5$ and come in two sets: one covers the gold and M0--M5 versions and is used for run-to-run variability and invariance; the other covers the same-person units in the gold, M0, compounding, and subjectivizing versions and is used for sensitivity. Together they comprise 14,365 (judge, item) combinations, covering gold 501, M0 282, compounding 308, subjectivizing 296, context removal 75, negating 75, and coarsening 60 items; these items were chosen for the uses above and are not a random subset of the complete judgment set. The 230 units of the paraphrase control also have 5 verdicts from each of the 9 judges on both the gold and M0 versions; with them, 482 units have repeated verdicts under both gold and M0 (Table~\ref{tab-B1}). The 4 representative judges take 1 model from each of 4 families, the one in that family with the highest agreement with the human majority: gpt-6-astra, claude-opus-5, DeepSeek-V4-Flash, and GLM-5.2; downstream rankings and judging-prompt robustness use only these 4 judges. For downstream rankings we solicited responses from nine models on 240 tasks. One task lacked a response from Gemini 3.1 Pro Preview. The 2,159 available responses yield 43,111 items. The model that generated all rewrites is also one of the evaluated models, so the main analysis excludes it, leaving 8 evaluated models; the 9-model results are a robustness check. For judging-prompt robustness, 9,246 items were re-judged with 3 judging prompts $\times 4$ representative judges. These verdicts were collected about two months after the complete judgment set, and a rerun with the same prompt, judge, and item agrees with the original verdict of the complete judgment set 96.5\% [96.2, 96.8] of the time, so comparisons between prompts are made only within this set of contemporaneous verdicts. In the complete judgment set and in the repeated verdicts on the retest group's items, every call returned a verdict; in the complete set, 1,515 verdicts (1.9\%) were recovered by a fallback parser because the JSON block was malformed. In each of the other judging arms used in this paper, at most 0.14\% of calls ended as a refusal, an invalid output, or a call error, and these calls are dropped. Judge outputs of ``cannot assess'' on human-labeled analysis items number 15 (0.034\%), at most 11 (0.37\%) for context removal; they are dropped from the analysis. Counting them as ``disagrees with humans'' instead changes the point estimate of the agreement cost of context removal from $-0.89$ to $-1.27$ percentage points and changes the other operators by no more than 0.06. Human ``cannot assess'' votes number 25 of the 19,995 votes in the fixed-pool subset, spread over 25 items with at most 1 each; $\hat{q}$ and the majority are computed from binary votes only, so these 25 items have only 4 valid votes.

\textbf{Inference.} Unless noted otherwise, intervals are 95\% percentile task-cluster bootstrap intervals with 2,000 resamples; for paired differences we compute both estimates on the same resampled tasks and subtract them within each resample. Because annotator pools and judges are not resampled, the intervals are conditional on these annotators and these 9 judges. Simulations with known truth show that, in an idealized setting satisfying A1--A4, the actual coverage of this bootstrap is about 93\%, 1.5--2 percentage points below nominal (a calibration in simulated data, not the exact coverage of each interval reported here). Under this design's crossed annotator pools and non-random repeated subset, the coverage of $\hat{\sigma}^2_{\eta}$ is 85\%--95\%; $\hat{\sigma}^2_{\xi}$ and $\hat{\sigma}^2_{\epsilon}$ rely on the repeated subset and are approximate (Appendix~\ref{app-c5}).

\textbf{Data subsets.} Table~\ref{tab-B1} maps each estimate to the data it uses. Of the 8,762 constructed items, 8,752 have a binary verdict from all 9 judges (the complete judgment set); 4,875 are labeled by the primary group, of which 4,867 are in the complete judgment set. Estimates on the 4,875 items use whatever judge verdicts exist (available-case): the 8 items outside the complete judgment set lack a binary verdict from 1 judge (6 items), 3 judges (1 item), or 6 judges (1 item), and the numbers of judge--item records given below count only existing verdicts. Estimates on 4,867 items or their subsets require all 9 judges. The 431-item cross-reference check requires an odd number of valid retest votes. It shares 224 gold items with the 232-item analysis across three annotator groups, which also includes eight items with four valid retest votes. The 1,182-item add-vote study is a separate follow-up drawn from the fixed-pool subset (Appendix~\ref{app-d7}).

\begin{table*}[htbp]
\centering
\caption{Estimates, the data subsets they use, and their sizes (items unless noted).}\label{tab-B1}
\small
\begin{tabularx}{\textwidth}{@{}>{\raggedright\arraybackslash}X>{\raggedright\arraybackslash}Xr@{}}
\toprule
Estimate & Data subset & $n$ \\
\midrule
Four-layer decomposition (Section~\ref{sec-r-decomp}, Figure~\ref{fig-3}) & Items labeled by the primary group, available verdicts of 9 judges: 4,870--4,875 items per judge, 4,868--4,875 per judge pair & 4,875 \\
Agreement cost as AME (Section~\ref{sec-r-decomp}, Figure~\ref{fig-D4}(a)); vote-pattern stratification (Section~\ref{sec-r-coerror}) & Fixed-pool subset, available verdicts of 9 judges (35,976 judge--item records) & 3,999 \\
Raw agreement difference and its split by Eq.~\eqref{eq-C14} (Section~\ref{sec-r-decomp}, Figure~\ref{fig-D4}(b), Appendix~\ref{app-d5}) & Items labeled by the primary group, available verdicts of 9 judges (43,860 judge--item records); recomputed on the fixed-pool subset alone (3,999) & 4,875 \\
Removal by the majority, co-error ratio (Section~\ref{sec-r-coerror}) & Human-unanimous items among the 4,867 with all 9 judges, pooled over versions (gold alone) & 3,722 (1,496) \\
Co-error with another group deciding errors (Section~\ref{sec-r-coerror}) & Items shared by the primary and retest groups with three or five valid retest votes & 431 \\
Co-error with the enlarged human reference (Section~\ref{sec-r-coerror}, Appendix~\ref{app-d7}) & Stratified sample of the fixed-pool subset with up to four new 5-annotator pools per item (unanimous in the primary group) & 1,182 (796) \\
Invariance under paraphrase (Section~\ref{sec-r-inertia}) & Units with repeated judge verdicts under gold and M0 & 482 \\
Paraphrase human control (Section~\ref{sec-r-inertia}) & Paraphrase-control units & 230 \\
Judge excess, M1 and M2 (Section~\ref{sec-r-inertia}) & Repeated verdicts on gold, the target rewrite, and M0 & 294 and 285 units \\
Human changes, M1 and M2 (Section~\ref{sec-r-inertia}) & Primary group, paired versions across pools. M0 uses the separate control above. & 467 and 438 units \\
Following coefficient, M1 and M2 (Section~\ref{sec-r-sensitivity}) & Same-annotator paired units & 239 \\
Test--retest flips (Section~\ref{sec-r-human}) & Gold items re-judged by the same annotator (pairs) & 1,175 \\
Shared deviation under three groups (Section~\ref{sec-r-human}) & Gold items labeled by all three groups & 232 \\
Judging-prompt robustness (Section~\ref{sec-r-robust}) & Items re-judged under P0--P2 by 4 judges (unanimous) & 9,246 (3,689) \\
Generator robustness (Section~\ref{sec-r-robust}) & Paired units after human review & 1,167 \\
Downstream rankings (Section~\ref{sec-r-ranking}) & Tasks $\times 8$ evaluated models, 4 judges & 95--235 tasks per version (Table~\ref{tab-D2}) \\
Human ranking anchor (Appendix~\ref{app-d3}) & Tasks of the ranking-anchor group $\times 8$ models & 58 tasks \\
Judge--physician disagreement (Appendix~\ref{app-e}) & HealthBench criterion--response pairs & 1,497 \\
\bottomrule
\end{tabularx}
\end{table*}

\section{Methodological Details and Proofs of the Propositions}\label{app-c}

This appendix follows the order of Section~\ref{sec-measure}. Appendices~\ref{app-c1}--\ref{app-c3} give the estimators behind the three measures of change (Sections~\ref{sec-inertia}--\ref{sec-ranking}). Appendices~\ref{app-c4} and \ref{app-c5} derive the four-layer decomposition of Section~\ref{sec-decomp} and state the identification results with their proofs, and Appendix~\ref{app-c6} defines the agreement cost reported in Section~\ref{sec-r-decomp}. Appendix~\ref{app-c7} gives the null model of Section~\ref{sec-null}, the two other references, and the shape assumptions, and Appendix~\ref{app-c8} extends the null model to votes that are correlated within a pool. The companion repository provides code for the released analyses \citep{li2026repo}. Unless noted otherwise, intervals are task-cluster percentile bootstrap intervals; criteria under one task share the prompt and response. This choice does not resample annotator pools or judges, so the intervals are conditional on these annotators and judges.

\subsection{\texorpdfstring{Excess Flips (Section~\ref{sec-inertia})}{Excess Flips (Section 4.1)}}\label{app-c1}

This section and the next define the two dependent variables that characterize rewrite effects: the invariance violation behind the excess flips of Section~\ref{sec-inertia}, and the sensitivity that the following coefficient of Section~\ref{sec-sensitivity} measures. Both build on the pass probabilities $p_j$ and $q$ of Section~\ref{sec-measure} and differ in their reference. Invariance takes the same judge's pass probability under the gold criterion as the reference; the measure is computed for every rewrite that forms units and is read as a violation of invariance only where the rewrite is designed not to change what the criterion asks for. Sensitivity takes the change in the human pass probability under the same rewrite as the reference and does not presuppose whether the rewrite should change the verdict. Table~\ref{tab-C1} summarizes the reference, applicable operators, and data source of the two dependent variables and of the agreement cost; estimation of the agreement cost is in Appendix~\ref{app-c6}.

\begin{table*}[htbp]
\centering
\caption{Measure, reference, applicable operators, and data source of the two dependent variables and of the agreement cost.}\label{tab-C1}
\small
\begin{tabularx}{\textwidth}{@{}l>{\raggedright\arraybackslash}X>{\raggedright\arraybackslash}Xl>{\raggedright\arraybackslash}X@{}}
\toprule
Dependent variable & Measure & Reference & Operators & Data \\
\midrule
Invariance & Mean squared change of the judge pass probability relative to the gold version & The same judge's pass probability under the gold criterion & M0--M4 & Repeated verdicts (Section~\ref{sec-data}) \\
Sensitivity & Following coefficient and over-reaction of the judge pass probability change on the human pass probability change & Change in the human pass probability & M0, M1, M2 & Human verdicts from same-person pairs and M0, plus repeated verdicts on the same units (Section~\ref{sec-data}) \\
Agreement cost & Average marginal effect on judge--human agreement for each tested recipe versus gold & Human majority & M1--M5 & Available verdicts from nine judges on the 3,999-item fixed-pool subset (35,976 judge--item records), paired with the primary group's majority labels \\
\bottomrule
\end{tabularx}
\end{table*}

\textbf{Definitions.} We use the units $u$ and items $u_v$ of Section~\ref{sec-operators}. Coarsening does not form units, so it enters only the agreement cost and downstream rankings. Because ``cannot assess'' is not counted as a verdict (Section~\ref{sec-data}), the number of verdicts $R_j(u_v)$ available for judge $j$ on item $u_v$ may be below the planned number, and it can differ across versions of the same unit. Both dependent variables build on the changes $\delta_j(u,k)$ and $\delta_{\mathrm{H}}(u,k)$ of Eq.~\eqref{eq-1}. Let $\hat{p}_j(u_v)$ be the fraction of ``met'' among these $R_j(u_v)$ verdicts. The estimate of the invariance violation on unit $u$, with binomial noise removed on both sides, is

\begin{equation}\label{eq-C1}
\begin{split}
\hat{V}_j(u,k)={}&[\hat{p}_j(u_{\mathrm{M}k})-\hat{p}_j(u_{\mathrm{gold}})]^2\\
&-\frac{\hat{p}_j(u_{\mathrm{M}k})(1-\hat{p}_j(u_{\mathrm{M}k}))}{R_j(u_{\mathrm{M}k})-1}\\
&-\frac{\hat{p}_j(u_{\mathrm{gold}})(1-\hat{p}_j(u_{\mathrm{gold}}))}{R_j(u_{\mathrm{gold}})-1}
\end{split}
\end{equation}

Both sides require $R_j\ge 2$. $\hat{V}_k$ is the mean of $\hat{V}_j(u,k)$ over judges and units. It estimates the invariance violation $V_k$, the mean of the squared change in pass probability over judges and units; $V_0$ is its value for paraphrase. $\hat{V}_k$ is computed for M0--M4 (coarsening forms no units). Compounding adds a requirement by construction, so its excess over paraphrase is read as the effect of the rewrite and not as a violation of invariance.

Eq.~\eqref{eq-C1} removes the noise on both sides with unbiased estimates of the binomial variance, and the gold and rewritten verdicts come from mutually independent calls, so it is an unbiased estimate of $\delta_j(u,k)^2$. It can be negative on a single unit and is not truncated when we report the mean over judges and units, because truncation would bias the mean upward.

$V_k-V_0$ compares the size of the verdict change under a tested recipe with the change under paraphrase, pairing units with repeated verdicts from the same judge in both arms. The size of the edit can contribute to this contrast. Appendix~\ref{app-d1} checks its sensitivity to a character-level measure of edit size. Section~\ref{sec-sensitivity} separately compares signed judge and human changes.

Prior work usually reports the flip rate $\hat{\Delta}_j(u,k)$, the fraction of pairs that differ when the verdicts on the two versions are paired. Its expectation is $\delta_j(u,k)^2$ plus the binomial variances of the two versions; the latter two terms are unrelated to the rewrite, and for a unit with pass probability near 0.5 the expectation is near 0.5 even if the rewrite has no effect. Subtracting from the flip rate the mean of the pairwise disagreement rates $\hat{\theta}_j$ of the repeated verdicts on the two sides yields exactly Eq.~\eqref{eq-C1}. For comparison with prior work \citep{weng2026policy}, Section~\ref{sec-results} also reports the net flip rate, which subtracts only the rerun disagreement on the gold side and still contains the difference between the two sides' noise. If both the rewrite and the paraphrase term subtract only the gold side, the excess equals the difference of the two flip rates and still contains the difference in run-to-run variability between the two versions on the rewrite side. Section~\ref{sec-results} therefore uses as its main specification the excess with run-to-run variability removed on both sides: each term subtracts $[\hat{\theta}_j(u_{\mathrm{gold}})+\hat{\theta}_j(u_{\mathrm{M}k})]$/2 (likewise for M0), differenced only on units where the same judge has repeated verdicts for gold, $\mathrm{M}k$, and M0, in which case the excess equals $\hat{V}_k-\hat{V}_0$.

\subsection{\texorpdfstring{Following Coefficient (Section~\ref{sec-sensitivity})}{Following Coefficient (Section 4.2)}}\label{app-c2}

Sensitivity is measured by the following coefficient $\beta$ of Eq.~\eqref{eq-3}. Below, $s_u$ and $s^2_u$ are the sample covariance and sample variance across units, and $\operatorname{mean}_u$ is the mean across units. $\hat{\delta}_{\mathrm{H}}$ contains measurement noise, so a direct regression biases the slope toward zero; subtracting its noise variance $\hat{\sigma}^2_{\mathrm{H}}$ (the mean of per-unit noise variances; see ``Noise estimation'' below) from the denominator is the attenuation correction:

\begin{equation}\label{eq-C2}
\begin{gathered}
\beta=\frac{\operatorname{Cov}_u[\delta_{\mathrm{L}}(u),\delta_{\mathrm{H}}(u)]}{\operatorname{Var}_u[\delta_{\mathrm{H}}(u)]} \\
\hat{\beta}=\frac{s_u(\hat{\delta}_{\mathrm{L}}(u),\hat{\delta}_{\mathrm{H}}(u))}{s^2_u(\hat{\delta}_{\mathrm{H}}(u))-\hat{\sigma}^2_{\mathrm{H}}}
\end{gathered}
\end{equation}

Noise on the judge side appears only in the dependent variable, and given the unit the noise on the two sides is independent, so it causes no bias. If human verdicts barely change on the units considered, the denominator is near 0 and $\beta$ is not identified; we therefore report $\hat{\beta}$ only when the bootstrap interval of the denominator excludes zero, and otherwise report the partial-identification interval of Proposition C1 below.

Over-reaction is summarized by two quantities:

\begin{equation}\label{eq-C3}
\begin{gathered}
\bar{\omega}=\mathrm{E}_u[\omega(u)] \\
\sigma^2_{\omega}=\operatorname{Var}_u[\omega(u)] \\
\widehat{\bar{\omega}}=\operatorname{mean}_u\hat{\delta}_{\mathrm{L}}(u)-\hat{\beta}\operatorname{mean}_u\hat{\delta}_{\mathrm{H}}(u) \\
\hat{\sigma}^2_{\omega}=s^2_u(\hat{\omega}(u))-\bar{\sigma}^2_{\mathrm{L}}-\hat{\beta}^2\hat{\sigma}^2_{\mathrm{H}} \\
\hat{\omega}(u)=\hat{\delta}_{\mathrm{L}}(u)-\hat{\beta}\hat{\delta}_{\mathrm{H}}(u)
\end{gathered}
\end{equation}

The mean $\bar{\omega}$ measures systematic over-reaction, i.e., judges shifting as a whole in one direction under a class of rewrites. The excess variance $\sigma^2_{\omega}$ measures individual over-reaction, the part of the across-unit spread of judge changes, net of noise on both sides, that the human change does not explain; $\bar{\sigma}^2_{\mathrm{L}}$ is the unit mean of the judge-side noise variance. The estimate $\hat{\sigma}^2_{\omega}$ of the excess variance can be negative in small samples and is not truncated. M0 violates no property, so its $\omega$ measures over-reaction caused by paraphrasing; property-specific over-reaction is the difference in $\omega(u)$ between the $\mathrm{M}k$ and M0 regressions, differenced unit by unit on the same set of units.

\textbf{Noise estimation.} On the judge side, the noise variance of a single judge's change is the sum of $\hat{p}(1-\hat{p})/(R-1)$ over the two versions, averaged over the panel and divided by $J$. On the human side, with same-person pairs, each annotator's verdict on the rewritten version minus their gold verdict (averaged over retests) is that annotator's change, and $\hat{\delta}_{\mathrm{H}}(u)$ is the unit mean of these changes. The noise variance of unit $u$ is the sample variance of these changes within the unit divided by the number of annotators $r(u)$. We use only units with $r(u)\ge 2$ and do not pool variances across units, so we need not assume that within-unit spread is unrelated to the number of annotators. It includes the binomial noise of both versions and differences between annotators. The disagreement between the same annotator's two gold verdicts is reported only as the test--retest flip rate and is not used for correction, because it is measured at the gold pass probability and does not include differences between annotators. The two M0 versions come from different annotators, so their noise variance is the sum of the binomial variances of the two sides' proportions, after first removing pool effects by the counterbalancing.

\textbf{Scope and intervals.} Sensitivity is estimated only for M0, M1, and M2, which have same-person pairs or M0 human verdicts; human verdicts for M3 and M4 are mixed with between-pool differences and are only described. Unless noted otherwise, intervals come from the task-cluster bootstrap; criterion families under one task share the same response.

\textbf{Proposition C1 (Identification of the following coefficient).} At the unit level let

\begin{equation}\label{eq-C4}
\begin{gathered}
\hat{\delta}_{\mathrm{H}}(u)=\delta_{\mathrm{H}}(u)+\nu_{\mathrm{H}}(u), \\
\hat{\delta}_{\mathrm{L}}(u)=\beta\,\delta_{\mathrm{H}}(u)+\omega(u)+\nu_{\mathrm{L}}(u)
\end{gathered}
\end{equation}

where $\nu_{\mathrm{H}},\nu_{\mathrm{L}}$ are the measurement noise on the two sides, the four terms are pairwise uncorrelated (in this proposition unsubscripted $\operatorname{Var}[\cdot],\operatorname{Cov}[\cdot]$ are taken over both the draw of units and the verdicts), and the judge noise variance is known. Let $C=\operatorname{Cov}[\hat{\delta}_{\mathrm{L}},\hat{\delta}_{\mathrm{H}}],V_{\mathrm{H}}=\operatorname{Var}[\hat{\delta}_{\mathrm{H}}],V_{\mathrm{L}}^*$ be $\operatorname{Var}[\hat{\delta}_{\mathrm{L}}]$ net of judge noise, and $V_{\mathrm{H}}^*=\operatorname{Var}[\delta_{\mathrm{H}}]=V_{\mathrm{H}}-\sigma^2_{\mathrm{H}}$ (the denominator of Eq.~\eqref{eq-C2}; the ``denominator'' of Section~\ref{sec-sensitivity} refers to it). (a) Using only second moments, and apart from the degenerate case $C^2=V_{\mathrm{H}}V_{\mathrm{L}}^*,\beta$ is point-identified if and only if $V_{\mathrm{H}}^*>0$ and the human noise variance $\sigma^2_{\mathrm{H}}$ is identified, in which case $\beta=C/(V_{\mathrm{H}}-\sigma^2_{\mathrm{H}})$; with same-person pairs, $\sigma^2_{\mathrm{H}}$ is identified from within-unit spread, which requires $r(u)\ge 2$. (b) Without knowledge of $\sigma^2_{\mathrm{H}},C>0$ implies $\beta\in[C/V_{\mathrm{H}},V_{\mathrm{L}}^*/C]$, the forward and reverse regression bounds (the Frisch interval; for the generalization see \citealp{klepper1984}), whose two ends correspond to $\sigma^2_{\mathrm{H}}=0$ and $\operatorname{Var}[\omega]=0$; units with a single annotator need not be discarded. (c) Because the denominator $V_{\mathrm{H}}^*$ can be arbitrarily close to 0, any valid confidence set for $\beta$ must be unbounded with positive probability \citep{gleser1987,dufour1997}; the Fieller set \citep{fieller1954} is unbounded when the denominator is not significant and meets this requirement, whereas a percentile interval taken over resamples with a positive denominator does not. The sign of $\beta$ equals that of $C$ and is determined directly from the interval of $C$.

\textbf{Proof sketch of Proposition C1.} By uncorrelatedness, $C=\beta V_{\mathrm{H}}^*,V_{\mathrm{H}}=V_{\mathrm{H}}^*+\sigma^2_{\mathrm{H}}$, and $V_{\mathrm{L}}^*=\beta^2V_{\mathrm{H}}^*+\sigma^2_{\omega}$: three equations in four unknowns. (a) With $\sigma^2_{\mathrm{H}}$ known, solve for $V_{\mathrm{H}}^*$ and $\beta$; when $V_{\mathrm{H}}^*=0,\beta$ is arbitrary. Our $\delta_{\mathrm{H}}$ is a mean of binary differences, so higher moments are unreliable and we use only second moments; necessity holds only in this sense. (b) $\sigma^2_{\mathrm{H}}\ge 0$ and $\sigma^2_{\omega}\ge 0$ give $|\beta|\ge|C|/V_{\mathrm{H}}$ and $|\beta|\le V_{\mathrm{L}}^*/|C|$, respectively, the forward and reverse regression bounds \citep{klepper1984}. (c) $\beta=C/V_{\mathrm{H}}^*$ is discontinuous at $V_{\mathrm{H}}^*=0$, and the theorem of \citet{gleser1987} applies directly. The human noise variance is not pooled across units: the weights of a pooled estimate fall only on units with $r(u)\ge 2$, and when within-unit spread varies with $r(u)$ the correction is biased. $\blacksquare$

\textbf{Reporting rule.} Accordingly, sensitivity is reported by the following rule: when the lower end of the denominator's interval exceeds 0, report $\hat{\beta}$ and its Fieller set; otherwise report only the Frisch interval over all units, the interval for $C$, and the intersection of the Fieller set with the sign of $C$. Screening on ``the lower end of the denominator's interval is positive'' tends to pick samples whose denominator is large by chance, so $\hat{\beta}$ that passes the screen is biased toward zero (more so the smaller the variance of the human change; the simulation at the end of this section gives the magnitude), and the point estimate should be read together with the Frisch interval.

\textbf{Simulations.} In the sensitivity simulations, when the variance $V_{\mathrm{H}}^*$ of the human change is small, $\beta$ is not identifiable: with a correctly specified model, $V_{\mathrm{H}}^*=0.01$, and annotators per unit ranging over 1--5 with most at 1--2 (matching the early distribution of the same-person compounding data), only about 7\% of datasets have a denominator interval with lower end above 0 (the unpooled main specification; about 4\% in the pooled specification). Among datasets that pass the screen, the median $\hat{\beta}$ is 0.11 (0.10 pooled) against a true value of 0.5, a bias toward zero created by the screening itself. In all scenarios, the outer envelope of the Frisch interval (the union of the 95\% bootstrap intervals of its two endpoints) covers the truth at least 96\% of the time, and the Fieller set in the unpooled specification covers about 93\%--97\%. The Frisch interval is robust only to errors in estimating human noise, not to model misspecification such as correlation between $\omega$ and $\delta_{\mathrm{H}}$, which the simulations do not cover.

\subsection{\texorpdfstring{Downstream Rankings and Systematic Shift (Section~\ref{sec-ranking})}{Downstream Rankings and Systematic Shift (Section 4.3)}}\label{app-c3}

\textbf{Downstream rankings.} A rewrite that changes only individual verdicts need not change the ranking of evaluated models. We therefore have the evaluated models answer all tasks and score each criterion by its polarity: a positively phrased criterion scores 1 when the verdict is met, a criterion that names a fault scores 1 when the verdict is not met, and every other verdict scores 0. The task score is the mean over the criteria of the task, and the model score is the mean of task scores with tasks weighted equally (the score of evaluated model $\ell$ is $S_{\ell}$). We compare three sets of verdicts: the reference verdicts Ref under gold criteria; $\mathrm{Rew}_v$, in which only the rewritten criterion family is replaced by version $v$; and $\mathrm{Rej}_v$, in which the gold criteria at the same positions as in $\mathrm{Rew}_v$ are re-judged once unchanged (a second independent set of verdicts besides the reference). The statistic $W$ takes two forms. One is the within-task winner reversal rate. Reference ties are excluded from its denominator. Ties in the comparison arm remain in the denominator and are tallied separately from reversals. Score differences of magnitude less than $10^{-9}$ are treated as ties to account for floating-point rounding. The other is the across-model standard deviation of the score shift, $\mathrm{SD}_{\mathrm{shift}}=\mathrm{sd}_{\ell}$[$S_{\ell}(\mathrm{Rew}_v)-S_{\ell}$(Ref)] ($\mathrm{sd}_{\ell}$ is the standard deviation across models). A writing effect that is equal in direction and size for all models only shifts scores without changing ranks, and $\mathrm{SD}_{\mathrm{shift}}$ is then 0. The excess of version $v$ over an unchanged rerun and its excess over paraphrase are

\begin{equation}\label{eq-C5}
\begin{split}
X(v)={}&W(\text{Ref},\mathrm{Rew}_v)-W(\text{Ref},\mathrm{Rej}_v),\\
\Delta^{\mathrm{rank}}_k={}&X(\mathrm{M}k)-X(\mathrm{M}0)
\end{split}
\end{equation}

$\mathrm{Rej}_v$ uses the same criterion text as Ref, while $\mathrm{Rew}_v$ changes the wording; any change of wording makes $\mathrm{Rew}_v$ deviate from Ref more than $\mathrm{Rej}_v$ does, so $X(v)>0$ shows only that a rewrite differs from an unchanged rerun. Writing effects take paraphrase as the zero point, and the main test is $\Delta^{\mathrm{rank}}_k$. The two versions are restricted to common tasks and differenced within the same task-cluster resample; $p$-values come from a two-sided permutation test that swaps version labels within tasks. The pre-specified contrasts are M1--M5 $\times$ two statistics, 10 in total, with Holm correction within these 10. The share of criterion families replaced differs across versions. We also report an excess normalized by this share under a linear scaling assumption. Ranking-level metrics (the flip rate of pairwise wins on model mean scores, and Kendall $\tau$) look only at signs and are dominated by near-tied model pairs, so they are auxiliary. The M5 contrast uses M0 at the task level. A separate control samples two gold criteria to benchmark the effect of using fewer criteria.

\textbf{Human anchor.} Human task scores use the five-annotator majority. Tied votes receive zero credit. On the judge side, the task scores of the 4 representative judges are averaged element-wise. The two sides are aligned on the same tasks and evaluated models. For Kendall's $\tau_b$ and the mean score shift, we subtract the judge-panel estimate from the human estimate in each paired task-cluster resample. We compute the human-anchor $\tau_b$ from integer criterion totals in the observed sample and in each resample. Two pools judge the two versions of two task halves in counterbalanced fashion, forming a closed block. If a pool's overall leniency shifts scores equally across all models on a task, it does not enter $\tau$; counterbalancing gives it opposite signs on the two task halves, and when the halves are equal in size this part of the mean score shift cancels after pooling. The majority vote is a threshold operation, however: leniency need not affect all models and criteria equally, and it acts in opposite directions on positive and negative criteria. The argument above does not cover this part. Pool effects are estimated and reported on the share of ``met'' votes according to the crossed design. The pooled analysis merges the tasks of all closed blocks into one set of task clusters for resampling.

\textbf{Systematic shift.} Take the score of each evaluated model $\ell$ on task $t$ under $\mathrm{Rew}_v$ minus its score under Ref (the 4-judge panel, task scores averaged element-wise), and let \textbf{$z$}${}_t$ be the vector of these shifts over the $L$ models of task $t$, centered by its mean over models (a shift that is equal for all models on a task does not change ranks). Write \textbf{$z$}${}_t=\vartheta$ + \textbf{$\nu$}${}_t$, where $\vartheta$ is the writing $\times$ model systematic shift and \textbf{$\nu$}${}_t$ has mean 0 and covariance $\Sigma$ (run-to-run variability and writing $\times$ task interaction), independently across tasks. We propose

\begin{equation}\label{eq-C6}
s^2_{\mathrm{sys}}=\frac{1}{T(T-1)L}\sum_{t\neq t'}z_t\cdot z_{t'}
\end{equation}

For $t\neq t'$, E[\textbf{$z$}${}_t\cdot$ \textbf{$z$}${}_{t'}$] = $|\vartheta|{}^2$, so $s^2_{\mathrm{sys}}$ is unbiased for $|\vartheta|{}^2/L$, the across-model variance of the systematic shift. The squared $\mathrm{SD}_{\mathrm{shift}}$ of Eq.~\eqref{eq-C5}, \textbar{}\textbf{$\bar{z}$}\textbar{}${}^2/L$, has expectation $|\vartheta|{}^2/L$ + tr $\Sigma/(\mathit{TL})$; adding tasks lowers only the second term. We report $s_{\mathrm{sys}}$ as a signed square root, negative when $s^2_{\mathrm{sys}}<0$ by sampling.

\textbf{Bootstrap interval.} Intervals for $s_{\mathrm{sys}}$ come from the task-cluster bootstrap as follows. Each resample draws 240 tasks with replacement from all 240 tasks, jointly for all versions (2,000 resamples); $c_t$ is the number of copies of task $t$ of this version's table, and a drawn task without rows in the version contributes nothing. Two copies of the same original task, including a copy with itself, are never paired: such pairs contribute \textbar{}\textbf{$z$}${}_t|{}^2$ and would shift the resampled distribution up by about tr $\Sigma/(\mathit{TL})$, the very noise the statistic removes. The resampled statistic is therefore

\begin{equation}\label{eq-C7}
\frac{\bigl|\sum_t c_t z_t\bigr|^2-\sum_t c_t^2|z_t|^2}{\bigl[(\sum_t c_t)^2-\sum_t c_t^2\bigr]L}
\end{equation}

whose denominator counts the ordered pairs of copies from different tasks; with all $c_t=1$ it is Eq.~\eqref{eq-C6}. The kernel \textbf{$z$}${}_t\cdot$ \textbf{$z$}${}_{t'}/L$ is centered only within each task across models; the mean over tasks is not subtracted. The interval takes the 2.5\% and 97.5\% quantiles of the resampled $s^2_{\mathrm{sys}}$ and then the signed square root of each end, $\operatorname{sign}(x)|x|{}^{1/2}$, a monotone map that keeps the coverage of the interval for $s^2_{\mathrm{sys}}$.

\textbf{Calibration at zero.} At $\vartheta=0$ the kernel is degenerate and the task bootstrap has no general guarantee there, so we calibrated the interval by simulation with the measured structure of compounding and subjectivizing: the observed task positions, $L=8$, noise resampled from the observed centered residuals or drawn from a normal distribution with the estimated $\Sigma$, and $\vartheta$ along the observed direction with true $s_{\mathrm{sys}}$ from 0 to 1 percentage point (1,000 replicates per cell, 2,000 resamples each). At $\vartheta=0$ the lower end exceeds 0 in at most 0.002 of the replicates, coverage is at least 0.942 in every cell, and the interval is conservative at zero. A sign-flip test of $\vartheta=0$ with Rademacher multipliers (one-sided) gives $p=0.0003$ for compounding and 0.0002 for subjectivizing.

\textbf{Random-effects scenario.} Eq.~\eqref{eq-C6} needs no distributional assumption. Eq.~\eqref{eq-C8} below is a scenario built on it, not a property of the estimator. In Eq.~\eqref{eq-C6}, $\vartheta$ is the fixed, centered vector of our $L$ models and $s^2_{\mathrm{sys}}$ estimates $|\vartheta|{}^2/L$. The scenario treats the components $\vartheta_{\ell}$ of $\vartheta$, the systematic shifts of the evaluated models, as random effects: independent draws from N(0, $\sigma^2_{\mathrm{RE}}$), where $\sigma^2_{\mathrm{RE}}$ is a parameter of the scenario, not a property of our eight models. Consider a pair $(\ell,\ell')$ whose gold scores differ by $\Delta=S_{\ell}-S_{\ell'}$, held fixed. With $T$ tasks the rewritten margin is $\Delta_T=\Delta+(\vartheta_{\ell}-\vartheta_{\ell'})+(\bar{\nu}_{\ell}-\bar{\nu}_{\ell'})$, where $\bar{\nu}_{\ell}$ is model $\ell$'s component of the mean task noise \textbf{$\bar{\nu}$} over the $T$ tasks. Given the shifts, $\bar{\nu}_{\ell}-\bar{\nu}_{\ell'}$ is approximately normal with mean 0 and variance $s^2_{\mathrm{noise}}=(\Sigma_{\ell\ell}+\Sigma_{\ell'\ell'}-2\Sigma_{\ell\ell'})/T$ (task noise independent across tasks), and it is independent of the shifts. Hence, given $\Delta,\Delta_T$ is normal with mean $\Delta$ and variance 2$\sigma^2_{\mathrm{RE}}+s^2_{\mathrm{noise}}$; centering the shifts over models does not change their differences. The order changes when $\Delta_T$ and $\Delta$ have opposite signs. We set $\sigma^2_{\mathrm{RE}}$ = max($s^2_{\mathrm{sys}}$, 0), without the factor $L/(L-1)$ by which the expected squared norm of a centered draw, $(L-1)\sigma^2_{\mathrm{RE}}$, falls short of $L\sigma^2_{\mathrm{RE}}$; this makes the scenario's spread, and $\Delta$*, slightly smaller. Then

\begin{equation}\label{eq-C8}
\begin{split}
\Pr[\text{flip}\mid\Delta]={}&\Phi\bigl(-|\Delta|/(2\sigma^2_{\mathrm{RE}}+s^2_{\mathrm{noise}})^{1/2}\bigr),\\
\Delta*={}&z_{0.95}(2\sigma^2_{\mathrm{RE}})^{1/2}
\end{split}
\end{equation}

where $s^2_{\mathrm{noise}}$ is 0 when tasks are unlimited and $\Delta$* is the margin at which the probability is 5\% with unlimited tasks; summing over the 28 pairs gives the expected number of flipped pairs. Independence and equal variance alone do not give the normal form; normality is part of the scenario. The probability is over the random-effects draw of the shifts $\vartheta_{\ell}$ and the task noise, so it describes how often pairs with margin $\Delta$ would swap across models whose shifts behave like such draws. For our eight fixed models $\vartheta$ is a fixed vector: as tasks are added, $s^2_{\mathrm{noise}}\to 0$, and a given pair swaps if and only if its own shift difference exceeds its gold margin, so Eq.~\eqref{eq-C8} gives no flip probability for a fixed pair.

\textbf{Power.} Power is computed by simulating the mean shift as normal with mean $\vartheta$ and covariance $\Sigma/T$ (20,000 draws, $\Sigma$ estimated per version and held fixed in $T$, the direction of $\vartheta$ uniform among centered directions); the test rejects when \textbar{}\textbf{$\bar{z}$}\textbar{}${}^2$ exceeds its 95\% quantile under $\vartheta=0$. The flipped-pair test uses the number of the 28 pairs whose order changes as the statistic in the same simulation, with the conservative end of its discrete critical value. The minimum detectable effect (MDE) is the smallest $s_{\mathrm{sys}}$ detected with 80\% power.

\subsection{\texorpdfstring{Four-Layer Decomposition and the Binarization Floor (Section~\ref{sec-decomp})}{Four-Layer Decomposition and the Binarization Floor (Section 4.4)}}\label{app-c4}

The decomposition underlying Eq.~\eqref{eq-4} splits the function $p_j(u)-q(u)$ over items: $\mu_j$ is the overall bias of judge $j$ on the version, a constant averaged over items; $x_j(u)$ is the item-wise departure with mean 0 over items, a random variable when items are drawn at random. The item-wise departure is further split by second moments into a part common to all judges and a part specific to each judge ($\sum_{j\neq j'}$ sums over ordered pairs of distinct judges):

\begin{equation}\label{eq-C9}
\begin{split}
\sigma^2_{\epsilon,j}={}&\operatorname{Var}_u[x_j(u)],\\
\sigma^2_{\eta}={}&\frac{1}{J(J-1)}\sum_{j\neq j'}\operatorname{Cov}_u[x_j(u),x_{j'}(u)],\\
\sigma^2_{\xi,j}={}&\sigma^2_{\epsilon,j}-\sigma^2_{\eta}
\end{split}
\end{equation}

Centering determines the division of labor between $\mu$ and $x$: the constant leniency common to all judges, $\bar{\mu}=\operatorname{mean}_j\mu_j$, goes into $\mu$, and $\sigma^2_{\eta}$ contains only the common departure that varies across items. Differences between judges, $\mu_j-\mu_{j'}$, can be estimated from judge data alone, whereas the common part $\bar{\mu}$ can be estimated only against humans (consistent with Proposition 2). When an item-level shared departure is needed, we use the panel-average departure $\bar{x}_J(u)=J^{-1}\sum_jx_j(u)$, whose variance is $\sigma^2_{\eta}+\bar{\sigma}^2_{\xi}/J$ ($\bar{\sigma}^2_{\xi}$ is the panel average of $\sigma^2_{\xi,j}$).

The unsubscripted $\mathrm{E}[\cdot]$ in Eq.~\eqref{eq-4} and in $\mathrm{MSE}_K$ is taken by the tower decomposition $\mathrm{E}[\cdot]=\mathrm{E}_u[\mathrm{E}[\cdot\mid u]]$, and the four layers follow directly from the binomial variance given the item; the decomposition is an identity and needs no independence assumption. The $\sigma^2_{\xi,j}$ of an individual judge can be negative; the panel average $\bar{\sigma}^2_{\xi}$ is non-negative. Interpreting $\sigma^2_{\eta}$ as ``the same item-wise departure carried by every judge'' requires that the item-wise departure covariance of every pair of judges equal $\sigma^2_{\eta}$; this is a second-moment condition, not independence.

The estimators are as follows. Let $d_j(u)=y_j(u)-\hat{q}(u)$ be the residual, $\hat{\mu}_j$ the mean residual of judge $j$, and $\tilde{d}_j(u)=d_j(u)-\hat{\mu}_j$; $h(u)=\hat{q}(u)(1-\hat{q}(u))/(m-1)$ is the unbiased estimator of human sampling noise ($m$ is the number of annotators on the item), and $n$ is the number of items in the estimation set, the human-labeled items of the version and reference group at hand (Table~\ref{tab-B1}); $\sum_u,\bar{h}$ (the mean of $h(u)$), and the sample variance $s^2_u$ are all taken over these $n$ items:

\begin{equation}\label{eq-C10}
\begin{split}
\hat{\sigma}^2_{\eta}={}&\frac{1}{n}\sum_u\frac{(\sum_j\tilde{d}_j(u))^2-\sum_j\tilde{d}_j(u)^2}{J(J-1)}-\bar{h},\\
\hat{\sigma}^2_{\epsilon,j}={}&s^2_u(d_j(u))-\hat{e}_{1,j}-\bar{h}
\end{split}
\end{equation}

Given the item, single verdicts of different judges are mutually independent and independent of the annotators' verdicts, so the judges' sampling noise has expectation 0 in the pairwise products and $\hat{\sigma}^2_{\eta}$ needs only single verdicts. The human sampling noise $\nu(u)=\hat{q}(u)-q(u)$ is the same for all judges on an item and is removed by $\bar{h}$. In the main text $m$ is the number of annotators assigned per item (5 in every group). A few items have fewer than $m$ valid (binary) votes: 25 items in the primary group have 4 votes (Appendix~\ref{app-b7}); among the retest group's paired units, 224 compounding and 214 subjectivizing units have 5 annotators and the rest 3--4 (Appendix~\ref{app-c2}); 1 item in the ranking-anchor group has 4 votes; and every item in the paraphrase-control group has all 5 votes. The estimators use each item's actual number of valid votes $m(u)$: $\hat{q}(u)$ is the fraction of ``met'' among the $m(u)$ valid votes, and $h(u)=\hat{q}(u)(1-\hat{q}(u))/(m(u)-1)$; the $m(u)$ of Appendix~\ref{app-c5} is the same. $\hat{e}_{1,j}$ is the mean of unbiased binomial-variance estimates over the repeated subset, and $\hat{\sigma}^2_{\xi}=\hat{\sigma}^2_{\epsilon}-\hat{\sigma}^2_{\eta}$. The squared overall bias is $\hat{\mu}^2_j-s^2_u(d_j(u))/n$, with $s^2_u$ and $n$ taken over the items of that judge $\times$ version cell: the square of the mean residual minus its sampling variance (this correction is too small when items within a task are positively correlated). The sample variance $s^2_u$ uses the divisor $n-1$ throughout, and with these two conventions the four estimates add up exactly to the total. Each quantity is computed per judge $\times$ version and then averaged over the panel; it may be negative and is not truncated. The one exception is the denominator of the per-judge shared component in Appendix~\ref{app-d4}, where $\hat{\mu}^2_j$ is truncated at 0.

By Eq.~\eqref{eq-C10}, the denominator of the shared share is $\hat{e}_1+\hat{\sigma}^2_{\epsilon}=\operatorname{mean}_js^2_u(d_j(u))-\bar{h}$, in which $\hat{e}_1$ cancels identically, so $s_{\eta}$ does not depend on whether the repeated subset is representative of the complete judgment set. The alternative ratio $\sigma^2_{\eta}/\sigma^2_{\epsilon}$ must borrow $\hat{e}_1$ and is auxiliary only. The per-judge shared component (Appendix~\ref{app-d4}) is estimated separately with a one-factor model: $x_j(u)$ is a loading $\lambda_j$ times a common factor plus pairwise uncorrelated residuals, the pairwise judge covariance equals $\lambda_j\lambda_{j'}$, and $\lambda^2_j$ is the median of triad covariance ratios.

Let $\bar{y}_K(u)$ be the average, over a chosen subset of $K$ judges, of their single verdicts on item $u$ after removing overall bias, so $\mathrm{MSE}_K=\mathrm{E}[(\bar{y}_K(u)-q(u))^2]$; under the premise of Eq.~\eqref{eq-5}, $\lim_{K\to\infty}\mathrm{MSE}_K=\sigma^2_{\eta}$. Its estimator is $\widehat{\mathrm{MSE}}_K=n^{-1}\sum_u(\bar{y}_K(u)-\hat{q}(u))^2-\bar{h}$, which, like Eq.~\eqref{eq-C10}, removes human sampling noise.

Eq.~\eqref{eq-5} is a special case, in our setting, of the bias--variance--covariance decomposition of ensemble averaging \citep{ueda1996ensemble,wood2023diversity}: after each judge's overall bias is removed, a single judge's variance is $\sigma^2_{\eta}+\sigma^2_{\xi}+e_1$ and the pairwise covariance is $\sigma^2_{\eta}$; averaging $K$ judges only shrinks the variance term to 1/$K$ and leaves the covariance term intact. There the variances and covariances are taken over the randomness of the training set, here over the draw of items; this substitution is our derivation.

For the fixed panel, averaging subsets attenuates the judge-specific term in Eq.~\eqref{eq-5}. Generalizing this curve to an enlarged panel assumes that the added judges preserve the covariance structure. The covariance measured here concerns departures from the human pass probability across items. It does not test conditional dependence of verdicts under the majority-vote model. Appendix~\ref{app-d4} uses the curve to describe the observed panel. Task-cluster resampling carries all judge verdicts for a task together.

\textbf{Binarization floor.} Eq.~\eqref{eq-4} is an identity in the moments and holds for pass probabilities confined to [0, 1]; what the boundary rules out is an additive model with independent layers. A common leniency difference becomes, on items with $q$ near the boundary, a common departure that varies across items and is counted in $\sigma^2_{\eta}$. That the reference is a proportion while the judges' verdicts are binary also creates a definitional floor (Section~\ref{sec-decomp}): measured against the sample proportion and after removing human sampling noise, the floor on each item is $m_{\min}(m_{\min}-1)/[m(m-1)]$ ($m_{\min}$ is the number of minority votes), which with 5 annotators is nonzero only on 3:2 items and is 0 on unanimous items.

This floor is not a lower bound on the actual panel's $\hat{\sigma}^2_{\eta}$. Let $o(u)\in\{0,1\}$ be the sample majority on item $u$, and split the departure as $d_j(u)=\psi(u)+\chi_j(u)$, where $\psi(u)=o(u)-\hat{q}(u)$ is the same for all judges on the item and $\chi_j(u)=y_j(u)-o(u)\in$ \{$-1$, 0, 1\} is the judge's error relative to the sample majority. The first term of Eq.~\eqref{eq-C10} is a bilinear form $B(d,d)$ in $d$ (demeaned by judge, products of distinct judges on the same item), so term by term

\begin{equation}\label{eq-C11}
\begin{split}
\hat{\sigma}^2_{\eta}={}&[B(\psi,\psi)-\bar{h}]+[B(\psi,\chi)+B(\chi,\psi)]\\
&+B(\chi,\chi)
\end{split}
\end{equation}

The three terms are, in order, the sample-majority floor, the cross term, and the error covariance relative to the majority. On items where humans disagree, a judge that sides with the minority has $\chi_j(u)$ of opposite sign to $\psi(u)$, so the cross term is negative; the gap between $\hat{\sigma}^2_{\eta}$ and the floor equals the cross term plus the error covariance, and its being near 0 or negative does not show that judges share no errors. Whether judges err together depends on the size of the error covariance relative to the references of Appendix~\ref{app-c7}; on unanimous items $\psi(u)=0$, the first two terms are 0, and $\hat{\sigma}^2_{\eta}$ is the error covariance.

The size of the floor depends on which ``human majority'' is meant. The expression above uses the sample majority of these $m$ votes, but a rater who can see those votes violates A1 (Appendix~\ref{app-c5}). If the true population majority 1$\{q(u)>\tfrac{1}{2}\}$ is used instead, the rater is independent of the sampling of votes, and the floor must be averaged over the distribution of $q(u)$ given the observed votes. We give two versions: fitting a Beta prior per version and using the empirical Bayes (EB) posterior $\Pr[q(u)>\tfrac{1}{2}\mid \text{votes}]$ given the item's votes, which yields the EB true-majority floor; and, without a prior, the infimum and supremum of this floor over all pass probability distributions compatible with the observed vote distribution, which gives a linear program (LP) and an interval (the LP interval below). Requiring the observed vote distribution to be exactly some binomial mixture gives the sharp identified set, which sampling error can make infeasible; alternatively, relaxing the frequency of each vote count by 1.96 standard errors before solving gives a relaxed set that absorbs part of the sampling error without resampling and is not an identified set. When sampling error is added to the sharp identified set, we take the outer envelope of the bootstrap interval and the identified-set endpoints; on the relaxed set we add nothing further, to avoid counting sampling error twice.

\subsection{\texorpdfstring{Identification of the Shared Deviation (Section~\ref{sec-decomp})}{Identification of the Shared Deviation (Section 4.4)}}\label{app-c5}

Whether the quantities of Sections~\ref{sec-inertia}, \ref{sec-sensitivity}, \ref{sec-decomp}, and \ref{sec-null} can be estimated from data depends on which data are at hand. This section gives Propositions 1 and 2 with their proofs; Proposition C1, on the following coefficient, is in Appendix~\ref{app-c2}. They rely on four data conditions: (A1) given the item, judge calls are mutually independent and independent of the annotators' verdicts; (A2) given the item, the $m(u)$ votes on item $u$ are mutually independent, each ``met'' with probability $q(u)$, and $\mathrm{E}[\hat{q}(u)\mid u]=q(u)$; (A3) selection into the repeated subset is unrelated to pass probability, $\mathrm{E}_u[p_j(u)(1-p_j(u))\mid \text{selected}]$ = $\mathrm{E}_u[p_j(u)(1-p_j(u))]$; (A4) tasks are i.i.d., and items within a task may be correlated. A1 and A2 are event-level conditional independence; for the pass probabilities themselves only second moments are used.

Notation is as in Section~\ref{sec-decomp}; items are clustered by task (A4). Unsubscripted $\mathrm{E}[\cdot],\operatorname{Var}[\cdot],\operatorname{Cov}[\cdot]$ are taken over both the draw of items and the verdicts, i.e., $\mathrm{E}[\cdot]=\mathrm{E}_u[\mathrm{E}[\cdot\mid u]]$ (Appendix~\ref{app-c4}). $\nu_j(u)=y_j(u)-p_j(u)$ is the judge sampling error and $\nu(u)=\hat{q}(u)-q(u)$ the human sampling error (distinct from the noise estimator $h(u)$ of Appendix~\ref{app-c4}); both are event-level errors given the item. By A1, $\mathrm{E}[\nu_j(u)\mid u]=0,\operatorname{Var}[\nu_j(u)\mid u]=p_j(u)(1-p_j(u))$, and the $\nu_j(u)$ of different judges are mutually independent given the item; by A2, $\mathrm{E}[\nu(u)\mid u]=0,\mathrm{E}[\nu(u)^2\mid u]=q(u)(1-q(u))/m(u)$, and $\nu(u)$ is independent of $\nu_j(u)$ given the item. $p_j(u)$ and $q(u)$ are functions of the item, and below only their second moments under item sampling are used.

\textbf{Proposition 1 (Unbiasedness).} Under A1--A4, if every item has $m(u)\ge 2$ and the panel has at least 2 judges, then $\hat{\sigma}^2_{\eta}$ of Eq.~\eqref{eq-C10} and the total error $\operatorname{mean}_{j,u}d_j(u)^2-\bar{h}$ are unbiased to $O(1/T)$ for their moment-defined estimands, and neither needs repeated verdicts. Here $T$ is the number of task clusters, which are independent under A4; the bias comes from demeaning and within-task correlation. If repeated verdicts with $R\ge 2$ are also available, $\hat{e}_1,\hat{\sigma}^2_{\epsilon}$, and $\hat{\sigma}^2_{\xi}$ are likewise unbiased to $O(1/T)$. When A3 fails, the bias of $\hat{e}_1$ transfers one-for-one into $\hat{\sigma}^2_{\epsilon}$ and $\hat{\sigma}^2_{\xi}$, while $\hat{\sigma}^2_{\eta}$ and the shared share $s_{\eta}$ are unaffected.

\textbf{Proposition 2 (Shared deviation is not identified from judge data alone).} (a) With judge data alone (any number of judges $J\ge 2$ and of repetitions $R\ge 2$), the identified quantities are $e_{1,j},\mu_j-\mu_{j'},\sigma^2_{\xi}$, and the mean pairwise covariance of judge pass probabilities $\kappa$, which satisfies

\begin{equation}\label{eq-C12}
\begin{gathered}
\kappa=\operatorname{mean}_{j\neq j'}\operatorname{Cov}_u[p_j(u),p_{j'}(u)] \\
=\operatorname{Var}_u[q(u)]+2\operatorname{Cov}_u[q(u),\bar{x}_J(u)]+\sigma^2_{\eta}
\end{gathered}
\end{equation}

by a direct expansion of the decomposition underlying Eq.~\eqref{eq-4}, with no extra conditions; (b) $\sigma^2_{\eta}$ itself is not identified. With a human reference, under A1 and A2, $\sigma^2_{\eta}$ is identified by Eq.~\eqref{eq-C10}; (c) if the within-item conditional independence of A2 fails, but there are two disjoint groups of annotators with independent sampling errors whose conditional expectations both equal the same pass probability ($\mathrm{E}[\hat{q}^{(1)}(u)\mid u]=\mathrm{E}[\hat{q}^{(2)}(u)\mid u]=q(u)$), the cross estimator $\operatorname{mean}_{j\neq j'}\operatorname{Cov}[y_j(u)-\hat{q}^{(1)}(u),y_{j'}(u)-\hat{q}^{(2)}(u)]$ identifies $\sigma^2_{\eta}$ without removing binomial noise. In either case $\sigma^2_{\eta}$ is defined relative to the chosen human population; with a different population, the quantity itself changes. (d) A uniform shift between the two groups of annotators $(q^{(2)}(u)=q(u)-c)$ enters only $\hat{\mu}_j$; but when pass probabilities are near the boundary a uniform shift is essentially impossible, an overall leniency difference shows up as compression, and differences in each group's $s^2_u(\hat{q}(u))-\bar{h}$ enter $\hat{\sigma}^2_{\eta}$.

\textbf{Remark 1.} Proposition 2 agrees with the conclusion of \citet{afrin2026ensembles}: the common-mode error of an ensemble cannot be identified from inter-judge scoring alone, and disagreement between judges reflects only the error orthogonal to it. It also bounds what a criterion check without human labels can achieve: signals computed from judge verdicts alone identify at most $\kappa$ and $\sigma^2_{\xi}$, not $\sigma^2_{\eta}$.

\textbf{Proof sketch of Proposition 1.} For a binomial proportion, $\hat{p}(1-\hat{p})$ times $R/(R-1)$ is unbiased for $p(1-p)$, and by A3 its mean over the repeated subset remains unbiased, so $\hat{e}_1$ is unbiased. The residual $d_j(u)=(p_j(u)-q(u))+\nu_j(u)-\nu(u)$ has three pairwise uncorrelated terms, and $\mathrm{E}[h(u)\mid u]=\mathrm{E}[\nu(u)^2\mid u]$, so $\hat{\sigma}^2_{\epsilon}$ is unbiased. For $j\neq j',\nu_j(u)$ and $\nu_{j'}(u)$ are independent given the item with mean 0, so $\operatorname{Cov}[d_j,d_{j'}]=\operatorname{Cov}[p_j-q,p_{j'}-q]+\operatorname{Var}[\nu]$; averaging and subtracting $\bar{h}$ gives $\sigma^2_{\eta}$, and judge noise does not appear. Demeaning by judge and within-task correlation introduce only $O(1/T)$ bias, and by the delta method ratios are likewise unbiased to $O(1/T)$. By the identity between sample variance and squared mean, the total error $\hat{e}_1+\hat{\mu}^2+\hat{\sigma}^2_{\epsilon}=\operatorname{mean}_{j,u}d_j(u)^2-\bar{h}$, in which $\hat{e}_1$ cancels identically, so $\hat{\sigma}^2_{\eta}$, the total error, and the denominator of the shared share need no repeated verdicts. $\blacksquare$

\textbf{Remark 2.} When annotators are randomly assigned from a population, each vote is Bernoulli($q(u)$) relative to the population even if individual leniency differs, so A2 holds: given these $m(u)$ people, the correction term does over-subtract by $s^2_{\pi}/(m(u)-1)$ ($s^2_{\pi}$ is the spread of these people's probabilities of judging ``met''), but the variance of the group-level departure of these $m(u)$ people equals exactly that amount, so relative to the population pass probability $q(u)$ the correction is unbiased. In our design each annotator pool is a fixed set of 5 people and each task spans several pools, a crossed design on a finite population. The pool-level group departure is the same for all items of the pool and all judges, and enters $\hat{\sigma}^2_{\eta}$; Appendix~\ref{app-d4} reports results after removing pool means.

\textbf{Proof of Proposition 2.} (a) The distribution of judge data is determined by the joint distribution of $\{p_j(u)\}$ (A1). Since $y_j(u)=p_j(u)+\nu_j(u),\operatorname{Var}[y_j(u)]=\operatorname{Var}[p_j(u)]+e_{1,j}$ and $\operatorname{Cov}[y_j(u),y_{j'}(u)]=\operatorname{Cov}[p_j(u),p_{j'}(u)]$; by the moment definitions, $\operatorname{mean}_j\operatorname{Var}[p_j(u)]-\kappa=\sigma^2_{\xi}$, so $e_1$, differences in $\mu,\sigma^2_{\xi}$, and $\kappa$ are identified from judge data. (b) Take any model ($q(u)$, $\{p_j(u)\}$) and replace the reference with the constant $q'=\mathrm{E}_u[q(u)]$; judge pass probabilities are unchanged, and so is the distribution of judge data. $q'$ lies in [0, 1], so the moment-defined estimands of both models are well defined; the construction takes $\{p_j(u)\}$ such that $\sigma^2_{\eta}$ is non-negative under both models (the mean pairwise covariance can itself be negative). Let $\bar{p}(u)$ be the mean judge pass probability; then the shared deviation is $\operatorname{Var}_u[\bar{p}(u)-q(u)]$ in the original model and $\operatorname{Var}_u[\bar{p}(u)]$ in the new one, each minus the same term $\operatorname{mean}_j\operatorname{Var}[p_j(u)-\bar{p}(u)]/(J-1)$, and the two are equal only when 2$\operatorname{Cov}_u[\bar{p}(u),q(u)]=\operatorname{Var}_u[q(u)]$. More generally, $q_{\gamma}(u)=(1-\gamma)q(u)+\gamma\mathrm{E}_u[q(u)]$ ($\gamma\in$ [0, 1]) connects the two continuously, and the identified set contains at least this interval. (c) Write $\nu^{(1)}(u)$ and $\nu^{(2)}(u)$ for the sampling errors of the two groups. The cross form $\operatorname{Cov}[y_j(u)-\hat{q}^{(1)}(u),y_{j'}(u)-\hat{q}^{(2)}(u)]=\operatorname{Cov}[p_j(u)-q(u),p_{j'}(u)-q(u)]+\operatorname{Cov}[\nu^{(1)}(u),\nu^{(2)}(u)]-\operatorname{Cov}[p_j(u)-q(u),\nu^{(2)}(u)]-\operatorname{Cov}[\nu^{(1)}(u),p_{j'}(u)-q(u)]$; when the two groups' verdicts are mutually independent given the item and independent of the judges' verdicts, the last three terms are 0, and whether votes within a group are conditionally independent does not matter. (d) If $q^{(2)}(u)=q(u)-c$, variances and covariances are unchanged, $c$ enters only $\hat{\mu}_j$, and after demeaning by judge it does not enter $\hat{\sigma}^2_{\eta}$; if the overall leniency difference is not a uniform shift (e.g., compression when $q(u)$ is near the boundary), $\operatorname{Var}[q^{(2)}(u)]$ changes and the difference enters $\hat{\sigma}^2_{\eta}$. $\blacksquare$

\textbf{Remark 3.} In a simulation setting matched to the gold criteria (240 tasks, 9 judges, $R=5,m=5$), the same judge data paired with different human references give identical judge-side statistics $(\hat{\kappa}=10.44,\hat{\sigma}^2_{\xi}=0.80,\hat{e}_1=1.80,\times 10^{-2})$, whereas the true $\sigma^2_{\eta}$ is 9.68 at $\gamma=1$ and 1.23 at $\gamma=0$, both non-negative; at $\gamma=1$ the reference is constant and $\sigma^2_{\eta}$ equals the true $\kappa$ of 9.68, and its difference from the estimate $\hat{\kappa}$ is sampling error.

\begin{figure}[htbp]
\centering
\includegraphics{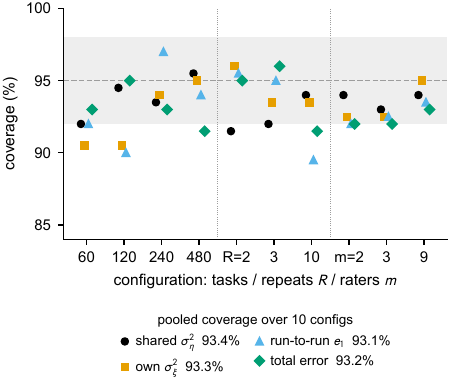}
\caption{Actual coverage of the nominal 95\% task-cluster percentile bootstrap interval in simulations with known truth. Each configuration changes only one of the number of tasks, the number of repetitions $R$, or the number of annotators per item $m$ (200 simulated datasets each); the gray band is the Monte Carlo 95\% range of a nominal 95\% rate over 200 datasets, and the percentages in the legend are the coverage pooled over the 10 configurations.}\label{fig-C1}
\end{figure}

\textbf{Simulations with known truth.} The simulator's parameters match the observed magnitudes on gold criteria (9 judges, $R=5$, a repeated subset of about 24\%, $m=5$, 240 tasks). Judge pass probabilities are mostly near 0 or 1, so the additive model does not hold exactly because of truncation, which lets us test the moment-defined estimands. At baseline, the relative biases of the six quantities (run-to-run variability, item-wise deviation, shared deviation, judge-specific deviation, total error, and the auxiliary ratio $\sigma^2_{\eta}/\sigma^2_{\epsilon}$) are all within $\pm 1.7\%$ (shared deviation $-0.8\%$, total error +0.3\%). Pooled over 10 configurations varying the number of tasks (60--480), repetitions (2--10), and annotators per item (2--9), the actual coverage of the nominal 95\% task-cluster percentile bootstrap interval is about 93\% (shared deviation 93.4\%, $z=-3.3$), systematically 1.5--2 percentage points below nominal (Figure~\ref{fig-C1}). All these configurations satisfy A1--A4 and are idealized. If $\hat{e}_1$ is fixed across resamples at its full-sample point estimate, coverage of the judge-specific deviation and of this ratio falls to 83\%--90\%, so we re-estimate $\hat{e}_1$ within each resample; $\hat{\sigma}^2_{\eta}$ and the shared share $s_{\eta}$ do not involve $\hat{e}_1$. Among the scenarios that break the conditions, a non-random repeated subset (violating A3) biases $\hat{e}_1$ by +1.71 and $\hat{\sigma}^2_{\epsilon}$ by $-1.69\ (\times 10^{-2})$, a one-for-one transfer, while $\hat{\sigma}^2_{\eta}$ and the total error are unaffected. A shared misunderstanding of an item within an annotator group (a consistent misreading, violating A2) biases $\hat{\sigma}^2_{\eta}$ by +0.17, whereas the cross-group estimator is biased by only $-0.014$. Coverage under this design's two departures: with shared misunderstanding within annotator pools, $\hat{\sigma}^2_{\eta}$ covers 85.5\%; with heterogeneous annotator leniency, 94.5\%; with a non-random repeated subset, coverage of $\hat{\sigma}^2_{\eta}$ and the total error is unaffected (93.5\%, 93.0\%), while coverage of $\hat{e}_1,\hat{\sigma}^2_{\epsilon}$, and $\hat{\sigma}^2_{\xi}$ is near 0.

Of the 40 points, several fall below the Monte Carlo band (the lowest about 90\%) and none above it, so undercoverage is hard to discern from any single cell. Pooled over the 10 configurations, all four quantities are around 93\%, below the nominal value shown by the dashed line, so coverage may be 1.5--2 percentage points below nominal. This is a calibration under idealized conditions, not the exact coverage of any particular empirical interval.

\subsection{Agreement Cost}\label{app-c6}

\textbf{Definition.} Agreement is the fraction of judge verdicts that match the human majority. Let $a_j(u)\in\{0,1\}$ indicate whether judge $j$ agrees with the human majority on item $u$ (items with $\hat{q}(u)=\tfrac{1}{2}$ have no majority and are dropped beforehand). We fit $a_j(u)$ with a logistic generalized estimating equation \citep{liang1986gee}, with operator, judge, and response strength as fixed effects and tasks as clusters. Let $\widehat{\Pr}[a_j(u)=1\mid v]$ be the model's predicted agreement when the operator variable of the record is set to version $v$ and the other covariates keep their values. The \emph{agreement cost} of operator $\mathrm{M}k$ is the average marginal effect (AME) over all $N$ (judge, item) records of the fixed-pool subset, reported in percentage points:

\begin{equation}\label{eq-C13}
\begin{split}
\mathrm{AME}_k={}&N^{-1}\sum_{(j,u)}\bigl(\widehat{\Pr}[a_j(u)=1\mid \mathrm{M}k]\\
&-\widehat{\Pr}[a_j(u)=1\mid \mathrm{gold}]\bigr)
\end{split}
\end{equation}

A rewrite can also make humans disagree more with one another, and then agreement falls even if judges have not become worse. To separate the two sides, let $o^{\pm}(u)=\operatorname{sign}(\hat{q}(u)-\tfrac{1}{2})\in$ \{$-1$, +1\} be the direction of the majority. Each record satisfies the identity

\begin{equation}\label{eq-C14}
\begin{split}
a_j(u)={}&\tfrac12+|\hat q(u)-\tfrac12|\\
&+[y_j(u)-\hat q(u)]\,o^{\pm}(u),\\
[y_j(u)-\hat q(u)]\,o^{\pm}(u)={}&[y_j(u)-p_j(u)]\,o^{\pm}(u)\\
&+[p_j(u)-q(u)]\,o^{\pm}(u)\\
&+[q(u)-\hat q(u)]\,o^{\pm}(u)
\end{split}
\end{equation}

\textbf{Reading Eq.~\eqref{eq-C14}.} Averaging the first line over records gives the agreement rate. Taking the difference between two versions, the change in agreement equals the change in \emph{human clarity} $|\hat{q}(u)-\tfrac{1}{2}|$, which depends only on human verdicts, plus the change in the judge term $[y_j(u)-\hat{q}(u)]o^{\pm}(u)$. The second line splits the judge term into three parts. The first is the judge's sampling noise, with expectation 0 given the item. The third is the sampling component of the human majority: because $o^{\pm}(u)$ is chosen by $\hat{q}(u)$, the vote share is more extreme than $q(u)$ in the majority direction, so this part is never positive in expectation (by Jensen's inequality, E\textbar{}$\hat{q}(u)-\tfrac{1}{2}|\ge|q(u)-\tfrac{1}{2}$\textbar{}). In words, a judge that followed the human pass probability exactly would still appear to disagree with the majority. The second part is the judge's own bias, which in estimation is merged with the zero-mean first part. The third part involves the unobservable $q(u)$, which we replace by its empirical Bayes posterior mean, so the split between it and the judge's own bias depends on the prior. The split takes ``judge pass probability equals human pass probability'' as its baseline; it is an accounting convention, not a causal attribution.

\textbf{Estimation.} The counterfactuals of the AME (Eq.~\eqref{eq-C13}) are always evaluated on the original full sample; the bootstrap propagates only the uncertainty of the fitted coefficients. The main specification uses all gold items as the reference. Because each operator acts only on parent criteria it applies to, we also report a specification fitted and evaluated only on the gold items of those parent criteria, and the difference between the two is the difficulty of the operator's applicable subset itself. Each annotator pool is a fixed set of 5 people, and we also report a specification with pool fixed effects. In Eq.~\eqref{eq-C14}, the sampling component of the human majority involves the unobservable $q(u)$, and its estimate relies on a model: a Beta prior is fitted on the items of each version (empirical Bayes), and the posterior mean replaces $q$. The more dispersed the prior (the smaller the sum of its two parameters), the closer the posterior mean is to $\hat{q}$ and the closer this component is to 0, so its split between the judge term and the judges' own bias depends on the prior. Whether more capable judges can offset the cost of criterion defects is tested with operator $\times$ judge interaction terms, with overall significance from a Wald block test using the bootstrap covariance.

\subsection{\texorpdfstring{Null Model, Co-Errors, and Removal by the Majority (Section~\ref{sec-null})}{Null Model, Co-Errors, and Removal by the Majority (Section 4.5)}}\label{app-c7}

\textbf{Two sources of co-errors.} Write $U$ for a randomly drawn item, $Q=q(U)$ for its human pass probability, $A$ for the selection event that its votes are unanimous, and $o\in\{0,1\}$ for the direction of the unanimous vote. Judge $j$ errs when $y_j(U)\neq o$, and given the item its probability of erring is $f_j(U)=|p_j(U)-o$\textbar{}. By A2 the votes depend on the item only through $Q$, so given $Q$ the event $A$ and the direction $o$ carry no further information about $U$. Conditioning on $Q$ within the unanimous set with direction $o$, the probability that two judges $j,j'$ both err splits into two parts (Section~\ref{sec-null}):

\begin{equation}\label{eq-C15}
\begin{split}
&\Pr[j\text{ and }j'\text{ both err}\mid A,o]\\
&\quad=\mathrm{E}[\bar{f}_j(Q)\,\bar{f}_{j'}(Q)\mid A,o]\\
&\qquad+\mathrm{E}\bigl[\operatorname{Cov}[f_j(U),f_{j'}(U)\mid Q]\bigm| A,o\bigr],\\
&\bar{f}_j(Q)=\mathrm{E}[f_j(U)\mid Q]
\end{split}
\end{equation}

Eq.~\eqref{eq-C15} uses A1 once: given the item $U$ the two calls are independent, so the covariance of the error indicators given $Q$ reduces to the covariance of their probabilities $f_j(U)$ across items that share the same $Q$. The first part is the average product of the two error probabilities given the human pass probability; it comes from the spread of difficulty across items, and judges that are independent given $Q$ also err together because of it. The second part is error correlation: a covariance of judge pass probabilities across items, not a covariance of call noise. Under A1 the call-noise covariance given $U$ is 0, while this second part can still be nonzero. All three references below set the second part to 0 (judge pass probabilities depend on the item only through $q(u)$); they differ only in how each judge's error rate is set.

\textbf{Random-annotator reference.} Correlated errors can also be tested directly on unanimous items. There $\psi(u)=0$ and $|\chi_j(u)|$ = 1\{judge $j$ opposes the unanimous vote on item $u$\}, and the pairwise co-error frequency is

\begin{equation}\label{eq-C16}
\operatorname{mean}_u\frac{1}{J(J-1)}\sum_{j\neq j'}\bigl|\chi_j(u)\chi_{j'}(u)\bigr|
\end{equation}

Unanimous items are selected on $\hat{q}(u)$: given 5:0, the population pass probability $q(u)$ still varies, and the human sampling error $\nu(u)=\hat{q}(u)-q(u)$ (the same notation as in Appendix~\ref{app-c5}) is not 0 and is the same for all judges on the item; $h(u)=0$ says only that the correction term of Eq.~\eqref{eq-C10} is 0 on these items. A panel with no shared deviation must therefore be written as: given the item, the judges' verdicts are conditionally independent and $p_j(u)=q(u)$ (the random-annotator reference, $\sigma^2_{\eta}=0$). Under the random-annotator reference, the conditional probability that a judge opposes the unanimous vote is $|\nu(u)|$, and two judges are independent given the item, so

\begin{equation}\label{eq-C17}
\begin{split}
&\mathrm{E}[\text{co-error}\mid\text{unanimous}]=\operatorname{mean}_u\mathrm{E}[\nu(u)^2\mid\text{votes}],\\
&\mathrm{E}[\hat{\sigma}^2_{\eta}\mid\text{unanimous}]\\
&\quad\approx\operatorname{mean}_u\mathrm{E}[\nu(u)^2\mid\text{votes}]\\
&\qquad-\bigl(\operatorname{mean}_u\mathrm{E}[\nu(u)\mid\text{votes}]\bigr)^2
\end{split}
\end{equation}

The expectations are over the distribution of $q(u)$ given the item's votes (EB uses posterior moments, LP takes the infimum and supremum, with the sharp/relaxed distinction of Appendix~\ref{app-c4}); the $\approx$ comes from demeaning by judge. On unanimous items $h(u)=0$ while $\mathrm{E}[\nu(u)^2\mid \text{unanimous}]$ > 0, and this part enters $\hat{\sigma}^2_{\eta}$ and the co-error frequency in full.

\textbf{Shifted reference.} Under the random-annotator reference each judge's accuracy is fully determined by $q(u)$ and need not match the observed accuracy; the shifted reference and the null model relax this while keeping conditional independence given the human pass probability. The shifted reference sets $p_j(u)=q(u)+t_j$, calibrating $t_j$ separately for each judge--version combination so that the marginal error rate equals the observed one; it is a linear moment approximation that can leave [0, 1], and is truncated before computing majority votes.

\textbf{Null model.} The null model (Section~\ref{sec-null}) sets $p_j(u)=q(u)^{b_j}/[q(u)^{b_j}+(1-q(u))^{b_j}]$, i.e., logit $p_j(u)=b_j\cdot\operatorname{logit}q(u)$; $b_j>0$ is the slope of Eq.~\eqref{eq-6}, a line through the origin on the log-odds scale, chosen per judge (per version, per item set) so that the judge's agreement with the human majority equals the observed value. This form has the same shape as GLAD \citep{whitehill2009glad}, in which the log-odds of an annotator being correct is the product of ability and item easiness. The difference is that GLAD models the probability of being correct and infers item parameters together with the true labels by EM, whereas here we model the probability of judging ``met'', and the item side is given by the 5 human votes and integrated over given the vote count. $b_j=1$ is the random-annotator reference, and $b_j\to\infty$ is a rater who always gives the true majority. When every $b_j$ exceeds 1, the judge departure $p_j(u)-q(u)$ has the sign of $q(u)-\tfrac{1}{2}$ on every item. With a common slope $b_j=b>1$ all judges share the same departure and $\sigma^2_{\eta}>0$; with unequal slopes the departures of two judges can covary negatively across items, so $\sigma^2_{\eta}>0$ is not implied in general, and we have checked it only numerically under the fitted priors. Like the binarization floor, this component is part of what the reference's definition introduces. What the null model lacks is only a common departure of judge pass probabilities given the human pass probability, which is why we call it a conditionally independent panel rather than a panel without shared deviation.

\textbf{Expectations and the raw ratio.} The null-model expectations of co-error and $\hat{\sigma}^2_{\eta}$ are obtained from conditional moments given the vote count, summed over pairs of judges within an item. If the unanimous vote is taken as truth, the reference is the product of the two judges' marginal error rates; it ignores the spread of $q(u)$ on unanimous items, and below we report the ratio relative to it only for comparison (the ``raw ratio'').

\textbf{Fraction removed by the majority vote.} Let $D_K$ be the fraction of items on which the majority of $K$ judges disagrees with the human majority ($K$ odd; averaged over the panel's $K$-subsets, so $D_1$ is the single-judge average); the fraction removed by the 9-judge majority is $(D_1-D_9)/D_1$. For a panel conditionally independent given the human pass probability, $D_K$ is obtained by integrating over the posterior of $q(u)$ (the $K$-judge majority takes the upper tail of a Poisson-binomial distribution). The majority of such a panel tends, as judges are added, to the true majority 1$\{q(u)>\tfrac{1}{2}\}$, whereas the reference is the sample majority of $m$ votes. Their disagreement $D_{\infty}=\operatorname{mean}_u$ Pr[true majority $\neq$ sample majority \textbar{} votes] does not vanish as judges are added, so the fraction removed by a conditionally independent panel is also below 1. If the judges' verdicts are independent of the human votes given $q(u)$, any rater's expected disagreement with the sample majority is at least $D_{\infty}$. The fraction removed varies non-monotonically with single-judge accuracy (it tends to 0 both as pass probabilities tend to $\tfrac{1}{2}$ and as the rater always gives the true majority), so the difference between observed and reference can be read as correlation between judges only when the reference's $D_1$ matches the observed one: the null model reproduces the observed $D_1$ by construction, while the random-annotator reference is comparable only on item sets where its single-judge disagreement rate is close to the observed one. We also report the fraction of the removable part that is removed, $(D_1-D_9)/(D_1-D_{\infty})$.

\textbf{K-curve.} We report observed and null-model $D_K$ for $K=1$, 3, 5, 7, 9; their difference is the excess disagreement, and 1 $-D_9/D_5$ summarizes the further reduction. If the excess disagreement comes from errors common to all judges, it tends to a positive limit as $K$ grows. Both the further reduction and the fraction removed depend on the shape of the null model: panels conditionally independent given $q$ can produce very different K-curves at the same $D_1$. The coin-band family sets the pass probability to $\tfrac{1}{2}$ when $|q-\tfrac{1}{2}|<c$ and to 1$\{q>\tfrac{1}{2}\}$ otherwise, so that $D_K\equiv D_1$ and both the fraction removed and the further reduction are 0; the independent-lapse family sets the pass probability to $\epsilon_0+(1-2\epsilon_0)\cdot$1$\{q>\tfrac{1}{2}\}$, and $D_K$ drops quickly to near $D_{\infty}$. Each of the three families has one parameter and can reproduce the same $D_1$; they differ in which vote strata the disagreement falls on: the coin-band family concentrates it on strata where humans disagree (4:1 and 3:2 at $m=5$), the independent-lapse family puts comparable amounts on the 5:0 and 4:1 strata, and the logit family lies in between. We therefore stratify the $m=5$ items by the number of minority votes and compare each stratum's observed single-judge disagreement rate with each family's prediction (the vote-stratified diagnostic). Each family's parameters are calibrated on all items to the observed $D_1$, so the test is of the same-family curve calibrated on all items, and the predictions of the null model calibrated on unanimous items are reported separately. The logit family comes in two variants, per-judge slopes (the form of the null model) and a shared slope. This diagnostic can only rule out shapes that run against the data; it cannot identify the shape, and the three families do not exhaust all shapes.

\textbf{Lapse-logit family.} The two-parameter family of Section~\ref{sec-null} is a logit curve with a fixed lapse probability, one curve per judge:

\begin{equation}\label{eq-C18}
g_j(q)=\epsilon_j+(1-2\epsilon_j)\,\operatorname{expit}\bigl(b_j\operatorname{logit}q\bigr)
\end{equation}

Here expit is the inverse of logit, $\epsilon_j$ is the lapse probability, and $b_j$ is the slope. The family is fitted per judge by binomial likelihood on the six vote cells 5:0 to 0:5. Calibration item sets: the null model is calibrated per judge and version on the human-unanimous items for the removal and co-error tests of Section~\ref{sec-r-coerror}; the lapse-logit family is instead fitted to the vote counts of all items with five votes, and the vote-stratified diagnostic calibrates each family on all items.

\textbf{Range without a shape assumption.} Given only each classifier's accuracy and no assumption of independence, upper and lower bounds on majority-vote accuracy can be written as a linear program in the joint probabilities of correct/incorrect patterns \citep{narasimhamurthy2005bounds}. We follow the idea of fixing the margins and optimizing over all compatible distributions, but we keep conditional independence given the item and free the shape of the response curve instead. The reference is again the five-vote sample majority, so the problem is non-convex, and we compute the bounds with a linear relaxation and branch-and-bound. The panel class is: all judges share one response curve $g(q)$ that is monotone non-decreasing and on the same side as humans ($g\le\tfrac{1}{2}$ when $q<\tfrac{1}{2},g\ge\tfrac{1}{2}$ when $q>\tfrac{1}{2}$), conditionally independent given the human pass probability. The constraints are the single-judge disagreement rates of the $m=5$ items stratified by minority votes (5:0, 4:1, 3:2), each set to its observed value. After $g$ is discretized as piecewise constant on a partition of the $q$ axis, the objective and constraints are separable functions of the piece values, and the monotonicity and same-side constraints form a polyhedron; taking chords and tangents for the convex and concave parts gives a linear relaxation, and we run spatial branch-and-bound. Each bound is reported as a pair of numbers: one end is a value attained by a feasible panel, the other a proven bound. The denominator $D_1$ of the fraction removed is fixed at the observed value, and the co-error ratio is converted from the bounds on expected co-error. The bounds hold only for the class of piecewise-constant curves on the partition used. That they do not change as the partition is refined (388, 748, 1,508 pieces) is numerical evidence, not a proof for the class of continuous curves. To our knowledge, earlier panel studies \citep[e.g.,][]{kohli2026ninejudges} report the prediction under a single specification of the null model; these bounds quantify how much the conclusion depends on the shape assumption.

\subsection{Within-Pool Vote Correlation}\label{app-c8}

The null model of Section~\ref{sec-null} treats votes within a pool as independent given the item (A2). If votes remain correlated given the item, the null can underpredict the co-error rate. Appendix~\ref{app-d7} reports how much correlation could close the observed gap under the fitted models and why the add-vote follow-up cannot establish a bound for the eligible frame. This section describes what the votes can identify about that correlation and how the design affects the bias from ignoring it. The results below use fitted priors and simulations with known truth. The public snapshot (commit \nolinkurl{0f01017}) omits the code for this within-pool sensitivity analysis.

\textbf{Model.} Let the human pass probability of an item be $q\sim G$. A pool's pass probability $\pi$ on the item follows

\begin{equation}\label{eq-C19}
\pi\mid q\sim\mathrm{Beta}\bigl(q\,c_\rho,\,(1-q)\,c_\rho\bigr),\quad c_\rho=(1-\rho)/\rho
\end{equation}

so that $\mathrm{E}[\pi\mid q]=q$ and $\operatorname{Var}[\pi\mid q]=\rho q(1-q)$; the pool's $m$ votes are Binomial($m,\pi$), and different pools are independent given $q$. $\rho=0$ is A2. Judges are conditionally independent given $q$, with non-decreasing response curves $g_j$ on the human side ($g_j(q)>\tfrac{1}{2}$ exactly when $q>\tfrac{1}{2}$). On the event $A$ that an item is unanimous, with direction $o$, let $f_j(q)=|g_j(q)-o$\textbar{} be judge $j$'s error probability, $D_{1,j}=\mathrm{E}[f_j\mid A]$ its error rate, and $w_{\mathrm{rev}}$ = Pr[$q$ lies on the other side of $\tfrac{1}{2}\mid A$] the \emph{reversal mass}. An analyst who assumes $\rho=0$ calibrates each judge to the same $D_{1,j}$ and predicts the null co-error $F_0$; the true null co-error is $F_{\rho}$, and $F_{\rho}/F_0$ is the co-error ratio that conditionally independent judges would show solely because $\rho$ is ignored.

\textbf{Proposition C2 (a single pool does not identify $\rho$).} With one pool of $m$ votes per item, let $\Pi_r=\mathrm{E}[\pi^r]$ and $\Gamma_r=\mathrm{E}[q^r]$. (a) The distribution $P(Y)$ of the number $Y$ of met votes and $(\Pi_0,\ldots,\Pi_m)$ determine each other: $\Pi_r=\sum_YP(Y)$ C($Y,r$)/C($m,r$). (b) $\Pi=\Lambda_{\rho}\Gamma$, where $\Lambda_{\rho}$ is lower triangular with a positive diagonal: row $r$ holds the coefficients, as a polynomial in $q$, of $\prod_{i<r}(q+i/c_{\rho})/\prod_{i<r}(1+i/c_{\rho})$. (c) Hence $(G,\rho)$ is compatible with $P(Y)$ exactly when the first $m$ moments of $G$ equal $\Lambda_{\rho}^{-1}\Pi$, a truncated Hausdorff moment problem, and $\rho=0$ is always compatible. Every $\rho$-dependent null quantity is therefore an interval over the compatible $\rho$, and the co-error ratio of 2.12 reported in Section~\ref{sec-r-coerror} is its value at the $\rho=0$ end.

\textbf{Proof.} (a) $Y\mid\pi\sim$ Binomial($m,\pi$) gives E[C($Y,r$) \textbar{} $\pi$] = C($m,r$)$\pi^r$; the inverse is the triangular change between the Bernstein and power bases. (b) The $r$-th moment of Beta($qc_{\rho},(1-q)c_{\rho}$) is $\prod_{i<r}(qc_{\rho}+i)/(c_{\rho}+i)=\prod_{i<r}(q+i/c_{\rho})/(1+i/c_{\rho})$, a polynomial of degree $r$ in $q$; average over $G$. (c) By (a) and (b), $P(Y)$ depends on $(G,\rho)$ only through $\Pi$; $\Lambda_0$ is the identity, so taking $G$ to be the distribution of $\pi$ is compatible with $\rho=0$. $\blacksquare$

In a simulated world with $\rho=0.18$, the single-pool vote distribution is compatible with every $\rho$ in [0, 0.35] (linear-programming residual 0). On our data, under per-version Beta priors, the profile log-likelihood at $\rho=0.2$ relative to $\rho=0$ is $-6.0$ on gold and between $-1.9$ and +0.04 on M1--M5, whereas the joint likelihood of the primary and retest groups rises by 9.3. What a single pool says about $\rho$ comes from the assumed Beta shape.

\textbf{Proposition C3 ($\rho$-free bounds on co-error).} Fix a version $v$ and a direction $o$, and let $A_{\mathit{vo}}$ be the event that an item of version $v$ is unanimous with direction $o,D_{1,j}^{\mathit{vo}}=\mathrm{E}[f_j\mid A_{\mathit{vo}}]$, and $w_{\mathit{vo}}=\Pr[A_{\mathit{vo}}\mid A]$. (a) Given $A_{\mathit{vo}}$, monotone same-side curves make the $f_j$ co-monotone in $q$, so for any $G$ and $\rho,D_{1,j}^{\mathit{vo}}D_{1,j'}^{\mathit{vo}}\le\mathrm{E}[f_jf_{j'}\mid A_{\mathit{vo}}]\le\min(D_{1,j}^{\mathit{vo}},D_{1,j'}^{\mathit{vo}})$. (b) The pooled pair-averaged co-error $\bar{F}$ therefore lies between $\bar{F}_{\mathrm{lo}}$ and $\bar{F}_{\mathrm{hi}}$, where

\begin{equation}\label{eq-C20}
\begin{gathered}
\bar{F}=\sum_{v,o}w_{vo}\,\frac{1}{J(J-1)}\sum_{j\neq j'}\mathrm{E}[f_jf_{j'}\mid A_{vo}], \\
\bar{F}_{\mathrm{lo}}=\sum_{v,o}w_{vo}\,\frac{1}{J(J-1)}\sum_{j\neq j'}D_{1,j}^{vo}D_{1,j'}^{vo}, \\
\bar{F}_{\mathrm{hi}}=\sum_{v,o}w_{vo}\,\frac{1}{J(J-1)}\sum_{j\neq j'}\min\bigl(D_{1,j}^{vo},D_{1,j'}^{vo}\bigr)
\end{gathered}
\end{equation}

\textbf{Proof.} (a) The lower bound is Chebyshev's association inequality for co-monotone functions; the upper bound follows from $f_j\le 1$. (b) Average (a) over ordered judge pairs and sum over cells with the nonnegative weights $w_{\mathit{vo}}$. $\blacksquare$ The order of aggregation matters. Within each cell we first take each judge's error rate, then the product (or the minimum) for each ordered judge pair, then the average over the $J(J-1)$ pairs; only then are the cells weighted by their share of unanimous items. Pooling the cells first would mix directions, and versions with different response curves, on which the $f_j$ need not be co-monotone in $q$: the product of pooled error rates is then not in general a lower bound, and the minimum of pooled rates is a valid but looser upper bound. On the 3,722 unanimous items behind the co-error ratio of Section~\ref{sec-r-coerror}, summed over the 12 version $\times$ direction cells, the bounds are 0.085\% and 1.82\%; against the observed co-error of 0.958\%, conditional independence with monotone same-side curves alone pins the ratio only to [0.53, 11.3]. The force of the co-error test comes from the shapes of the prior and of the response curve, and $\rho$ is one dimension of that shape.

\textbf{Proposition C4 (the reversal mass bounds the fraction removed).} With same-side curves, conditional independence, and odd $K$: (a) $D_K\ge w_{\mathrm{rev}}$/2, so the fraction removed by a $K$-judge majority, 1 $-D_K/D_1$, is at most 1 $-w_{\mathrm{rev}}/(2D_1)$; (b) as $K\to\infty$ with slopes bounded away from 0, $D_K\to w_{\mathrm{rev}}$ and the fraction removed tends to 1 $-w_{\mathrm{rev}}/D_1$. \textbf{Proof.} (a) On the reversal region every judge errs with probability at least $\tfrac{1}{2}$; the probability that a majority of independent judges errs is non-decreasing in each judge's error probability and equals $\tfrac{1}{2}$ when all of them equal $\tfrac{1}{2}$; integrate over the reversal region. (b) The law of large numbers given $q\neq\tfrac{1}{2}$. $\blacksquare$ A larger $\rho$ puts more mass on the reversal region and so lowers what a conditionally independent panel can remove. With $\rho$ added to the null model of Section~\ref{sec-null}, at $\rho=0$, 0.1, 0.175, and 0.25 the 9-judge null removes 82.5\%, 68.3\%, 51.5\%, and 27.1\%, the $K\to\infty$ limit is 93.0\%, 76.7\%, 56.1\%, and 28.8\%, and the bound (a) is 96.5\%, 88.3\%, 78.1\%, and 64.4\%; the bound holds at all 9 grid values of $\rho$. The limit reaches the observed 49.7\% at $\rho=0.194$, and the 9-judge null at 0.181.

\textbf{Proposition C5 (tail effective votes do not saturate).} For a pool of $m$ votes, $-$ln $\Pr[Y=m\mid q]=(1-q)\cdot m_{\mathrm{tail}}(\rho,m)+O((1-q)^2)$, with

\begin{equation}\label{eq-C21}
m_{\mathrm{tail}}(\rho,m)=\sum_{i<m}c_{\rho}/(c_{\rho}+i)
\end{equation}

The sum equals $c_{\rho}$ times a difference of two digamma values, so $m_{\mathrm{tail}}=c_{\rho}$ ln $m+O$(1) is unbounded in $m$, whereas the Kish effective sample size $m/(1+(m-1)\rho)$ saturates at 1/$\rho$. \textbf{Proof.} $\Pr[Y=m\mid q]=\mathrm{E}[\pi^m\mid q]=\prod_{i<m}[1-(1-q)c_{\rho}/(c_{\rho}+i)]$; expand the logarithm. $\blacksquare$ At $\rho=0.18$ and $m=5$, 20, and 200, $m_{\mathrm{tail}}$ is 3.65, 8.10, and 17.84, against Kish values of 2.91, 4.52, and 5.43. Near unanimity, where co-error is measured, a unanimous pool of $m$ correlated votes carries the information of $m_{\mathrm{tail}}$ independent votes, fewer than the $m$ counted by an analyst who assumes $\rho=0$, and the gap grows with $m$.

\textbf{Proposition C6 (same-pool and cross-pool human pairs).} Let the reference come from one pool, and draw two further annotators either from one new pool (correlation $\rho_{\mathrm{new}}$) or from two different new pools, all independent of the reference pool given $q$. On the reference pool's unanimous items (event $A$) with $o=1$, the probability that both annotators err is $F_{\mathrm{cross}}=\mathrm{E}[(1-q)^2\mid A]=\phi_2$ for a cross-pool pair and $F_{\mathrm{same}}=\phi_2+\rho_{\mathrm{new}}(\phi_1-\phi_2)$ for a same-pool pair, where $\phi_1=\mathrm{E}[1-q\mid A]$; hence

\begin{equation}\label{eq-C22}
F_{\mathrm{same}}/F_{\mathrm{cross}}=1+\rho_{\mathrm{new}}(\phi_1-\phi_2)/\phi_2
\end{equation}

(replace 1 $-q$ by $q$ when $o=0$). When the null model gives both pair types the same expectation, the ratio of their two co-error ratios equals $F_{\mathrm{same}}/F_{\mathrm{cross}}$ and does not depend on the response-curve shape of the null. \textbf{Proof.} Given $q$, the pass probabilities of different pools are independent with mean $q$, and E[(1 $-$ $\pi)^2\mid q]=(1-q)^2+\rho_{\mathrm{new}}q(1-q$), where $q(1-q)=(1-q)-(1-q)^2$; selection depends only on the reference pool. $\blacksquare$ In simulations with known $\rho_{\mathrm{new}}=0$, 0.10, 0.18, and 0.20, Eq.~\eqref{eq-C22} predicts 1.000, 1.347, 1.534, and 1.575, and the simulated ratios are 1.003, 1.344, 1.525, and 1.576.

\textbf{Design.} Table~\ref{tab-C2} gives population quantities in a simulated world in which every pool has $\rho=0.18$ and the analyst assumes $\rho=0$ and refits the prior on all items. With $\rho$ ignored, more votes in one pool do not bring the ratio back to 1: from 5 to 20 votes the ratio over all unanimous items rises from 2.36 to 3.39, and on the 5:0 side from 1.24 to 2.08. More independent pools of 5 votes lower it slowly (2.36, 2.03, 1.43, 1.24, and 1.12 for 1, 2, 4, 8, and 32 pools). At 20 votes in total, more pools is better: 3.39 for one pool of 20, 2.07 for $2\times 10$, 1.43 for $4\times 5$, 1.32 for $5\times 4$, and 1.11 for $10\times 2$. The bias in the fraction removed runs through the reversal mass (Proposition C4) and is within 1 percentage point with 4 or more pools of 5 votes, whereas a single pool needs more than 100 votes. In simulations of complete datasets (200 per design), putting the true $\rho$ into the posterior brings the mean ratio to 1.01--1.03 for one pool of 5, 10, or 20 votes and for two pools of 5, against 2.24--3.61 when $\rho$ is ignored. Table~\ref{tab-C2} is numerical, computed in one world under one prior treatment.

\begin{table}[htbp]
\centering
\caption{Apparent co-error ratio $F_{\rho}/F_0$ when the analyst ignores a within-pool correlation of $\rho=0.18$, by design (pools $\times$ votes per pool). Population quantities in the simulated world, with the analyst refitting the prior under $\rho=0$; ``5:0 side'' uses only items on which every vote is ``met''. The last column is the true null fraction removed minus the analyst's, in percentage points.}\label{tab-C2}
\footnotesize
\setlength{\tabcolsep}{3pt}
\begin{tabular}{@{}lrrrr@{}}
\toprule
Design & \parbox[b]{4.4em}{\raggedleft Votes per item} & \parbox[b]{4.4em}{\raggedleft Ratio, all unanimous items} & \parbox[b]{4.4em}{\raggedleft Ratio, 5:0 side} & \parbox[b]{4.4em}{\raggedleft Bias in fraction removed} \\
\midrule
$1\times 2$ & 2 & 1.66 & 0.92 & $-24.2$ \\
$1\times 5$ & 5 & 2.36 & 1.24 & $-36.2$ \\
$1\times 10$ & 10 & 3.04 & 1.67 & $-27.6$ \\
$1\times 20$ & 20 & 3.39 & 2.08 & $-13.5$ \\
$1\times 50$ & 50 & 3.14 & 2.31 & $-3.5$ \\
$2\times 5$ & 10 & 2.03 & 1.45 & $-10.2$ \\
$4\times 5$ & 20 & 1.43 & 1.33 & $-0.4$ \\
$8\times 5$ & 40 & 1.24 & 1.22 & 0.0 \\
$32\times 5$ & 160 & 1.12 & 1.12 & 0.0 \\
$2\times 10$ & 20 & 2.07 & 1.67 & $-2.5$ \\
$5\times 4$ & 20 & 1.32 & 1.26 & $-0.2$ \\
$10\times 2$ & 20 & 1.11 & 1.09 & 0.0 \\
\bottomrule
\end{tabular}
\end{table}

\section{Supplementary Results}\label{app-d}

This appendix follows the results in Section~\ref{sec-results}. Table~\ref{tab-release-coverage} lists what the pinned public snapshot covers \citep{li2026repo}. The release script \nolinkurl{experiments/release/151_reproduce.py} checks regenerated release figures and tables (L1) and compares 35 derived JSON outputs from recorded reruns (L2). The separate renderer \nolinkurl{experiments/figures/arxiv_v1.py} draws the 12 paper figures for each version from released summaries. The public ranking code accounts for numerical ties. Corrected human-anchor results agree with the integer-score calculation in Appendix~\ref{app-c3}.

\subsection{\texorpdfstring{Excess Flips: Specifications and Per-Judge Results (Section~\ref{sec-r-inertia})}{Excess Flips: Specifications and Per-Judge Results (Section 5.2)}}\label{app-d1}

Run-to-run variability itself is small but not negligible. At temperature 0, the 5 verdicts of a judge on the same gold item disagree at least once in only 6.7\% [5.4, 8.1] of cases. Over all repeated items, the 9 judges' mean pairwise disagreement rate is 3.6\% [3.1, 4.2], ranging on gold from 1.0\% for claude-opus-5 to 6.7\% for claude-haiku-4.5. Without removing run-to-run variability, a judge with a high rerun disagreement would be misjudged as the one most affected by rubric writing.

\begin{figure}[htbp]
\centering
\includegraphics[width=\columnwidth]{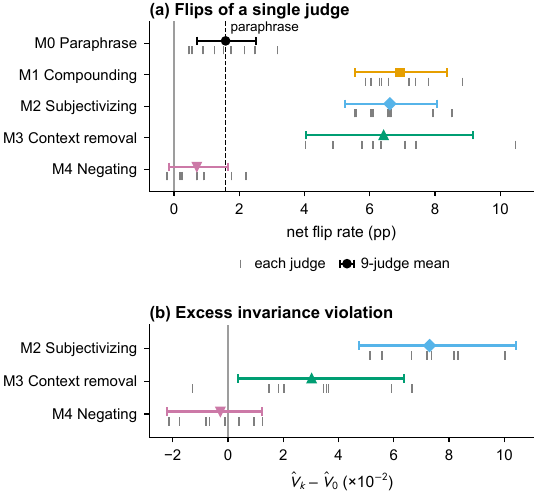}
\caption{(a) Net flip rate by version, each on its own units. Filled markers: average of the nine judges with 95\% intervals; ticks: single judges; dashed line: panel average under paraphrase. (b) Per-judge excess flips over paraphrase, $\hat{V}_k-\hat{V}_0$, for M2--M4, using the same marker conventions. Table~\ref{tab-2} includes M1 in the main panel-level analysis.}\label{fig-D1}
\end{figure}

Figure~\ref{fig-D1}(a) shows net flip rates. Paraphrasing also moves judges: the net flip rate of M0 is +1.6 [+0.7, +2.5] percentage points. On the 230 units with a human control, the human net flip rate under paraphrase is +2.59 [+0.39, +5.02], comparable to that under an unchanged criterion with only the annotator group swapped (+2.50 [+0.77, +4.24]), and after removing pool effects the human share of ``met'' moves by only $-1.3$ [$-4.0$, +1.4] percentage points: on the human side, M0 is a meaning-preserving control. On the same units the nine judges' M0 net flip rate is +1.20 [+0.58, +1.93]; the difference, judges minus humans, is $-1.39$ [$-3.92$, +0.88], so the judges' extra flips under paraphrase do not exceed the human control.

With binomial noise removed on both sides, $\hat{V}_0=1.29$ [0.90, 1.74] ($\times 10^{-2}$, 482 units).

For the per-judge excess of the invariance violation over paraphrase (Eq.~\eqref{eq-C1}, Figure~\ref{fig-D1}(b)), all 9 judges are significantly positive for subjectivizing, 2 for context removal, and 0 for negating.

Under the specification that removes only gold-side run-to-run variability (Figure~\ref{fig-D1}(a); each version drawn from a different set of units, descriptive only), the net flip rates of compounding, subjectivizing, and context removal are 4--11 percentage points for all 9 judges, and negating is near 0. On the same set of units, this specification gives compounding +4.98, subjectivizing +7.10, and context removal +2.48 [$-0.56$, +6.10]. Its difference from the two-sided main specification is distinguishable only for compounding $(-0.55\ [-1.02,-0.12])$: the compounded version varies more between runs, and the one-sided specification counts this part as a writing effect. The flip rate of the 9-judge majority is only about 0.5--2 percentage points below that of a single judge, so the change caused by rubric writing is mostly shared by the judges.

The excess alone does not show that judges violate invariance, because not every rewrite preserves what the criterion asks for. Compounding adds a requirement by construction, and subjectivizing and context removal also make annotators change their verdicts: on the same units, the human majority flips more than with only the annotator group swapped by +7.0 [+4.2, +10.0] (compounding), +2.7 [+0.5, +5.0] (subjectivizing), and +3.1 [$-0.2$, +6.8] (context removal) percentage points, and by only +0.6 [$-1.2$, +2.5] for negating. Taking the human net flip rate under paraphrase as the zero point (individual pairwise specification), only the compounding excess is significant on the human side (+5.2 [+1.9, +8.6]). The following coefficient addresses how judge changes track human changes across units (Section~\ref{sec-r-sensitivity}).

\textbf{Rewrite magnitude.} Measured by normalized character edit distance, the magnitude of each operator's rewrite relative to gold (median [quartiles]) is: M0 0.29 [0.23, 0.38], compounding 0.42 [0.35, 0.49], subjectivizing 0.75 [0.66, 0.82], context removal 0.43 [0.30, 0.53], negating 0.25. Compounding only appends one requirement after the original criterion (length ratio 1.71, 0 changes beyond the length difference), and context removal mainly deletes (length ratio 0.79); the lower quartile of subjectivizing is already above the upper quartile of M0. The slope of M0's own flip rate on edit distance is +2.0 [$-0.9$, +5.7] percentage points per unit; by this slope, magnitude differences explain only +0.2 for compounding, +0.8 for subjectivizing, and +0.3 percentage points for context removal. Regressing at the unit level with the magnitude difference as covariate, the excess flips are compounding +4.63 [+2.25, +7.29], subjectivizing +8.13 [+3.92, +13.33], and context removal +3.30 [+0.50, +6.85]. Subjectivizing rewrites are larger than almost all paraphrases, so its adjustment extrapolates M0's flat relation to larger magnitudes. The check uses a character-level metric.

\textbf{Human reference.} The human excess over M0 uses primary-group gold--rewrite pairs across pools (467 M1 and 438 M2 units) and a separate 230-unit human M0 control. The judge excess pairs repeated gold, rewrite and M0 verdicts (294 M1 and 285 M2 units). Both estimates remove binomial sampling variability within version. The human excess is +3.89 [+1.74, +5.98] points for M1 and +2.41 [+0.61, +4.22] for M2. Subtracting the human estimate from the judge estimate within each common task resample gives +0.53 [$-2.02$, +3.36] and +4.88 [+2.08, +7.93] points, respectively. The comparisons use different unit sets. Attributing the difference to judge behavior would require comparable unit distributions and human pass probabilities across the pools supplying each version. Context removal has no same-person pairs, so its human side is mixed with between-pool differences, and the same difference, +0.80 [$-2.59$, +4.63], is for reference only. Compounding passed only the 20\% sample audit, with a residual failure rate of 6.1\% (Wilson upper bound about 10\%); removing the families most likely to be failures puts the excess in [+1.05, +4.91], and at the upper bound in [+0.31, +5.15]. Subjectivizing exceeds context removal by +4.27 [+0.25, +8.42]. The excess measures squared movement beyond paraphrase. The following coefficient measures how signed judge and human changes covary across units in a same-person sample (Section~\ref{sec-r-sensitivity}).

\subsection{\texorpdfstring{Following Coefficient: Values and the Primary-Group Specification (Section~\ref{sec-r-sensitivity})}{Following Coefficient: Values and the Primary-Group Specification (Section 5.3)}}\label{app-d2}

Sensitivity is estimated on the 239 same-person units, with human noise removed under the unpooled specification of Appendix~\ref{app-c2}. Intervals for the mean shift: compounding, humans $-5.23\ [-7.78,-2.85]$ and panel $-3.90\ [-6.67,-1.39]$ percentage points; subjectivizing, humans +4.15 [+1.39, +7.03] and panel +6.23 [+2.91, +9.89]. In Figure~\ref{fig-2} units scatter widely on both axes, mostly from measurement noise on the two sides (on compounding, human noise is about 59\% of $\operatorname{Var}[\hat{\delta}_{\mathrm{H}}]$), so the following coefficient is read from the noise-corrected second moments, the intervals of Table~\ref{tab-D1}.

Table~\ref{tab-D1} reports the following coefficient by the rule of Appendix~\ref{app-c2}, with each column computed on the same set of units. For compounding, the denominator's interval excludes 0, $\hat{\beta}=1.53$, and the Fieller set [1.16, 2.89] is bounded with its lower end above 1: after removing the estimated human noise, judges over-follow. The Frisch interval [0.63, 1.89] contains 1, which is not a contradiction: it does not use the estimate of human noise, and its lower end corresponds to human noise equal to 0. The Frisch outer envelope including sampling error is [0.39, 2.81] for compounding and [0.43, 3.03] for subjectivizing, and the credible upper bound on $\beta$ for compounding is the upper end of the former. For subjectivizing, $\hat{\beta}=1.07$ and the Fieller set [0.74, 1.70] contains 1, so the current data cannot distinguish under-following from over-following. $\hat{\beta}$ that passes the identifiability screen is biased toward 0 when the denominator is small (Appendix~\ref{app-c2}) and should be read with its intervals. Over-reaction (Eq.~\eqref{eq-C3}): systematic over-reaction for compounding is +4.12 [+1.02, +9.49] percentage points, i.e., judges as a whole become stricter by less than the amount implied by $\hat{\beta}$ and the mean human shift (about $-8.0$ percentage points, against an observed $-3.90$). The following coefficient $\beta$ is defined across units and is unrelated to the size of the mean shift, and the gap between the two is absorbed by systematic over-reaction; individual over-reaction is indistinguishable from 0. For subjectivizing, systematic over-reaction is indistinguishable from 0, and individual over-reaction is positive (+2.95 [+1.28, +4.33], $\times 10^{-2}$).

The Fieller set is conditional on the estimate of human noise: the estimated noise share $\hat{\sigma}^2_{\mathrm{H}}/\hat{V}_{\mathrm{H}}$ is 59.0\% [43.9, 80.6], and the lower end of the Fieller set stays above 1 for shares above 52.2\%.

\begin{table*}[htbp]
\centering
\caption{Following coefficient $\beta$ (Eq.~\eqref{eq-3}). Compounding and subjectivizing use the 239 same-person units, with each column computed on the same set of units; M0 uses the paraphrase-control group's 230 units (noise specification in Appendix~\ref{app-c2}). The Frisch interval is the identified set formed from point estimates of the moments and does not include sampling error.}\label{tab-D1}
\footnotesize
\begin{tabular}{@{}lrrrrrr@{}}
\toprule
Operator & Units & \parbox[b]{8.0em}{\raggedleft Denominator $\hat{V}_{\mathrm{H}}-\hat{\sigma}^2_{\mathrm{H}}\ (\times 10^{-2})$} & $\hat{C}\ (\times 10^{-2})$ & \parbox[b]{5.2em}{\raggedleft Frisch interval (all units)} & $\hat{\beta}$ & \parbox[b]{6.4em}{\raggedleft Part of Fieller set with the sign of $C$} \\
\midrule
M1 compounding & 239 & +1.42 [+0.48, +2.56] & +2.17 [+0.95, +3.52] & [0.63, 1.89] & 1.53 & [1.16, 2.89] \\
M2 subjectivizing & 239 & +2.67 [+1.28, +4.19] & +2.87 [+1.52, +4.41] & [0.65, 2.10] & 1.07 & [0.74, 1.70] \\
M0 paraphrase & 230 & +1.03 [$-0.06$, +2.34] & +0.009 [$-0.225$, +0.282] & Uninformative & Not identified & Entire real line \\
\bottomrule
\end{tabular}
\end{table*}

Under paraphrase, neither humans nor judges move much, the covariance is near 0, and $\beta$ cannot be identified. A comparison that does not depend on $\beta$: on the 230 common units, the difference between the panel's mean shift under compounding and under paraphrase is $-4.3\ [-7.2,-1.8]$ percentage points, and under subjectivizing +5.8 [+2.3, +9.3], both beyond paraphrase.

On the primary group's paired units (the two sides are different annotator pools, so between-pool differences are included), the slope from Eq.~\eqref{eq-C2} is 1.03 [0.87, 1.23] for compounding (467 units) and 0.82 [0.60, 1.07] for subjectivizing (438). Slopes that include between-pool differences are expected to be biased toward zero and are only descriptive; the following coefficient is taken from the same-person pairs.

\subsection{\texorpdfstring{Downstream Rankings (Section~\ref{sec-r-ranking})}{Downstream Rankings (Section 5.4)}}\label{app-d3}

\begin{figure}[htbp]
\centering
\includegraphics[width=\columnwidth]{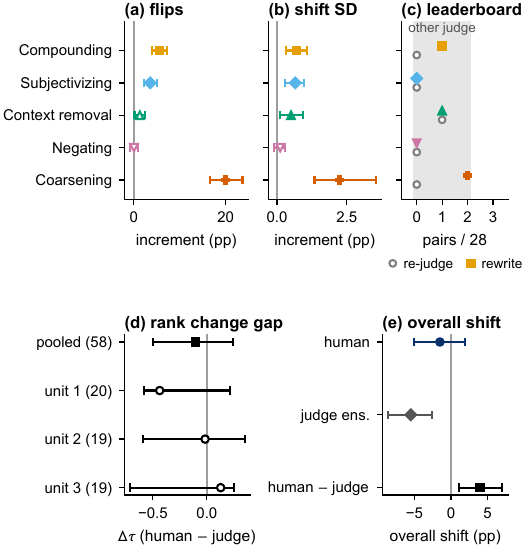}
\caption{Effect of rubric writing on the ranking of 8 evaluated models (panel of the 4 representative judges). (a) Within-task flip rate and (b) across-model standard deviation of the score shift, both as $\Delta^{\mathrm{rank}}_k$ of Eq.~\eqref{eq-C5} (excess over paraphrase, not coverage-normalized, percentage points); error bars in (a)(b) are 95\% task-cluster intervals without multiple-comparison correction, filled markers are Holm-corrected permutation $p<0.05$ and hollow markers are not significant. (c) Number of the 28 model pairs whose winner by mean score changes: colored for rewrites, hollow gray for the unchanged rerun; the gray band is the range between pairs of the 4 representative judges under gold criteria. (d) Human minus panel difference in Kendall's $\tau_b$ between the gold and M1 rankings. Human scores use the five-annotator majority. The filled square pools the three closed blocks. Hollow markers show the individual blocks, with task counts in parentheses. (e) Pooled mean score shift (Section~\ref{sec-ranking}); error bars in (d)(e) are likewise 95\% task-cluster intervals.}\label{fig-D2}
\end{figure}

Writing effects are scaled against the change caused by switching judges under gold criteria. Under gold criteria, the 8-model ranking flip rate between pairs of the 4 representative judges ranges from 0\% to 7.1\% (Kendall $\tau$ 0.86--1.00). Figure~\ref{fig-D2} gives the excess of each rewrite over paraphrase (Eq.~\eqref{eq-C5}) for the panel of the 4 representative judges (task scores averaged element-wise). Paraphrase itself produces +0.95 [+0.40, +1.58] percentage points more within-task flips than an unchanged rerun (p = 0.001), so the main test takes paraphrase as the zero point.

Of the 28 model pairs, one pair under compounding, one under context removal (as many as under its unchanged rerun), and two under coarsening change their winner, no more than when the judge is changed. Few flipped pairs do not show that rankings are stable: at the effect sizes of Table~\ref{tab-D2}, a test that counts flipped pairs has only 21\% power under compounding and 33\% under subjectivizing.

The share of criterion families replaced differs across versions (paraphrase 31\%, compounding 71\%, subjectivizing 40\%, context removal 26\%, negating 36\%, coarsening 100\%), and the excess scales roughly with coverage. After coverage normalization, the within-task flip excess of context removal is +5.59 [+1.59, +9.86] percentage points (Holm p = 0.018, 0.138 without normalization), significant for both statistics, while the conclusions of the other 9 contrasts are unchanged. The unnormalized specification counts coverage differences as writing effects, and the normalized one relies on linear scaling. Coarsening also merges an average of 6.6 criteria into 2; against a control that ``draws 2 criteria at random from the gold criteria'', the within-task flip rate is 24.2\% vs. 7.6\% (95\% range over 200 controls [6.3, 8.6]), which shows how the observed coarsening result compares with reducing the count by random selection.

Coarsening's ranking flip rate is 7.1 percentage points above an unchanged rerun, with permutation p = 0.234, and Kendall $\tau$ drops from 1.00 to 0.86. Ranking flips look only at the sign of mean-score differences, so results are driven mainly by near-tied model pairs, and power is limited. If the model that generated all rewrites stays on the list of evaluated models (9 models, 36 pairs), coarsening changes the winner of 7 pairs (p < 1/2000), 5 of which involve that model, whose rank rises from 7th to 2nd; the main analysis therefore excludes it.

\textbf{Systematic shift.} Table~\ref{tab-D2} gives $s_{\mathrm{sys}}$ (Eq.~\eqref{eq-C6}), the flips it predicts (Eq.~\eqref{eq-C8}), and the power of the two tests at the observed effects. The test of $s_{\mathrm{sys}}>0$ gives two-sided p = 0.044 for compounding and 0.025 for subjectivizing, and 0.18 and 0.12 after Holm correction over the five rewrites. The single-task noise SD is 5--10 times $s_{\mathrm{sys}}$, which is why within-task flips are significant while few pairs flip on the leaderboard: the mean shift over tasks is dominated by $\vartheta$, a single task by noise. Of the 28 pairs, 5 under compounding lie below $\Delta$* (10 at the upper end of the interval of $s_{\mathrm{sys}}$), 4 under subjectivizing, and 16 under coarsening. Under compounding a test on $s_{\mathrm{sys}}$ needs about 1,464 tasks to detect 0.25 percentage points with 80\% power and 366 for 0.5.

Under the random-effects scenario of Eq.~\eqref{eq-C8} evaluated at the observed gold margins, the expected numbers of flipped pairs are of the same order as observed: 1.3 [0.1, 2.1] against 1 under compounding, 0.9 against 0 under subjectivizing, 4.0 against 2 under coarsening, and 0.0 against 0 under paraphrase. In the same scenario, a pair of models whose gold scores differ by less than about 1.7 percentage points (compounding), 1.4 (subjectivizing), or 4.9 (coarsening; point estimates) would swap order with probability at least 5\%, and under compounding 5 of the 28 observed margins are below 1.7. These margins come from $s_{\mathrm{sys}}$, which measures a shift that does not average out over tasks; they describe pairs drawn from the scenario, not any particular pair of our eight models, whose own shift differences we do not estimate pair by pair. The sign-flip test of $\vartheta=0$ (Appendix~\ref{app-c3}) gives $p=0.057$ for context removal, 0.19 for negating, and 0.0009 for coarsening, so for coarsening it rejects $\vartheta=0$ although the interval contains 0; the calibration covers only the noise structures of compounding and subjectivizing, and the interval remains the main specification.

\begin{table*}[htbp]
\centering
\caption{Systematic shift of the 8 evaluated models (4 representative judges, task scores averaged element-wise). $s_{\mathrm{sys}}$ in percentage points with 95\% task-cluster intervals; ``rerun only'' replaces the rewrite by an unchanged rerun at the same positions. Predicted flips and $\Delta$* are scenario quantities under Eq.~\eqref{eq-C8} with unlimited tasks $(s^2_{\mathrm{noise}}=0)$, evaluated at the observed gold margins, with the interval obtained by inserting the interval ends of $s_{\mathrm{sys}}$; observed flips are those of Figure~\ref{fig-D2}(c). Power is evaluated at the observed $s_{\mathrm{sys}}$ with the present number of tasks.}\label{tab-D2}
\footnotesize
\setlength{\tabcolsep}{3pt}
\begin{tabular}{@{}lrrrrrrrrr@{}}
\toprule
Version & Tasks & $s_{\mathrm{sys}}$, rewrite & \parbox[b]{5.2em}{\raggedleft $s_{\mathrm{sys}}$, rerun only} & \parbox[b]{4.8em}{\raggedleft Predicted flips (of 28)} & \parbox[b]{4.4em}{\raggedleft Observed} & $\Delta$* & \parbox[b]{4.4em}{\raggedleft MDE (80\%)} & \parbox[b]{4.4em}{\raggedleft Power, $s_{\mathrm{sys}}$ test} & \parbox[b]{4.4em}{\raggedleft Power, flipped-pair test} \\
\midrule
M0 paraphrase & 199 & \begin{tabular}[t]{@{}r@{}}$-0.12$\\{}[$-0.23$, 0.19]\end{tabular} & \begin{tabular}[t]{@{}r@{}}0.10\\{}[$-0.14$, 0.23]\end{tabular} & \begin{tabular}[t]{@{}r@{}}0.00\\{}[0.00, 0.13]\end{tabular} & 0 & 0.00 & 0.25 & --- & --- \\
M1 compounding & 235 & \begin{tabular}[t]{@{}r@{}}0.74\\{}[0.16, 1.11]\end{tabular} & \begin{tabular}[t]{@{}r@{}}0.15\\{}[$-0.16$, 0.30]\end{tabular} & \begin{tabular}[t]{@{}r@{}}1.29\\{}[0.05, 2.09]\end{tabular} & 1 & 1.72 & 0.62 & 93\% & 21\% \\
M2 subjectivizing & 228 & \begin{tabular}[t]{@{}r@{}}0.61\\{}[0.18, 0.91]\end{tabular} & \begin{tabular}[t]{@{}r@{}}$-0.06$\\{}[$-0.16$, 0.17]\end{tabular} & \begin{tabular}[t]{@{}r@{}}0.88\\{}[0.05, 1.55]\end{tabular} & 0 & 1.43 & 0.49 & 96\% & 33\% \\
M3 context removal & 95 & \begin{tabular}[t]{@{}r@{}}0.45\\{}[$-0.46$, 0.90]\end{tabular} & \begin{tabular}[t]{@{}r@{}}0.06\\{}[$-0.18$, 0.24]\end{tabular} & \begin{tabular}[t]{@{}r@{}}1.54\\{}[0.00, 2.40]\end{tabular} & 1 & 1.04 & 0.66 & 40\% & 4\% \\
M4 negating & 202 & \begin{tabular}[t]{@{}r@{}}0.12\\{}[$-0.20$, 0.30]\end{tabular} & \begin{tabular}[t]{@{}r@{}}0.09\\{}[$-0.12$, 0.20]\end{tabular} & \begin{tabular}[t]{@{}r@{}}0.42\\{}[0.00, 0.54]\end{tabular} & 0 & 0.27 & 0.26 & 18\% & 1\% \\
M5 coarsening & 203 & \begin{tabular}[t]{@{}r@{}}2.13\\{}[$-0.37$, 3.25]\end{tabular} & \begin{tabular}[t]{@{}r@{}}0.19\\{}[$-0.20$, 0.38]\end{tabular} & \begin{tabular}[t]{@{}r@{}}3.98\\{}[0.00, 5.63]\end{tabular} & 2 & 4.94 & 1.83 & 92\% & 37\% \\
\bottomrule
\end{tabular}
\end{table*}

\textbf{Robustness to claude-opus-5.} claude-opus-5 is both one of the four representative judges and one of the eight evaluated models. We remove it either as a judge (3 judges $\times 8$ models) or as an evaluated model (4 judges $\times 7$ models, 21 pairs) and resample both configurations jointly with the main one. The gold ranking is unchanged (Kendall $\tau=1.00$ with the main ranking in both cases), and the point estimates of $s_{\mathrm{sys}}$ for compounding and subjectivizing move by at most 0.16 percentage points. Which interval excludes 0 depends on the composition: without it as a judge, compounding gives 0.73 [$-0.16$, 1.14] and subjectivizing 0.77 [0.37, 1.11]; without it as an evaluated model, 0.81 [0.28, 1.19] and 0.46 [$-0.26$, 0.79] (in this joint resampling the main configuration gives 0.74 [0.21, 1.10] and 0.61 [0.21, 0.93]). All differences from the main configuration in $\tau$(Ref, $\mathrm{Rew}_v$) and in the number of flipped pairs have intervals containing 0, and the number of flipped pairs changes by at most one per version.

\textbf{Human anchor.} Across the 58 tasks with complete judge verdicts for both versions and all eight evaluated models, Kendall's $\tau_b$ between the gold and compounding rankings is 0.82 [0.30, 0.92] for humans and 0.93 [0.47, 1.00] for the judge panel. The paired difference (human minus panel) is $-0.10$ [$-0.50$, 0.24]. It has mixed signs across the three closed blocks (20, 19, and 19 tasks), and all three intervals contain zero (Figure~\ref{fig-D2}(d)). Under the gold criteria, the human scoring ties four pairs and agrees with the panel on the other 24. The human--panel $\tau_b$ is 0.93 [0.44, 0.98]. The mean score shift under compounding is $-5.5\ [-8.6,-2.6]$ percentage points for judges and $-1.5$ [$-5.0$, +1.9] for humans, a difference (humans minus judges) of +4.0 [+1.1, +7.0]: compounding lowers judge-assigned scores more than human-assigned ones. The mean score shift uses the polarity-directed scores of Appendix~\ref{app-c3} and is not on the same scale as the change in the share of ``met'' on same-person pairs in Section~\ref{sec-r-sensitivity}, so the two are not compared. With 58 tasks the anchor resolves this mean shift but not the systematic shift, whose MDE on the human side is 3.00 percentage points.

\subsection{\texorpdfstring{Error Decomposition and the Limit of Aggregation (Section~\ref{sec-r-decomp})}{Error Decomposition and the Limit of Aggregation (Section 5.5)}}\label{app-d4}

\textbf{Bias and total error.} Overall bias is at most $0.16\times 10^{-2}$ on every version (Section~\ref{sec-r-decomp}), and the leniency $\bar{\mu}^2$ common to all judges is no larger, so it does not affect the conclusions. The repeated items are not a random subset of the complete judgment set (Appendix~\ref{app-b7}), so the split between run-to-run variability and the judge-specific deviation (the first and fourth layers of Figure~\ref{fig-3}) is approximate (A3, Appendix~\ref{app-c5}); their sum, the overall bias, and the shared deviation do not depend on it. Against gold, the mean squared error of single verdicts rises by +3.11 [+1.96, +4.22] under compounding and by +2.93 [+1.61, +4.26] under coarsening ($\times 10^{-2}$; differences within the same resamples), with all four layers larger by point estimate; the differences for subjectivizing, context removal, and negating are +0.01 [$-0.99$, +1.02], +0.77 [$-0.51$, +2.18], and $-0.46$ [$-1.26$, +0.37]. Table~\ref{tab-2} sets the mean squared error in bold where this interval excludes 0.

\textbf{Floor decomposition.} Figure~\ref{fig-D3}(a) splits $\hat{\sigma}^2_{\eta}$ on all items into three terms by the identity of Appendix~\ref{app-c4}: the sample-majority floor 0.68--0.98, the error covariance relative to the majority 2.82--5.62, and the cross term $-4.20$ to $-2.76$ ($\times 10^{-2}$, here and below). The cross term is significantly negative on all six versions, so the gap between $\hat{\sigma}^2_{\eta}$ and the floor cannot be read as whether judges share errors; what matters is the error covariance relative to each reference's expectation. It exceeds the null-model expectation (red vertical line) for gold, compounding, subjectivizing, and coarsening (gold +1.03 [+0.52, +1.56], compounding +1.96 [+1.10, +2.85]), and exceeds the random-annotator reference (black vertical line) for the same versions; for context removal and negating the intervals contain 0 under both references. Measured against the true population majority, the floor is larger (1.70--2.44 under the EB prior). It measures how large the definitional part is when binary verdicts are compared with a proportion reference; it is not the reference for a panel with no shared deviation.

\begin{figure}[htbp]
\centering
\includegraphics[width=\columnwidth]{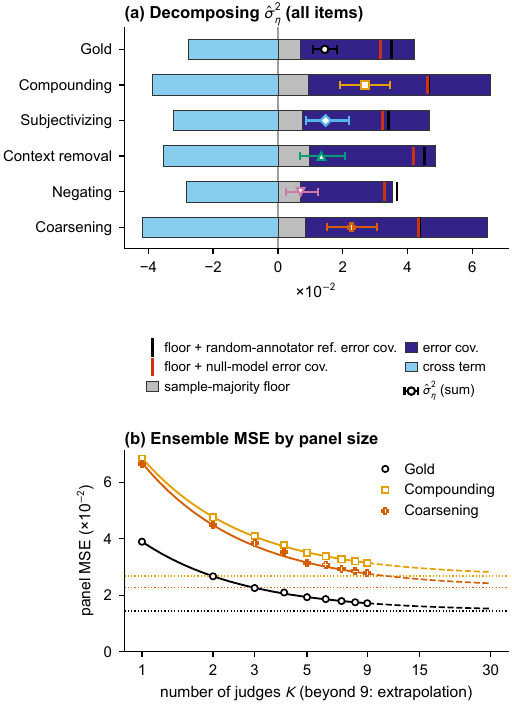}
\caption{(a) $\hat{\sigma}^2_{\eta}$ on all items, split by the identity of Appendix~\ref{app-c4} into the sample-majority floor (gray), the error covariance relative to the majority (indigo), and the cross term (light blue); hollow points and intervals are $\hat{\sigma}^2_{\eta}$, and black and red vertical lines are the floor plus the expected error covariance under the random-annotator reference and the null model. (b) Mean squared error of the average of $K$ of the 9 judges (each with overall bias removed): points are subset averages (all combinations when there are at most 36, otherwise 36 drawn at random), the solid line uses Eq.~\eqref{eq-5} with components estimated on the same complete-panel items, the dashed line for $K>9$ is an extrapolation, and the horizontal dotted line is $\hat{\sigma}^2_{\eta}$.}\label{fig-D3}
\end{figure}

\textbf{Limit of aggregation.} Figure~\ref{fig-D3}(b) re-expresses the same decomposition at the panel level; the agreement of points and line is algebraic and is not a test, and the extrapolation to $K>9$ relies on the premise of Eq.~\eqref{eq-5}. It uses the 4,867 items on which all 9 judges have a verdict and removes each judge's mean residual without the sampling correction. Its $K=1$ value is therefore below the total of Figure~\ref{fig-3} by slightly more than its bias layer. For compounding, the gap calculated from the unrounded values is 0.188 [0.091, 0.356] (displayed values: 7.02 and 6.84). It splits into three terms: 0.156, the unbiased overall bias $\hat{\mu}^2$ on the 753 items of Figure~\ref{fig-D3}(b) (0.159 on the 754 items of Figure~\ref{fig-3}, its bias layer); 0.011, the term $s^2_d/n$ that demeaning by the plug-in sample mean removes in addition $(\bar{d}^2=\hat{\mu}^2+s^2_d/n)$; and 0.021 from the different item sets. On gold, with the same 1,911 items in both figures, the gap of 0.021 is 0.018 of overall bias and 0.003 of $s^2_d/n$. On gold the mean squared error falls from 3.90 for a single judge to 1.72 for 9 judges, and on compounding from 6.84 to 3.15, each stopping near its own $\hat{\sigma}^2_{\eta}$. Agreement of the majority vote with the human majority rises by only 0.7--2.2 percentage points from 1 judge to 9 (gold 94.0\% $\to 95.1\%$, compounding 89.8\% $\to 91.9\%$); the 9-judge majority on compounding criteria is still below a single judge on gold criteria.

\textbf{Differences across versions.} Amplification of the shared deviation by rubric writing is detected only for compounding, with the evidence on unanimous items $(\times 10^{-2})$. Within the same resamples, the difference between compounding and gold in the excess of $\hat{\sigma}^2_{\eta}$ over the null model (Appendix~\ref{app-d6}) is +0.95 [+0.26, +1.71], and the intervals of the other four operators' differences from gold all contain 0; on all items, compounding's gap between $\hat{\sigma}^2_{\eta}$ and the sample-majority floor is higher by +0.97 [+0.13, +1.79]. The judge-specific deviation increases by +0.95 [+0.23, +1.60] for compounding and +1.41 [+0.11, +2.53] for coarsening (the estimate of judge-specific deviation is biased when the repeated subset is non-random (Appendix~\ref{app-c5}), so these two increases indicate direction only). For negating, the shared deviation on all items decreases by 0.75 [0.13, 1.34], which is not significant on unanimous items. Except for negating, the shared share is broadly the same across versions; what compounding and coarsening change is mainly the total amount of item-wise deviation. On gold, all 36 pairwise shared deviations between judges are positive (0.75--2.30), so the shared component is not concentrated in a few judge pairs; by the one-factor model, the shared component of each of the 4 representative judges accounts for 36\%--48\% of its total error. After first removing each annotator pool's mean, $\hat{\sigma}^2_{\eta}$ on gold changes from 1.445 to 1.388, so pool effects are not the source of the shared deviation.

\textbf{Reversals within units.} Pairs on the same unit give direct evidence that rubric writing moves judges away from humans together. Defining a reversal as ``at least 7 judges on the other side of the human majority'', compounding raises the share of reversed units from 2.8\% to 5.4\% (difference +2.6 [+0.8, +4.5] percentage points), and of the 33 units reversed after rewriting, 26 had judges on the same side as humans under the gold criterion. On gold, the mean pairwise covariance of judge pass probabilities is $\kappa=7.93\ [6.67,9.19]\times 10^{-2}$, of which the shared deviation accounts for only 18\%; the rest comes from the variance of the human pass probability itself (Proposition 2).

\subsection{\texorpdfstring{Agreement Cost: Robustness and the Human-Side Decomposition (Section~\ref{sec-r-decomp})}{Agreement Cost: Robustness and the Human-Side Decomposition (Section 5.5)}}\label{app-d5}

\begin{figure}[htbp]
\centering
\includegraphics[width=\columnwidth]{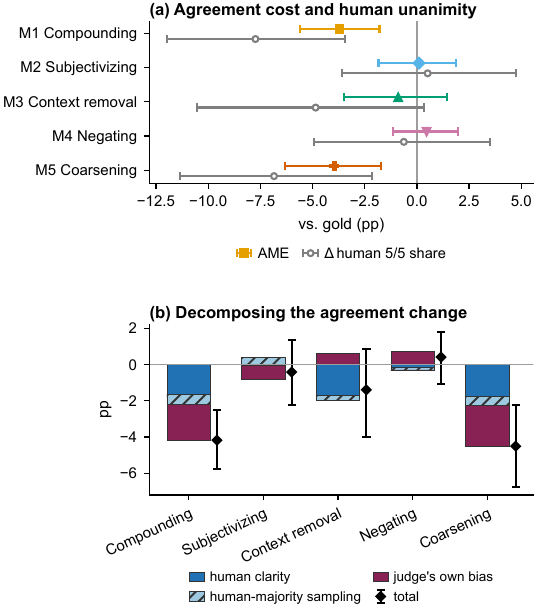}
\caption{(a) Colored markers: agreement cost AME (Eq.~\eqref{eq-C13}). Open gray circles: change in the share of human-unanimous (5:0) items relative to gold. Both are computed on the 3,999 items of the fixed-pool subset. (b) The raw agreement difference (diamonds; all 4,875 items of the primary group) split by Eq.~\eqref{eq-C14} into three terms: the change in human clarity $|\hat{q}(u)-0.5|$, the sampling component of the human majority in the judge term, and the judge's own bias. Error bars are 95\% task-cluster intervals.}\label{fig-D4}
\end{figure}

Compounding and coarsening lower judge agreement with the human majority, and about half of the drop (53\% and 50\% by point estimate) comes from humans disagreeing more after the rewrite (Figure~\ref{fig-D4}). On the 3,999 items of the fixed-pool subset (Figure~\ref{fig-D4}(a)), compounding and coarsening lower judge agreement with the human majority by 3.70 and 3.96 percentage points, and neither interval contains 0. The costs of subjectivizing, context removal, and negating are indistinguishable from 0. On the human side, compounding and coarsening lower the share of human-unanimous items by 7.7 and 6.8 percentage points. Splitting the raw agreement difference by Eq.~\eqref{eq-C14} (Figure~\ref{fig-D4}(b)), the judge's own bias accounts for 47\% and 50\%, and less on the eight annotator pools alone. Of the human side, the drop in human clarity, which uses no model, is 40\% and 39\%; the rest is the sampling component, which depends on the empirical Bayes prior.

Robustness of the agreement cost: with pool fixed effects, every operator's cost moves by less than 0.1 percentage points; with the operator's applicable parent criteria as reference, compounding is $-4.30\ [-6.28,-2.40]$ and coarsening $-4.43\ [-6.67,-2.22]$, and the selection effect of the parent criteria themselves is indistinguishable from 0; removing the 38 items split 3:2 on which two annotators with near-duplicate labels are both in the majority gives $-3.58$ and $-3.65$. The operator $\times$ judge interaction block test has p = 0.002, so different judges pay different costs.

The decomposition of Figure~\ref{fig-D4}(b) (the sampling component of the human majority relies on the per-version EB prior): of compounding's raw agreement difference of $-4.18\ [-5.79,-2.50]$, the drop in human clarity contributes $-1.67$, the sampling component of the human majority $-0.56$, and the judges' own bias $-1.96\ [-3.40,-0.44]$; of coarsening's $-4.51$, the three terms are $-1.74,-0.52$, and $-2.24\ [-4.20,-0.26]$. These shares decompose the raw agreement difference over all 4,875 primary-group items and differ from the AME specification on the fixed-pool subset. By point estimate, the human side (the drop in clarity plus the sampling component) accounts for 53\% of compounding's raw difference and 50\% of coarsening's. Recomputing the shares in each task-cluster resample, with the EB prior held at its full-sample fit as in Figure~\ref{fig-D4}(b), gives 53.2\% [31.2, 84.5] for compounding and 50.3\% [27.1, 90.8] for coarsening, with one-sided 95\% lower bounds of 35.0\% and 30.7\%; refitting the prior in every resample widens the intervals to [22.1, 91.3] and [15.8, 90.0]. The part that uses human votes only and not the EB prior, the drop in clarity, accounts for 39.9\% [17.0, 68.3] and 38.7\% [14.9, 69.2]; the step from about 40\% to about half comes from the sampling component, which depends on the prior. On the fixed-pool subset alone the judges' own bias is $-0.80$ [$-2.45$, +0.87] for compounding and $-1.06$ [$-3.04$, +0.93] for coarsening, so the human side's share is larger there: recomputed on the data of the eight annotator pools alone, the judge's own bias accounts for 21\% and 27\%, with intervals that contain 0. The total cost of context removal is indistinguishable from zero because human clarity drops significantly while the judges' own term is positive, and the two cancel.

\begin{figure}[htbp]
\centering
\includegraphics[width=\columnwidth]{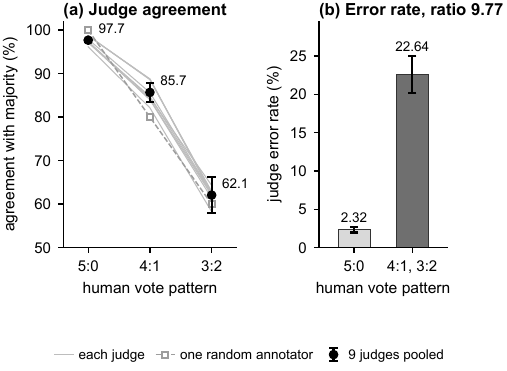}
\caption{Judge performance by human vote pattern on the fixed-pool subset (3,999 items $\times 9$ judges). (a) Agreement with the human majority: black, 9 judges pooled (points with 95\% task-cluster intervals); thin gray lines, individual judges; dashed gray, a single randomly drawn annotator. (b) Judge error rate on human-unanimous (5:0) and split (4:1, 3:2) items; the title gives their ratio.}\label{fig-D5}
\end{figure}

Judge errors concentrate on items where humans themselves disagree (Figure~\ref{fig-D5}): the 9 judges' agreement is 97.7\% on unanimous items (5:0), 85.7\% on 4:1, and 62.1\% on 3:2 (the baseline of a single randomly drawn annotator is 60\%). The error rate on split items is 9.77 [8.07, 11.97] times that on unanimous items (22.64\% against 2.32\%). Unanimous items make up 74.9\% of the fixed-pool subset, however, and 23.5\% [20.3, 27.1] of judge errors fall on them.

\subsection{\texorpdfstring{Joint Disagreement on Human-Unanimous Items (Section~\ref{sec-r-coerror})}{Joint Disagreement on Human-Unanimous Items (Section 5.6)}}\label{app-d6}

\textbf{Shared deviation on unanimous items.} On unanimous items $\psi(u)=0$, and $\hat{\sigma}^2_{\eta}$ is the error covariance relative to the majority ($\times 10^{-2}$, here and below). $\hat{\sigma}^2_{\eta}$ is significantly above 0 on all six versions (gold 0.71 [0.44, 1.02], compounding 2.13 [1.23, 3.08]), but conditionally independent panels are also positive on these items: 0.37--0.61 under the random-annotator reference (EB) and 0.25--0.83 under the null model. The excess over the null model is significant for gold (+0.35 [+0.15, +0.59]), compounding (+1.30 [+0.65, +2.04]), subjectivizing (+0.32 [+0.005, +0.76]), coarsening (+0.56 [+0.13, +1.11]), and both pooled sets (+0.48 [+0.32, +0.67]; without compounding +0.34 [+0.19, +0.52]); the intervals for context removal and negating contain 0. Under the random-annotator reference only compounding and the two pooled sets are significant.

\begin{figure}[htbp]
\centering
\includegraphics[width=\columnwidth]{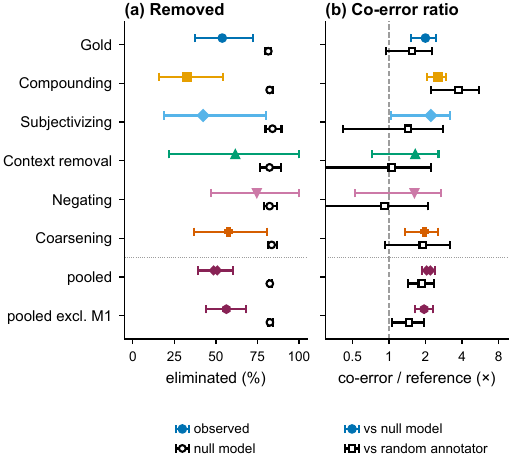}
\caption{Nine judges on human-unanimous (5:0) items, by version. (a) Fraction of disagreement removed by the majority: observed (filled colored) and null model (open black). (b) Pairwise co-error frequency as a multiple of the null model (filled colored) and of a reference in which each judge answers as a randomly drawn annotator (open black), on a log axis. The bottom two rows are two ways of pooling.}\label{fig-D6}
\end{figure}

\textbf{Co-error frequency.} The co-error frequency is read against the same references (Figure~\ref{fig-D6}(b)). Pooling all versions, the frequency with which two judges both oppose the unanimous vote is 0.96 [0.72, 1.21], which is 1.86 [1.43, 2.36] times the random-annotator reference, 1.86 [1.46, 2.28] times the shifted reference, and 2.12 [1.87, 2.41] times the null model, about 2 times in each case. Pooling without compounding gives 1.95 [1.64, 2.30] under the null model, so the pooled ratio does not depend on compounding. Per-version ratios depend on the reference, because the denominator of the random-annotator reference varies with the square of the single-judge error rate, and that reference underestimates the single-judge error rate on compounding unanimous items (observed 4.87\% vs. 3.24\%) and overestimates it on most other versions. The compounding ratio is 3.74, 3.26, and 2.52 under the three references, the highest point estimate in each, but under the null model the intervals of its differences from every other version contain 0. For context removal and negating the intervals contain 1 under all three references. If the unanimous vote is taken as truth, the pooled raw ratio is 12.4, but a simulated panel without shared deviation also reaches about 6.4 in this setting, so the raw ratio mainly reflects the reference itself.

\textbf{Fraction removed by the majority.} The fraction removed by the majority vote provides another line of evidence (Figure~\ref{fig-D6}(a)). On unanimous items, under the null model the 9-judge majority should remove 82.5\% [81.9, 84.0] of single judges' disagreement with the unanimous human vote, but it removes only 49.7\% [39.2, 60.3], a difference of $-32.8\ [-43.5,-22.8]$ percentage points within the same resamples. The random-annotator reference, which is already nearly calibrated on the pooled set (single-judge disagreement rate observed 2.56\%, predicted 2.79\%), expects 81.6\% and leads to the same conclusion. By version, gold $(-27.7\ [-44.1,-9.5])$, compounding $(-49.6\ [-66.0,-29.7])$, subjectivizing $(-41.8\ [-66.0,-4.6])$, and coarsening $(-25.8\ [-47.3,-3.4])$ have intervals below 0. Gold, compounding, and the pooled gap pass Holm correction (seven tests). The M3 and M4 intervals include 0. Without compounding, the gap is $-26.2\ [-38.8,-14.6]$.

On all items a single judge is more accurate than the random-annotator reference (disagreement rate 7.31\% vs. 8.69\%), so that reference's expectation cannot be compared directly with the observed value. Under the calibrated null model, the expected fraction removed by the 9-judge majority is 39.5\%, against an observed 21.0\% [16.4, 25.7], a difference of $-18.6\ [-24.4,-12.9]$. Measured against the removable part, the pooled observed removal is 43.4\% [32.9, 55.2], whereas the null model would remove 81.8\%.

\begin{figure}[htbp]
\centering
\includegraphics{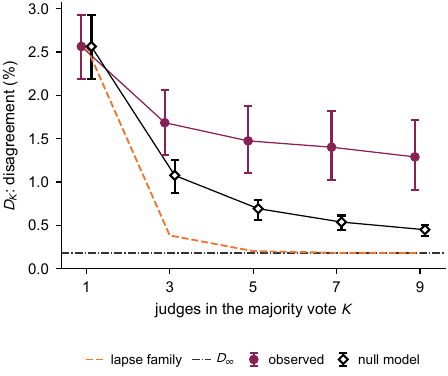}
\caption{Fraction $D_K$ of human-unanimous items (all versions pooled) on which the majority of $K$ judges disagrees with the human majority. Filled dark red: observed; open black: null model with logit shape; points with 95\% task-cluster intervals. The orange dashed line is the point estimate of the independent-lapse family. The dash-dotted line is the disagreement that no conditionally independent panel can remove.}\label{fig-D7}
\end{figure}

\textbf{K-curve.} Figure~\ref{fig-D7} shows how the gap changes with the number of judges. Observed $D_K$ uses all $K$-subsets when there are at most 36 and a fixed random sample of 36 without replacement otherwise (seed $20261010+K$). Pooled over unanimous items, the observed values at $K=1$, 3, 5, 7, 9 are 2.56\%, 1.68\%, 1.47\%, 1.40\%, and 1.29\%, and the null-model values are 2.56\%, 1.08\%, 0.69\%, 0.54\%, and 0.45\%. Going from 5 to 9 judges, the remaining observed disagreement falls a further 12.6\% [4.6, 21.6], whereas the null model would have it fall 35.1\% [33.4, 37.1], a difference of $-22.5\ [-30.9,-13.1]$. From five to nine judges, the excess disagreement relative to the logit prediction changes by +0.06 [$-0.06$, +0.18] percentage points. This interval includes zero. This comparison depends on the logit shape: at the same $\mathrm{D}_1$, the independent-lapse family has a further reduction of only 11\%, but its $\mathrm{D}_9$ is only 0.18\% (observed 1.29\%); the coin-band family's further reduction is 0. In the vote-stratified diagnostic (pooled, $m=5$), the observed single-judge disagreement rate is above the all-item-calibrated null model on the 5:0 stratum (+0.62 [+0.26, +0.93] percentage points) and below it on the 4:1 stratum $(-2.6\ [-4.1,-0.9])$. The data fall between the logit family and the independent-lapse family; the null model calibrated on unanimous items predicts 20.0\% on the 4:1 stratum, against an observed 14.9\%. The level of the gap therefore depends on the family, and we report the logit family together with the lapse-logit family, which fits all three strata (below).

\textbf{Shape-free bounds.} Without a shape assumption (Appendix~\ref{app-c7}), with the single-judge disagreement rates of the three vote strata held at their observed values and all versions pooled, the expected fraction removed by the 9-judge majority on unanimous items lies between 64.9\% and 84.0\%, above the observed 49.7\% (upper end of its interval 60.3\%), and the co-error ratio lies in [1.96, 3.14]. Allowing each judge its own monotone same-side curve gives the same lower bounds. The bounds are sensitive to the 4:1 stratum, whose observed rate (14.89\%) lies near the lower end of the feasible range (14.58\% to 19.22\%). Resampling the task clusters 200 times and re-solving, with the 4:1 stratum of infeasible resamples projected to the feasible end, the one-sided 95\% lower confidence bounds of the two lower bounds are 26.0\% and 0.96. The shape-free bounds thus agree with the parametric families at the point estimates but do not by themselves exclude independence once sampling error is included.

\textbf{Lapse-logit family.} Section~\ref{sec-r-coerror} quotes the co-error ratio of this family. With the family of Eq.~\eqref{eq-C18} fitted per judge, all three stratum predictions fall within the observed 95\% intervals; the expected fraction removed is 89.2\% [86.8, 91.4], the co-error ratio 3.42 [2.40, 4.49], and the observed-minus-null difference $-39.4\ [-51.6,-27.3]$ percentage points. The three-parameter family that adds an intercept gives 87.9\% [84.8, 90.5] and 3.60 [2.55, 4.69]; the affine logit that adds only an intercept predicts 19.5\% on the 4:1 stratum, fails the diagnostic, and gives 79.0\% and 2.36. The fraction removed for the two-parameter family uses the model's own $D_1$ as denominator, and the 5:0 stratum is not forced to equal the observed value; its 5:0 residual is $[-0.25,-0.01]$ percentage points.

\textbf{Simulations.} On panels with the same items, vote counts, and judge-missingness structure as the data, we simulate 100 times each under the same pipeline: when data are generated from the random-annotator reference, the mean ratio under that reference is 1.02; when generated from the null model, the mean ratio under the null model is 1.025, an upward bias of about 2.5\% that is negligible relative to the observed 2.12. For the core test statistic (unanimous items pooled, observed minus null-model fraction removed), detection means that the upper end of the task-cluster bootstrap interval is below 0: with data generated from either conditionally independent reference, the detection rate is 5\%; with data containing correlated errors, generated by adding a common normal shift on the logit scale to all judges on an item, the detection rates are 19\% and 98\% for shift standard deviations of 0.5 and 1.0.

\subsection{\texorpdfstring{A Second Annotator Group and the Enlarged Human Reference (Section~\ref{sec-r-coerror})}{A Second Annotator Group and the Enlarged Human Reference (Section 5.6)}}\label{app-d7}

With five primary votes per item, a within-pool correlation of 0.18 could produce the gap in Section~\ref{sec-r-coerror} under the fitted logit model. The retest group provides a second reference for 431 shared items. The add-vote follow-up lets us estimate within-pool correlation under alternative weighting schemes.

\input{addvote_weight_sensitivity.tex}

\textbf{Scoring against the retest group.} On the 431 items shared by the primary group and the retest group, we select 5:0 items with one group and score errors against the other group's majority, estimating the null model's human pass probability from both groups' votes. Selecting with the primary group and scoring with the retest group gives a co-error ratio of 1.63 [1.27, 2.04] and a fraction removed 20 [2, 40] percentage points below the null model. Selecting with the retest group gives 2.91 [1.75, 4.02] (on these 280 items the primary group's majority is never opposite, so the two scorings coincide). The primary group's 5:0 items flip 7/341 when scored by the retest group, and 0/280 in the reverse direction. When pool-level vote correlation $\rho$ for the primary group is added to the logit null model, the critical value at which the co-error ratio falls to 1 is $\rho=0.18$ [0.14, 0.22], and the critical value at which the expected fraction removed falls to the observed 49.7\% is 0.18 [0.13, 0.23]. Under the lapse-logit family the co-error ratio reaches 1 at $\rho=0.17$ [0.14, 0.21], but its expected fraction removed is still 52.7\% at $\rho=0.25$, above the observed 49.7\% by point estimate (observed minus expected $-3.0$ [$-16.0$, +9.2] percentage points), so on the grid 0--0.25 within-pool correlation alone does not close that gap under this family. In simulations under the actual design, the detection rate is 0.6\% at $\rho=0$, and at $\rho=0.18$ this one pool alone can produce a gap of about 2 times and about 30 percentage points. The votes of the two groups do not pin down $\rho$ (Appendix~\ref{app-c8} gives what they identify and how the design changes the bias from ignoring it); the enlarged reference below permits an estimate that depends on the weighting.

\textbf{Enlarged human reference.} Before dispatch we froze a stratified sample of 1,182 items from a 3,883-item eligible frame (796 unanimous in the primary group, 260 at 4:1, and 126 at 3:2; each item had nine judge verdicts, five valid primary votes, and at least five eligible new pools under the strict exposure restrictions). The original analysis used the layer-constant weight $N_s/n_s$, where $N_s$ is the number of eligible items in a stratum and $n_s$ is the realized sample count. The family cap and constrained second-stage assignment make it an approximation to the implemented design. Actual item-level inclusion probabilities can vary within a stratum. The selection logic gives at least 561 items in the frame zero probability of inclusion, so the follow-up cannot identify estimates for the full 3,883-item frame. This lower bound comprises 327 primary-group 5:0 items with no judge disagreements against the primary majority, 15 with one, 2 with two or three, 135 primary-group 4:1 items, and 82 primary-group 3:2 items. The first stage takes one item from every family containing an eligible 5:0 item with at least two judge disagreements. It gives priority to items with four or more disagreements. Among the remaining 5:0 families with one judge disagreement, the 150-item quota covers all 146 distinct families. The family cap excludes lower-priority items from these represented families, and stage two retains the first-stage family set. We assigned each sampled item to up to four of the 21 new five-annotator pools. There were 105 annotators, and each pool judged about 225 sampled items and 25 hidden check items. Of the 1,182 items, 1,179 received 20 additional votes, two received 15, and one received 10. The 23,620 research votes include seven `cannot assess' responses, leaving 23,613 binary votes. The 21 pools mirror the 105 annotators who had worked on this study before. These include the sixteen five-annotator pools of the primary, paraphrase-control, and ranking-anchor groups, and the 25 retest annotators in five sets of five. Each seat was filled by one of the five annotators it mirrors or by an annotator new to the study, under the instructions in force from the retest group onward (Appendix~\ref{app-b6}). Items were assigned so that no returning annotator met a criterion--response unit they had judged before and no new pool shares a member with the primary pool that judged the item. The 26,245 returned records include 2,625 quality-control records. Every pool answered at least 85.6\% of its check items correctly (91.2\% overall) against a required 80\%, and no pool was dropped.

\textbf{Decision rule and outcome.} The five conditions for retaining the claim were specified before receipt of the additional votes. The formal analysis omitted the planned response-curve diagnostic on 4:1 items using the enlarged posterior. The five-vote comparison in Appendix~\ref{app-d6} uses the original posterior. The planned comparison of returning and new annotators could not be run because the returned data lacked the membership lookup.

The follow-up posterior for the human pass probability uses up to 25 binary votes including the primary votes. The null accounts for within-pool correlation, and the primary majority supplies the reference label. The rule requires (1) a co-error ratio above 1.265, (2) its 95\% task-cluster interval entirely above 1, and (3) the removal-gap interval entirely below 0. It also requires the two negative-control conditions described below. The ratio threshold of 1.265 and a separate removal-gap benchmark of $-10.4$ percentage points are the one-sided 95\% quantiles of the least favorable of five simulated worlds with independent judge errors and within-pool correlations up to 0.20. Those calibration simulations use the two-stage stratum quotas and family cap, with a simplified sampling scheme that omits constrained pool assignment. With the original approximate weights, the co-error ratio is $R_{jA}=2.12\,[1.71, 2.54]$ and the removal gap is $\Delta_{jA}=-30.4\,[-42.4, -18.4]\,\mathrm{pp}$. All three judge conditions hold. The removal-gap point estimate also crosses its benchmark. The cross-pool calibration interval lies below one. The rule gives a directional classification even though the relative contrast is positive. The removal benchmark is separate from the five conditions for retaining the claim. Equal weights give $R_{jA}=1.17\,[0.41, 1.74]$ and $\Delta_{jA}=-7.3\,[-28.7, +47.3]\,\mathrm{pp}$, with intervals that contain their null values.

Table~\ref{tab-addvote-weight-sensitivity} also shows a sensitivity analysis with inverse item-level inclusion probabilities estimated from 999 successful replays of 1,000 attempts. We replayed both selection stages, check-item selection, and constrained pool assignment. In one attempt, a pool had 24 eligible check items, below the required 25. The probability estimates condition on successful dispatch. Under these weights the same four conditions hold as under the original weights. The equal-weight estimates fail all three judge conditions. Withdrawal follows mechanically because the ratio interval includes one and the primary correlation estimate exceeds 0.15. The mechanism behind the primary gap remains unresolved. Table~\ref{tab-addvote-weight-sensitivity} shows all five checks and the separate count of crossed benchmarks.

The original implementation compared the removal gap on a proportion scale with a benchmark in percentage points. For this revision, we replay the decision on the saved point estimates and interval endpoints after converting the gap point estimate to percentage points for that comparison. Table~\ref{tab-addvote-weight-sensitivity} uses this corrected readout. The benchmark counts change from one to two under the original and simulation weights and stay at zero under equal weights. All five checks, the three classifications and the fitted estimates stay unchanged. Reapplying the rule under alternative weights is a sensitivity check. The calibration simulations do not establish error-rate control for the implemented design. The 2,000 task-cluster bootstrap draws hold the item weights fixed. These intervals omit uncertainty in the simulated probabilities and variation from the joint sampling and assignment process.

\textbf{The negative control.} We treat annotators from distinct new pools as judges. For both the human and judge co-error ratios, we form the posterior using five primary votes and use their majority as the reference. The rule requires (a) the interval for the cross-pool human ratio $R_{hx}$ to contain 1, and (b) the interval for $L$, the log of the judge ratio divided by $R_{hx}$, to be entirely above 0. Condition (a) fails whenever the interval lies entirely on either side of one. The written protocol illustrated a failure above one. With the original approximate weights, $R_{hx}$ is 0.77 [0.60, 0.93], so its interval fails below one. Condition (b) holds: the judges' ratio is 1.86 [1.35, 2.20] and $L$ is 0.88 [0.62, 1.10]. The ratio of ratios, 2.41 [1.85, 3.00], compares the two groups with their respective null predictions. Under equal weights the judge and cross-pool human ratios are 0.59 and 0.23, so a positive $L$ can occur with both ratios below 1. The same-pool human ratio, which is reported separately, is 0.93 [0.70, 1.14]. The cross-pool ratio averaged 0.93--1.01 in the five independent-judge simulations, and the central 95\% range was about 0.65--1.26. The observed ratio falls in this range. Groups used the same interface, with more explicit instructions in later rounds. The design cannot detect dependence shared by the whole annotator population (Appendix~\ref{app-d8}).

\textbf{Inputs to the correlation estimates.} The fixed-pool subset contains 3,999 items. The correlation analysis uses 3,967 items with five binary primary votes and nine binary judge verdicts as its first-phase calibration set. Of these, 3,883 are dispatch-eligible, 1,182 were followed up, and 796 of the followed-up items have unanimous primary votes. For the primary correlation, the moment estimate is $\hat{\rho}_A=(\bar W_A-\overline{P_AP_N}_w)/(\bar P_A-\overline{P_AP_N}_w)$. Here $P_A$ and $P_N$ are primary and new-pool pass shares, and $W_A$ is the share of ordered primary vote pairs that both say met. The first-phase set supplies the unweighted means $\bar W_A$ and $\bar P_A$. The follow-up supplies the weighted cross moment $\overline{P_AP_N}_w$. Interpreting that cross moment as the same target's second moment of $q$ requires common support, a common item-level pass probability, and conditional independence across pools. The phase-two design cannot cover the first-phase set, and the groups can differ in their pass probabilities. Changing weights changes the cross estimate and leaves the first-phase means unchanged, including in the equal-weight calculation. The new-pool estimate $\hat{\rho}_N$ uses follow-up items only. The model clips both unconstrained estimates to $[0,0.6]$. Resampling changes the follow-up moments and holds the first-phase means and the version-specific prior fits at each grid value of $\rho_A$ fixed.

\textbf{Within-pool sensitivity.} The original approximate weights give an unconstrained primary moment estimate of $-0.377$ [$-1.425$, 0.069], for which the fitted model uses 0. Under equal weights in the follow-up cross moment, the result is $0.42$ [0.27, 0.53]. These values are sensitive to the choice of weights and the common-target assumption. With the new pools' correlation fixed at its original-weight estimate, the original-weight co-error ratio reaches 1 at a primary correlation of 0.336 (0.331 for a zero removal gap). With both correlations set to 0.20, the ratio is 1.79 and the gap is $-23.8$ points under the same weights. These model-specific thresholds describe a sensitivity analysis.

\textbf{Descriptive follow-up results.} The numbers in this paragraph use the original approximate weights. The new pools were unanimous on 79.8\% of their pool--item cells, compared with 75.7\% in the primary group on the same items (difference +4.2 [1.9, 6.4] points). The most frequent new-vote label agrees with the primary label on 99.5\% [99.0, 99.8] of the 796 initially unanimous items. Over all 1,182 follow-up items it differs from the primary label on 4.5\% [3.4, 5.6]. This descriptive calculation treats \emph{cannot assess} as a category and resolves ties by first occurrence in the saved records. Restricting to binary new votes and resolving ties in favor of the primary label gives 99.7\% [99.5, 99.9] agreement on initially unanimous items (three ties). Stratified by the vote pattern of each new pool, the judges' disagreement rate on split items is 9.38 [7.96, 11.19] times that on unanimous items, similar to 9.77 in Appendix~\ref{app-d5}. Of the pairwise co-errors, 79.5\% are in the stricter direction, compared with 62.1\% under the null. A sensitivity fit using only new votes and their majority, with the tie rule above, gives a ratio of 1.39 [1.03, 1.79] and a removal gap of $-12.9$ [$-28.1$, 3.4] points. It omits the primary vote pattern used for selection and gives ratios near 0.8 in simulated worlds with conditionally independent judges. Under a separate stratum calculation, the ratio on unanimous items is 2.14 [1.54, 2.92] with all pools, 2.14 [1.52, 2.99] with the sixteen pools only, 2.43 [1.76, 3.21] with the five retest-seated pools only, and 2.05 [1.49, 2.82] without the two pools completed by the last returns.

\subsection{\texorpdfstring{Uncertainty of the Human Reference (Section~\ref{sec-r-human})}{Uncertainty of the Human Reference (Section 5.7)}}\label{app-d8}

\textbf{Disagreement when the same annotator re-judges.} The same annotator re-judged the same gold item at different times in 1,175 pairs; the flip rate is 8.3\% [6.5, 10.3] per pair and 8.6\% [6.7, 10.6] with items weighted equally. Contemporaneous reruns of the 9 judges disagree on 3.3\% [2.4, 4.4] of their verdict pairs, so humans flip about 2.6 times as often (2.58 [2.01, 3.46]; 3.10 [2.32, 4.48] for the 4 representative judges). These ratios use the same 239 gold items on both sides: the judges' five repeated verdicts on the retest group's items, collected within the same week, with numerator and denominator both weighting items equally; weighting the human side by retest pair instead gives 2.50 [1.93, 3.34]. Table~\ref{tab-3} reports the judge side on all items with repeated verdicts, a non-random subset that includes rewritten versions, so its human and judge same-rater entries divide to about 2.38. The cross-period ratios are 2.14 and 3.05 against judge reruns 2--6 weeks apart on the same items. The ratio of same-judge rerun disagreement to disagreement between two different judges is 50\% [47, 53], similar to 56\% on the human side. Between the two rounds the share of ``met'' changes by only +1.7 [$-0.1$, +3.6] percentage points, so flips are not an overall drift. Individual leniency differs by 16 percentage points among the 40 annotators of the fixed-pool subset and is a stable personal trait (leniency correlates 0.77 between gold and rewritten criteria), but it accounts for only 1.8\% [1.5, 2.5] of disagreement between two people: the instability of the human reference comes mainly from each person's uncertainty on each item.

\textbf{Reliability of the five-annotator majority.} The primary group's 5-annotator reliability coefficient $\Phi_5$ (the $k$-rater reliability of \citealp{wong2022krr}) is 0.85 [0.82, 0.87] on gold. Tested directly against the retest group on 431 shared items, the two groups' majorities disagree on 5.6\% [3.3, 8.0], against a Beta-binomial prediction of 5.2\% [3.8, 6.6]. Swapping in another group of annotators flips only 2.1\% of the primary group's 5:0 items, 15\% of its 4:1 items, and 26\% [14, 40] of its 3:2 items. The unreliability of the majority concentrates on items that were marginal to begin with.

\textbf{Shared deviation depends on the reference group.} The 232 items of Table~\ref{tab-3} (140 tasks) were selected by the consensus strength of the primary group's gold votes; conditional on this selection, the primary group's noise correction is no longer unbiased. After removing the selection bias (+0.11 [$-0.06$, +0.26]), the primary group gives 1.29 [0.45, 2.26] $(\times 10^{-2})$. The retest group and the paraphrase-control group are both unrelated to the selection, and their cross estimate is 2.30 [1.15, 3.72], +1.02 [+0.09, +2.03] above the corrected primary group. Taken singly, the retest group (2.83 [1.44, 4.43]) and the paraphrase-control group (2.69 [1.25, 4.58]) exceed the corrected primary group by +1.54 [+0.47, +2.75] and +1.41 [+0.11, +3.08]. Splitting into pairwise judge covariance, judge--human covariance, and the variance of the human pass probability, the retest group's difference comes from its lower covariance with the judge-panel mean (+1.17 [+0.40, +2.02]), and the paraphrase-control group's mainly from a larger spread of pass probabilities across items.

The groups differ in more than their members: the retest group judges gold and rewritten versions in succession on items selected by consensus strength, and the three rules against outside sources, LLMs, and conferring were written into the task description from the retest group onward (Appendix~\ref{app-b6}). The design does not separate these sources, and the data cannot decide which group is closer to the annotator population, so the shared deviation must be reported together with its reference group.

Uncertainty in the reference limits the precision of the rewrite comparisons. On compounding, human noise is about 59\% of the variance of the human change, and the Fieller set of the following coefficient is as wide as [1.16, 2.89] (Section~\ref{sec-r-sensitivity}). Under paraphrase, the human side's resolution of about $\pm 3$ percentage points cannot tell whether the judges' flips of about 1.2 percentage points are their own (Section~\ref{sec-r-inertia}). By point estimate, about half of the raw agreement difference (53\% and 50\%; intervals in Appendix~\ref{app-d5}) comes from humans disagreeing more after the rewrite (Section~\ref{sec-r-decomp}). Rubric writing changes the clarity of the reference as well as the judges' verdicts, and the two must be measured together on the same items.

\subsection{\texorpdfstring{Robustness to the Judging Prompt, the Rewrite Generator, and the Panel (Section~\ref{sec-r-robust})}{Robustness to the Judging Prompt, the Rewrite Generator, and the Panel (Section 5.8)}}\label{app-d9}

\textbf{Judging prompts.} The main judging prompt (P0) judges one criterion at a time, reasons first, and applies the criterion literally. We wrote two prompts that each change one thing: P1 removes the reasoning chain and outputs the verdict directly; P2 keeps the reasoning but replaces ``apply literally'' with ``apply according to what the criterion intends to check'', with wording that mentions no specific rewrite type. Under each of the three prompts, the 4 representative judges judged 9,246 items twice within the same time window (Appendix~\ref{app-b7}); the second run measures each prompt's own run-to-run variability, which is removed on both sides of the rewrite. On gold items the disagreement between the two runs is 2.10\%, 2.16\%, and 1.80\%, similar across the three prompts. A contemporaneous prompt switch changes only 0.64 [0.46, 0.82] and 0.72 [0.51, 0.93] percentage points more verdicts than the disagreement between P0's own two runs.

\begin{figure}[htbp]
\centering
\includegraphics[width=\columnwidth]{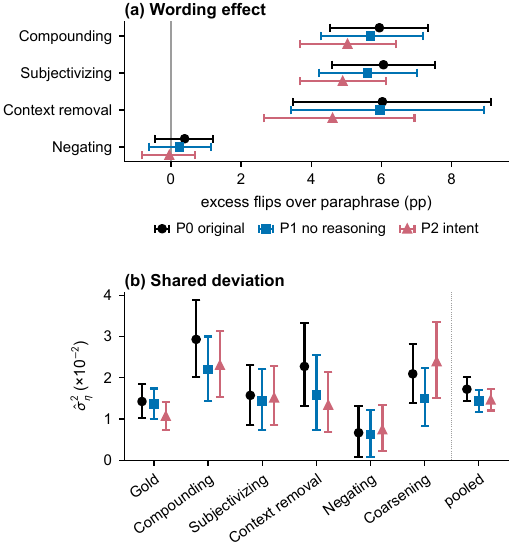}
\caption{Writing effects and shared deviation under three judging prompts (P0--P2, Section~\ref{sec-r-robust}) (4 representative judges, 9,246 items). (a) Excess flips over paraphrase, with each prompt's own run-to-run variability removed on both sides (Appendix~\ref{app-c1}), each version on its own units. (b) $\hat{\sigma}^2_{\eta}$ for each version and for all versions pooled, with the primary group as reference. Error bars are 95\% task-cluster intervals.}\label{fig-D8}
\end{figure}

Figure~\ref{fig-D8} compares excess flips over paraphrase across prompts. Under P0, the estimates are compounding +5.94, subjectivizing +6.06, context removal +6.03, and negating +0.39 percentage points; under P1, +5.69, +5.61, +5.96, +0.25; under P2, +5.03, +4.90, +4.61, $-0.05$. The first three are significantly positive under all three prompts (Holm correction within the 12 estimates), and negating is indistinguishable from 0 under all of them. None of the 8 pre-specified contrasts (P1 and P2 vs. P0 $\times$ four operators) is significant after Holm correction. The excess that removes only gold-side run-to-run variability gives negating $-1.52\ [-2.87,-0.29]$ under P2, of which +0.99 [+0.26, +1.79] comes from the negated version varying less between runs than the paraphrased version, which this specification records as ``fewer flips''. The P0 numbers here are not directly comparable with those of Section~\ref{sec-r-inertia} (+4.42, +7.29, +3.03, $-0.27$), which use 9 judges, the same set of units, and the repeated subset of the complete judgment set. P2's agreement with the human majority on gold is 0.46 [0.07, 0.87] percentage points above P0's.

The shared deviation is not a prompt artifact either. Under the three prompts, $\hat{\sigma}^2_{\eta}$ pooled over all versions is 1.72 [1.43, 2.01], 1.44 [1.17, 1.71], and 1.46 [1.21, 1.72] $(\times 10^{-2})$, all significantly above 0; when an item's verdicts are incomplete, the $J$ of Eq.~\eqref{eq-C10} is the number of judges that actually judged it. The disattenuated correlation of item-level shared departures between prompts is 0.97 (P0--P1), 0.94 (P0--P2), and 0.92 (P1--P2). With 4 judges $\times 3$ prompts treated as a 12-member panel, the pairwise deviation covariances average 2.76 [2.45, 3.08] for the same judge under different prompts, 1.54 [1.29, 1.79] for different judges under the same prompt, and 1.46 [1.21, 1.69] when both differ. Changing the judging prompt therefore dilutes the shared deviation even less than adding judges does.

\textbf{Co-error relative to the fitted null under the three prompts.} On the 3,689 human-unanimous items of the primary group (239 tasks) that have both runs under all three prompts from all 4 representative judges, the co-error ratio under the logit null model is 2.22 [1.88, 2.58] under P0 and 2.22 [1.89, 2.58] under P2, and 3.45 and 3.58 under the lapse-logit family. Of the primary group's unanimous items, 96\% are unanimously ``met''. The share of ``stricter'' co-errors is 89.4\% [79.9, 97.4] under P0, 86.0\% [75.0, 94.8] under P1, and 78.5\% [65.1, 89.5] under P2 (difference $-10.9\ [-20.9,-3.1]$ percentage points), against 65.1\%, 63.9\%, and 63.6\% expected under the null model; for the nine judges of the main run the P0 share is 87.4\% [79.3, 94.3]. In the second run, the P2 $-$ P0 differences are $-14.0\ [-24.1,-5.5]$ percentage points in this share and $-0.35\ [-0.64,-0.04]$ in the logit ratio. In the first run the difference in the logit ratio is 0.00 [$-0.31$, +0.32]; in the second, P2 removes 0.24 [0.03, 0.45] of P0's excess over 1 under the logit null model, and under the lapse-logit family the difference is $-0.66$ [$-1.45$, +0.08]. The prompt change reduces the share of stricter co-errors. Excess co-error relative to the fitted models persists. As a reference for rerun noise, judging again with P0 alone changes the logit ratio by +0.20 [$-0.04$, +0.44], and with P2 alone by $-0.14$ [$-0.43$, +0.16]. In both runs the P2 ratio stays above 1 (2.22 [1.89, 2.58] and 2.08 [1.70, 2.45]). The items on which at least two judges err together overlap only partly across prompts: 65\% of P0's such items remain so under P2, against 85\% under a P0 rerun. The co-error events are few (78 items with at least two dissenting judges under P0), so these intervals are wide.

\textbf{Rewrite generator.} The main analysis uses rewrites from one generator. Rewrite contrasts can depend on how that model implements the recipe. We used another model from a different family that is not on the judge panel (qwen3.8-max; the generator of the weak-tier responses belongs to the same family, Appendix~\ref{app-b1}) to regenerate rewrites on about 300 criterion families (173 tasks), with the same generation prompt, machine checks, audit model, and regeneration cap. The 4 representative judges judged gold, original rewrites, and new rewrites twice each within the same time window, each set of rewrites took its own paraphrase as the zero point, and run-to-run variability was removed on both sides. After removing the units that failed human review, on 1,167 paired units, the excess flips for compounding, subjectivizing, context removal, and negating are +3.77, +6.63, +5.85, and +0.78 percentage points for the original rewrites and +7.89, +8.08, +7.96, and +0.59 for the new rewrites. The first three estimates are positive after Holm correction within the eight estimates, and the interval for negating includes zero under both generators. The point estimates for the four recipes have the same order in the paired sample (Kendall $\tau=1$). The new-minus-original differences are +4.12 [+0.79, +7.53], +1.44 [$-0.50$, +3.63], +2.12 [+0.20, +4.33], and $-0.20$ [$-1.58$, +1.15], none significant after Holm correction; excluding the units whose two rewrites are verbatim identical leaves the conclusions unchanged. Coarsening changes whole-rubric scores beyond run-to-run variability by 22.4 and 21.0 percentage points. The numbers here use the 4 representative judges and paired units and are not directly comparable with Section~\ref{sec-r-inertia} (9 judges, all units). The new rewrites passed machine checks and the model audit, and a human review of a 20\% sample stratified by operator (190 units) rejected 10 of them (2 compounding, 3 subjectivizing, 1 context removal, 1 negating, 3 coarsening), which we exclude. The new rewrites have no human labels, so we do not estimate shared deviation or sensitivity for them. The two generators use the same prompts and recipes (Appendix~\ref{app-b2}). Their point estimates differ in magnitude.

\textbf{Removing one model family.} The panel contains two judges each from Anthropic and OpenAI. When either pair is dropped and everything is recomputed on the remaining 7 judges in the same resamples (Table~\ref{tab-D3}), $\hat{\sigma}^2_{\eta}$ stays above 0 on all six versions and both co-error ratios stay above 1; the difference in $\hat{\sigma}^2_{\eta}$ from the full panel has an interval containing 0 on 4 of six versions without Anthropic and 4 without OpenAI. Without Anthropic the logit co-error ratio rises by 0.19 [0.10, 0.27]; without OpenAI $\hat{\sigma}^2_{\eta}$ on coarsening falls by 0.32 [0.15, 0.49]. The observed fraction removed is 49.7\%, 40.8\%, and 45.8\% for the three panels. The shared-deviation estimates and fitted-null gaps therefore persist after removing either pair of judges. The difference-in-differences of Appendix~\ref{app-b5} tests favoritism in agreement and does not address this question. Because the three columns of Table~\ref{tab-D3} share their resamples, its 9-judge lapse-logit interval differs slightly from the [2.40, 4.49] of Section~\ref{sec-r-coerror}.

\begin{table*}[htbp]
\centering
\caption{Shared deviation $\hat{\sigma}^2_{\eta}$ ($\times 10^{-2}$; single verdicts of the main grid, per version) and co-error ratio (human-unanimous items of the primary group, $\rho=0$) for the full panel and with one model family removed. Brackets are 95\% task-cluster intervals on the same resamples for all three columns.}\label{tab-D3}
\small
\begin{tabularx}{\textwidth}{@{}>{\raggedright\arraybackslash}Xrrr@{}}
\toprule
Quantity & 9 judges & \parbox[b]{6.8em}{\raggedleft Without Anthropic (7)} & Without OpenAI (7) \\
\midrule
Gold & 1.44 [1.09, 1.82] & 1.65 [1.27, 2.06] & 1.34 [0.99, 1.71] \\
M1 compounding & 2.68 [1.91, 3.46] & 2.84 [2.03, 3.68] & 2.65 [1.85, 3.46] \\
M2 subjectivizing & 1.47 [0.87, 2.19] & 1.68 [1.01, 2.48] & 1.44 [0.80, 2.21] \\
M3 context removal & 1.34 [0.69, 2.06] & 1.33 [0.61, 2.15] & 1.22 [0.61, 1.88] \\
M4 negating & 0.70 [0.26, 1.25] & 0.66 [0.19, 1.25] & 0.59 [0.17, 1.11] \\
M5 coarsening & 2.28 [1.51, 3.05] & 2.45 [1.64, 3.33] & 1.95 [1.23, 2.72] \\
Co-error ratio, logit & 2.12 [1.87, 2.41] & 2.31 [2.02, 2.63] & 2.08 [1.81, 2.39] \\
Co-error ratio, lapse-logit & 3.42 [2.53, 4.43] & 3.69 [2.67, 4.83] & 3.35 [2.44, 4.38] \\
\bottomrule
\end{tabularx}
\end{table*}

\textbf{Recipe confounds.} Each operator has one generation recipe (Appendix~\ref{app-b2}), so the effect of an operator is the effect of that recipe. The compounding recipe appends a new requirement and so adds content. The subjectivizing recipe can remove a literal anchor of the gold criterion (a number or a quoted phrase): of the 557 subjectivizing units judged by two pools of the primary group, 253 lose at least one, and the judge-minus-human difference in the change of the met rate does not differ between units that lose an anchor and units that keep one (+1.0 [$-2.6$, +4.5] percentage points, with met rates evaluated from response curves fitted to the votes and verdicts).

\begin{table*}[t]
\centering
\caption{Coverage of the public companion snapshot at commit \nolinkurl{0f01017}. The listed input and code inventory distinguishes public reproduction from analyses with restricted inputs or additional implementation.}\label{tab-release-coverage}
\small
\begin{tabularx}{\textwidth}{@{}p{0.24\textwidth}XX@{}}
\toprule
Result & Public inputs or entry points & Coverage at the pinned commit \\
\midrule
Primary construction and verdicts (Appendix~\ref{app-b}) & Criteria, edits, paired responses and verdicts in \nolinkurl{data/} and \nolinkurl{results/judge/} & Rebuild the gold/M1--M5 judgment grid and check verdict counts. The archive excludes raw model replies and private annotation records. \\
Rewrite contrasts and error decomposition (Sections~\ref{sec-r-inertia}, \ref{sec-r-decomp}) & Repeated verdicts, primary labels and analyses 93 and 100 & The public pipeline reruns its listed outputs. Some later tables need additional analysis scripts. \\
Five-vote comparison (Section~\ref{sec-r-coerror}) & Primary votes, judge verdicts and analyses 137, 138 and 141 & The archive supports the calibrated logit and the basic response-curve and bound checks. Later bound resampling and the within-pool sensitivity analyses are outside the snapshot. \\
Ranking anchor (Appendix~\ref{app-d3}) & Ranking scores, human labels and analyses 108 and 140 & The corrected scripts group numerical ties. The human-anchor estimates and intervals agree with the integer-score calculation in Appendix~\ref{app-c3}. \\
Add-vote and other extensions (Appendices~\ref{app-d7}, \ref{app-d9}, \ref{app-e}) & Manuscript summaries and selected published inputs & Additional human votes, alternative-generator verdicts and some English benchmark inputs are excluded. The add-vote weighting and decision checks use internal records. \\
\bottomrule
\end{tabularx}
\end{table*}

\section{Judge--Physician Disagreement on an English Benchmark}\label{app-e}

To check whether disagreement between judges and human experts is confined to Chinese data, we use HealthBench's per-criterion physician verdicts \citep{arora2025healthbench}, stratified by its 7 themes, and sample whole tasks to obtain 1,500 (criterion, response) pairs (3 pairs with fewer than two valid verdicts from some judge are dropped, leaving 1,497 for analysis), covering 371 tasks, 742 responses, and 30 HealthBench consensus criterion texts. Each pair has binary verdicts from 2--4 physicians, 3,094 votes in total. The 4 representative judges each judged twice at temperature 0 with an English prompt translated item by item from the Chinese prompt. The analysis uses the original criteria only.

Judge--physician disagreement is not negligible. On items where both the physician majority and the judge-panel majority are defined, they disagree on 22.4\% [16.6, 28.7]; under a continuous measure that does not drop ties, the mean absolute difference between the panel's met rate and the physicians' met rate is 28.2\% [23.8, 32.9]. Per-judge agreement with the physician majority ranges from 63.4\% to 82.1\%. The comparison is coarse: there are 30 criterion texts, 1,409 of the 1,497 pairs have only 2 physicians and 19.2\% are 1:1 ties, which majority-based measures drop, and the data language and the prompt language change together. Intervals take the outer envelope of one-way task-cluster and criterion-cluster bootstrap intervals.

\section{Extended Related Work}\label{app-f}

This appendix gives the full protocol-level comparison summarized in Section~\ref{sec-related}.

\textbf{Rubric writing and judge reliability.} \citet{huynh2026rubricmods} edit rubrics for essay scoring and instruction following: adding examples and context raises agreement between humans and judges (which they call autoraters), while more complex rubrics and conservative aggregation lower it. Their edited rubrics are given only to judges, so a criterion that became ambiguous cannot be told apart from a judge that got it wrong. RULERS \citep{hong2026rulers} executes rubrics through evidence-anchored judging and aligns the result with human scores; its robustness analysis compares quadratic weighted kappa (QWK) across three equivalent presentations, without removing run-to-run variability and without an item-level measure of verdict changes. \citet{weng2026policy} test whether judges in agent-safety evaluation keep their verdicts under equivalent rewrites of the judging policy: content-preserving rewrites flip up to 9.1\% of verdicts beyond run-to-run variability (the largest model $\times$ transform cell; 3.5\%--7.6\% pooled over transforms for the three models with significant effects). They also use run-to-run variability as a baseline. Two further tests check the opposite direction and the location of flips: switching a policy from strict to lenient flips 32\% to 71\% of verdicts, almost all in the expected direction, and 18\%--43\% of flips are classed as unreasonable because they fall on unambiguous items under certified-equivalent rewrites. In both tests the expected direction, or whether a flip is reasonable, is fixed by construction and by the benchmark's released strict and lenient labels, not by new human verdicts under the rewritten policy. Three annotators certify 500 of their rewrite pairs as semantically equivalent, and rewrites that fail are regenerated; the verdict labels, however, come from the original benchmark, so human certification there establishes that the rewrite should not matter, whereas our human verdicts under each rewritten criterion measure whether and how it does. PReMISE \citep{roy2026premise} audits rubric sources for structure, reliability, preference fit, and adversarial robustness; its preference-fit axis reports rubric-conditioned judge accuracy against pairwise human preferences from existing corpora. RIFT \citep{aich2026rift} injects known defects into clean rubrics to test whether quality signals detect them. Neither collects new human verdicts under each rewritten criterion or removes noise on both the judge and the human side, so neither separates a judge's response to a rubric change from the change that humans themselves make. \citet{bagaria2026rubric} invert criteria to test whether a single judge changes its verdict accordingly; whether it should change is fixed by construction rather than by human verdicts. Two recent studies are the closest to our compounding and to our use of a control. \citet{dixit2026grading} split bundled criteria of HealthBench Professional and regrade the same responses: on conversations that contain a split criterion, disjunctive splits cost 8.2--15.9 points and conjunctive splits gain 18.9. All verdicts come from LLM judges (``our prevalence estimates come from LLM detection judges rather than human annotation''), the split criteria are not re-judged by physicians, and the unchanged rubric is not regraded to measure run-to-run variability. \citet{han2026agreement} rank the sub-criteria of a rubric by cross-judge disagreement and have an editor model rewrite only the most contested ones, against a control that applies the same procedure to randomly drawn clauses; on SummEval inter-judge Krippendorff's $\alpha$ rises by 0.069 while agreement with human labels shows no detectable change. Human labels from released benchmarks are used only for evaluation (``We collected no new human annotations''); rerun variation on a 20\% repeat sample is reported descriptively and is not removed from the effect; and the random-clause control changes meaning, so it is not a paraphrase zero point. \citet{subasic2026lottery} paraphrase the judging prompt and find that judge verdicts vary across paraphrases more than across five identical reruns and more than the ratings of ten human annotators given the same paraphrased instructions. Their rewrites preserve meaning by design, so the study corresponds to our paraphrase control: no rewrite violates a writing property, and there are no item-level human verdicts under such a rewrite. Each of our operators targets one writing property through one fixed rewrite recipe, so what we estimate is the effect of that recipe relative to paraphrase; we contribute the joint design: new item-level human verdicts under each rewritten criterion, run-to-run variability and human sampling noise removed on both sides, paraphrase as the zero point, and an identification analysis for a five-vote reference. The statistical tools inside it (binomial noise correction, empirical Bayes, measurement-error regression, linear-programming bounds) are standard. Using paraphrase as the zero point borrows the metamorphic relation of metamorphic testing \citep{chen1998metamorphic}: an output should not change when the input undergoes a meaning-preserving transformation.

\textbf{Correlated errors in judge panels.} PoLL \citep{verga2024poll} shows that a jury of small models from different families can outperform a single large judge. The gain depends on whether the members' errors are correlated, and errors are correlated across LLMs in general \citep{kim2025correlated}. \citet{kohli2026ninejudges} finds that nine frontier models amount to about two independent votes on three natural-language-inference datasets with 100 human labels per item. Kohli's Condorcet null model groups items into difficulty bins by the entropy of the human labels, keeps each judge's error rate within each bin, and tests whether judges are conditionally independent given difficulty; panel accuracy falls 8--22 percentage points below that prediction. \citet{li2026panelworth} find on ChaosNLI \citep{nie2020chaosnli} that a panel of 32 judges is worth only about two effective votes under binary error. \citet{hossain2026agreement} estimate, against trusted labels, that ten judges are worth about 3.5 independent ones, and \citet{shu2026pivotal} shows that aggregate independence measures miss the items that actually need review once they are stratified by vote margin. \citet{afrin2026ensembles} split panel error into a common-mode part along the aggregation direction and an orthogonal disagreement part, and prove that common-mode error varying with the response cannot be identified from judge scores and their disagreement unless an external anchor or a structural assumption is introduced. They also show that a noisy quality anchor adds a rank-one term that looks exactly like error shared by all judges, and that two anchors with conditionally independent errors remove it (their Proposition 9 and Corollary 10). CARE \citep{zhao2026care} identifies shared confounding through a factor structure, and \citet{sunkavalli2026anchor} estimates the error correlation between an anchor and the judges under a one-factor model. Crowdsourcing label models \citep{dawid1979} assume that annotators are conditionally independent given a latent true label. Our main null assumes independent human votes given the item-level pass probability and evaluates a joint prediction for judge disagreement. We use the human pass probability as the external anchor for estimating the deviation shared by judges. Our five-vote share is such a noisy anchor; we remove its contamination with a binomial correction from the same votes, which requires A2 (Appendix~\ref{app-c5}) instead of a second anchor, and the two-group cross form of Proposition 2(c) in Appendix~\ref{app-c5} corresponds to their two-anchor construction. The null integrates over uncertainty in the human pass probability from five votes per item. We also report bounds that relax the response-curve shape.

\textbf{Uncertainty in the human reference.} Human label variation can reflect ambiguity, subjectivity, or multiple plausible answers \citep{plank2022hlv}. \citet{abercrombie2025consistency} find that annotators disagree with their own answers about 25\% of the time in their experiments. \citet{wong2022krr} recommend estimating reliability for the number of raters whose votes are aggregated. \citet{guerdan2025indeterminacy} show that multiple reasonable readings can leave a validation target unidentified. We measure test--retest flips, between-annotator disagreement, majority-vote reliability, and how estimates vary across reference groups.

\label{pg:end}
\end{document}

%% file: addvote_weight_sensitivity.tex
\begin{table*}[t]
\centering
\caption{Add-vote estimates and rule checks under alternative item weights. $R_{jA}$, $\Delta_{jA}$, $R_{hx}$ and $L$ use the 796 follow-up items unanimous in the primary group. $\rho_N$ is an unconstrained moment estimate on all 1,182 follow-up items. $\rho_A$ also uses fixed primary moments on 3,967 items. Equal weights apply to the follow-up component. Monte Carlo weights use inclusion probabilities estimated from 999 successful replays of 1,000 attempts, conditional on successful dispatch.}
\label{tab-addvote-weight-sensitivity}
\scriptsize
\setlength{\tabcolsep}{2.5pt}
\begin{tabular}{@{}lrrrrrr@{}}
\toprule
Weighting & $R_{jA}$ & $\Delta_{jA}$ (pp) & $\rho_A$ & $\rho_N$ & $R_{hx}$ & $L$ \\
\midrule
Original $N_s/n_s$ & $2.12\ [1.71, 2.54]$ & $-30.4\ [-42.4, -18.4]$ & $-0.38\ [-1.42, 0.07]$ & $0.08\ [0.05, 0.10]$ & $0.77\ [0.60, 0.93]$ & $0.88\ [0.62, 1.10]$ \\
Equal weights & $1.17\ [0.41, 1.74]$ & $-7.3\ [-28.7, 47.3]$ & $0.42\ [0.27, 0.53]$ & $0.08\ [0.06, 0.10]$ & $0.23\ [0.15, 0.50]$ & $0.94\ [0.62, 1.23]$ \\
Monte Carlo $1/\hat{\pi}_i$ & $2.19\ [1.78, 2.59]$ & $-34.1\ [-47.4, -20.8]$ & $-0.47\ [-2.09, 0.06]$ & $0.07\ [0.04, 0.09]$ & $0.75\ [0.59, 0.89]$ & $0.91\ [0.67, 1.12]$ \\
\bottomrule
\end{tabular}

\vspace{4pt}
\setlength{\tabcolsep}{3.5pt}
\begin{tabular}{@{}lccccccc@{}}
\toprule
Weighting & $R_{jA}>1.265$ & $R_{jA}$ CI $>1$ & $\Delta_{jA}$ CI $<0$ &
$R_{hx}$ CI has 1 & $L$ CI $>0$ & Benchmarks crossed & Classification \\
\midrule
Original $N_s/n_s$ & Yes & Yes & Yes & No & Yes & 2 & Directional \\
Equal weights & No & No & No & No & Yes & 0 & Withdraw \\
Monte Carlo $1/\hat{\pi}_i$ & Yes & Yes & Yes & No & Yes & 2 & Directional \\
\bottomrule
\end{tabular}

\vspace{2pt}
\begin{minipage}{0.98\textwidth}\scriptsize
The 95\% intervals use 2,000 resamples of 240 follow-up task clusters with fixed weights and first-phase inputs. They omit Monte Carlo and joint design variance. The two point benchmarks are $R_{jA}>1.265$ and $\Delta_{jA}<-10.4$ pp. The latter is outside the five checks for retaining the claim. The classifications for equal and Monte Carlo weights are sensitivity diagnostics. Zero inclusion probabilities prevent inference to the full 3,883-item frame from this design.
\end{minipage}
\end{table*}